\input{glyphtounicode}
\documentclass[]{fairmeta}
\makeatletter
\def\NAT@sort{\z@}
\def\NAT@cmprs{\z@}
\makeatother
\usepackage{lmodern}

\microtypesetup{expansion=false}
\usepackage[utf8]{inputenc}
\usepackage{url,array,makecell,colortbl,amsfonts,amsmath,amssymb}
\usepackage{listings,titletoc,enumitem,tabularx}
\usepackage{float,pifont,placeins}
\DeclareRobustCommand{\Envelope}{\text{\ding{41}}}
\hypersetup{pdftitle={WorldWalker: Embodied Navigation as a Subtask for General-Purpose Agents},
pdfauthor={Yang Zhou; Zixuan Huang; Sunzhu Li; Guiyong Zheng; Zhimin Yang; Zhengyang Cai; Yongqiang He; Shunyu Liu; Peiliang Li; Kaixuan Wang; Xiaozhi Chen; Yuxiang Cai},
pdfsubject={Interleaved image-text experience and closed-loop reinforcement learning for embodied agents}}
\setlist[itemize]{leftmargin=1.5em,itemsep=2pt,topsep=3pt}
\setlist[enumerate]{leftmargin=1.6em,itemsep=2pt,topsep=3pt}
\colorlet{modelhighlight}{blue!6}
\newcommand{\scoregain}[3]{#1\,\scalebox{0.85}{\ifx#2\uparrow\textcolor{green!50!black}{(\ensuremath{\mathord{#2}}#3)}\else\ifx#2\downarrow\textcolor{red!70!black}{(\ensuremath{\mathord{#2}}#3)}\else(\ensuremath{\mathord{#2}}#3)\fi\fi}}
\lstdefinestyle{worldwalkerprompt}{basicstyle=\footnotesize\ttfamily,breaklines=true,breakatwhitespace=true,breakindent=0pt,breakautoindent=false,columns=fullflexible,keepspaces=true,showstringspaces=false,frame=none,xleftmargin=0pt,xrightmargin=0pt,aboveskip=0pt,belowskip=0pt}
\definecolor{harnessTeal}{HTML}{206864}
\definecolor{observeBlue}{HTML}{365F8C}
\definecolor{moveOchre}{HTML}{965023}
\definecolor{openViolet}{HTML}{725486}
\definecolor{choiceOlive}{HTML}{58672F}
\newcounter{promptbox}[subsection]
\renewcommand{\thepromptbox}{\thesubsection.\arabic{promptbox}}
\tcbset{single prompt/.code={\renewcommand{\thepromptbox}{\thesubsection}}}
\newcommand{\promptboxtitle}[1]{Box~\thepromptbox: #1}
\newtcolorbox[use counter*=promptbox]{promptbox}[3][]{%
  enhanced standard,breakable,height fixed for=first and middle,
  colback=#2!5!white,colframe=#2,colbacktitle=#2,coltitle=white,
  title={\promptboxtitle{#3}},notitle after break,fonttitle=\bfseries,
  boxrule=0.8pt,arc=2mm,left=1mm,right=1mm,top=1mm,bottom=1mm,#1}

\definecolor{traceink}{HTML}{233F4D}
\definecolor{tracemuted}{HTML}{63737C}
\definecolor{traceblue}{HTML}{286887}
\definecolor{tracegreen}{HTML}{2E7061}
\definecolor{traceborder}{HTML}{B8CCD1}
\definecolor{traceheader}{HTML}{EAF1F4}
\definecolor{tracecallbg}{HTML}{F0F5F9}
\definecolor{traceresultbg}{HTML}{F1F7F4}
\definecolor{traceoldbg}{HTML}{FAF2F0}
\lstdefinestyle{worldwalkercase}{basicstyle=\fontsize{8}{10}\selectfont\ttfamily\color{traceink},breaklines=true,breakatwhitespace=false,breakindent=0pt,breakautoindent=false,columns=fullflexible,keepspaces=true,showstringspaces=false,frame=none,xleftmargin=4pt,xrightmargin=4pt,aboveskip=3pt,belowskip=5pt}
\lstdefinestyle{tracecall}{style=worldwalkercase,backgroundcolor=\color{tracecallbg},frame=l,framerule=1pt,rulecolor=\color{traceblue},framesep=4pt}
\lstdefinestyle{traceresult}{style=worldwalkercase,backgroundcolor=\color{traceresultbg},frame=l,framerule=1pt,rulecolor=\color{tracegreen},framesep=4pt}
\lstdefinestyle{traceold}{style=worldwalkercase,backgroundcolor=\color{traceoldbg},frame=l,framerule=1pt,rulecolor=\color{red!40!black},framesep=4pt}
\newtcolorbox{casetrace}[1]{enhanced standard,breakable,height fixed for=first and middle,colback=white,colframe=traceborder,colbacktitle=traceheader,coltitle=traceink,title={#1},notitle after break,fonttitle=\bfseries\sffamily\small,fontupper=\fontsize{9}{11.5}\selectfont,boxrule=0.6pt,arc=1.5mm,left=3mm,right=3mm,top=2mm,bottom=2mm,before skip=7pt,after skip=7pt}
\newcommand{\traceheading}[3]{\par\addvspace{7pt}\noindent{\sffamily\footnotesize\bfseries\color{#1}#2}\hfill{\sffamily\scriptsize\color{tracemuted}#3}\par\nobreak\smallskip}
\newenvironment{tracethinking}{\begingroup\color{tracemuted}\itshape\setlength{\parindent}{0pt}\setlength{\parskip}{3pt}\emergencystretch=2em}{\par\endgroup}
\newenvironment{tracespeech}{\begingroup\color{traceink}\setlength{\parindent}{0pt}\setlength{\parskip}{3pt}\emergencystretch=2em}{\par\endgroup}
\title{WorldWalker: Embodied Navigation as a Subtask for General-Purpose Agents}
\author[1,2,\dagger]{Yang Zhou}
\author[2,3,\dagger]{Zixuan Huang}
\author[2,*]{Sunzhu Li}
\author[2,4]{Guiyong Zheng}
\author[2]{Zhimin Yang}
\author[2]{Zhengyang Cai}
\author[2]{Yongqiang He}
\author[5]{Shunyu Liu}
\patchcmd{\authorlist}{Yongqiang He}{\protect\\Yongqiang He}{}{\errmessage{Author line-break patch failed}}
\author[2]{Peiliang Li}
\author[2]{Kaixuan Wang}
\author[2]{Xiaozhi Chen}
\author[1,\Envelope]{Yuxiang Cai}
\renewcommand{\affiliationlist}{%
\affiliationformat[1]{Zhejiang University},
\affiliationformat[2]{Zhuoyu Technology, Shenzhen, China},
\affiliationformat[3]{Beihang University}\\
\affiliationformat[4]{Sun Yat-sen University},
\affiliationformat[5]{Nanyang Technological University}%
}
\contribution[\dagger]{Equal contribution}
\contribution[*]{Project lead}
\contribution[\Envelope]{Corresponding author}
\date{December 18, 2026}
\metadata[Code]{\url{https://github.com/ZYT-AIM/WorldWalker}}
\metadata[Model]{\url{https://huggingface.co/collections/ZYT-AI/worldwalker}}

\abstract{%
Recent advances in embodied AI demonstrate the navigation capabilities of vision-language models (VLMs).
However, many specialized vision-and-language navigation (VLN) systems use fixed, task-specific interaction loops, limiting their ability to adapt to complex, long-horizon navigation and to general-purpose tasks beyond navigation.
Even with a harness designed to help them complete navigation tasks, frontier VLMs still exhibit failures such as losing their bearings during extended exploration or stopping prematurely after mistaking a visually similar candidate for the intended target.
We introduce WorldWalker, an approach for equipping general-purpose agents with embodied navigation capabilities.
We build WorldWalker-Harness (WWH) by extending a general coding agent with navigation capabilities to support interaction with both the physical and digital worlds.
We use supervised fine-tuning (SFT) on interleaved image--text navigation trajectories and general-purpose agent data, then apply large-scale closed-loop reinforcement learning (RL) in simulation.
Across four navigation benchmarks, WorldWalker-122B achieves an average success rate (SR) of 83.4\%, up from 42.7\% for its Qwen3.5-122B-A10B base model and surpassing GPT-6 Astra (79.2\%).
The more efficient WorldWalker-35B achieves 81.7\% mean SR after on-policy distillation (OPD) from WorldWalker-122B followed by closed-loop RL.}
\correspondence{\email{imzhouyang@zju.edu.cn}, \email{caiyuxiang@zju.edu.cn}}
\begin{document}
\setcounter{topnumber}{3}
\renewcommand{\topfraction}{.90}
\renewcommand{\textfraction}{.08}
\renewcommand{\floatpagefraction}{.75}
\maketitle
\begin{figure}[H]
\centering
\begin{minipage}{.94\linewidth}
\captionsetup{font=footnotesize,skip=3pt}
\begin{subfigure}[b]{.49\linewidth}
\captionsetup{font=scriptsize,skip=2pt}
\centering
\includegraphics[width=\linewidth]{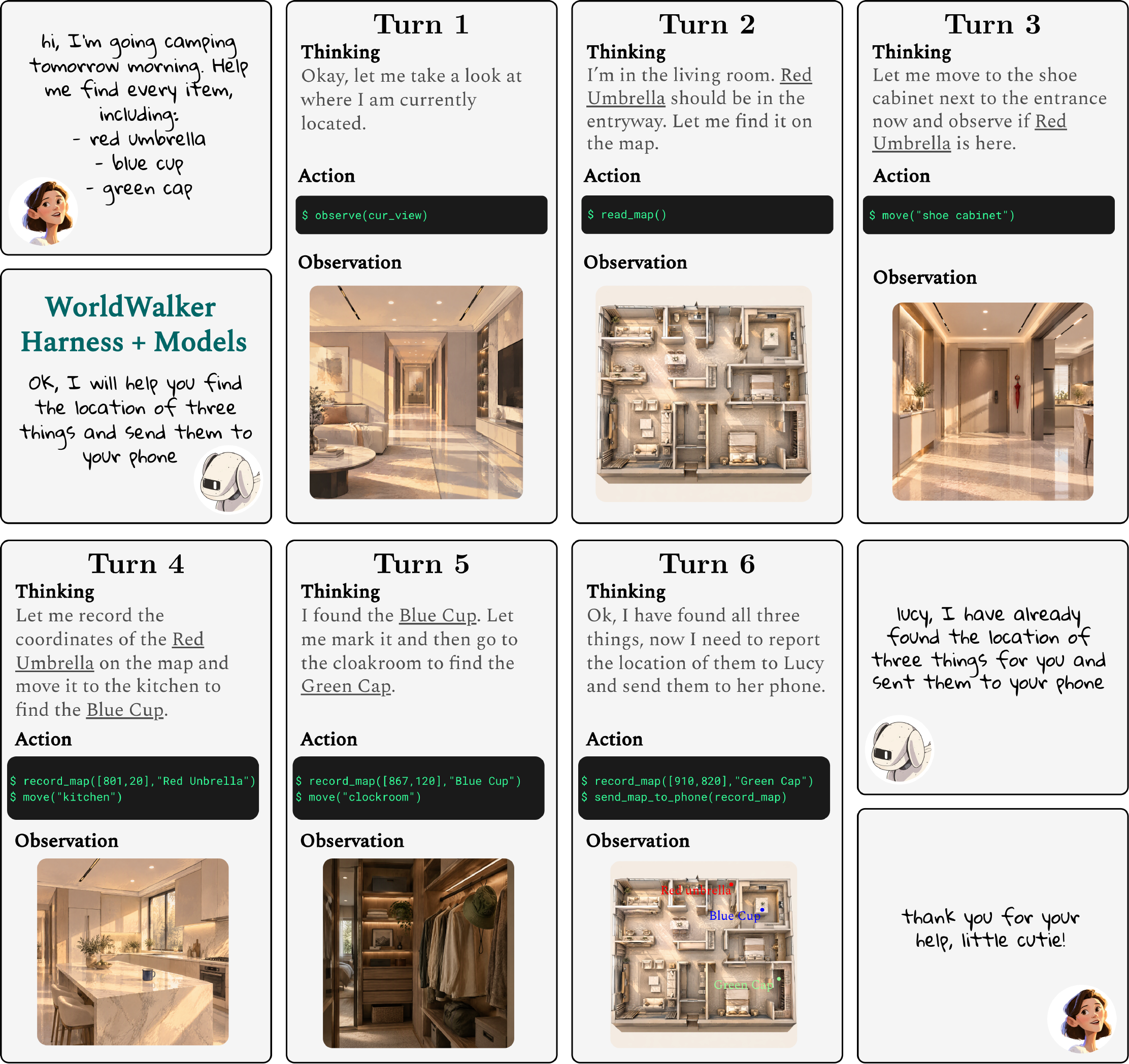}
\caption{WorldWalker task illustration}
\label{fig:worldwalker_intro}
\end{subfigure}\hfill
\begin{subfigure}[b]{.49\linewidth}
\captionsetup{font=scriptsize,skip=2pt}
\centering
\includegraphics[width=\linewidth]{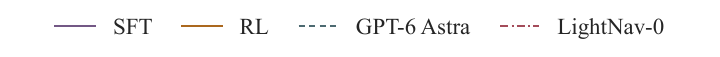}\par
\includegraphics[width=.49\linewidth]{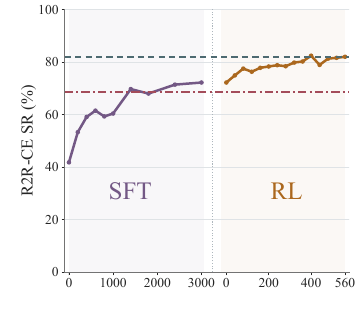}\hfill\includegraphics[width=.49\linewidth]{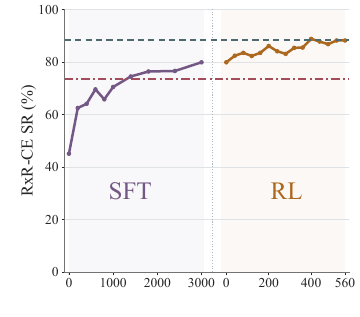}\par
\includegraphics[width=.49\linewidth]{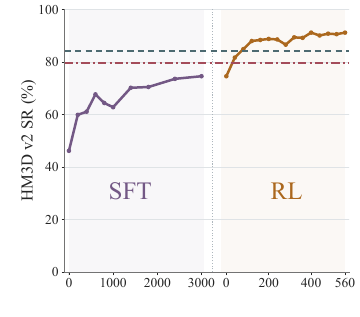}\hfill\includegraphics[width=.49\linewidth]{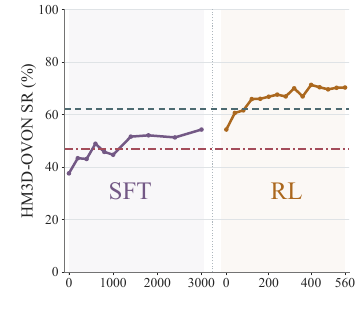}
\caption{WorldWalker-122B training dynamics}
\label{fig:sft_gspo_curves}
\end{subfigure}

\caption{\subref*{fig:worldwalker_intro} Illustration of WorldWalker locating requested objects, marking their positions on a map, and sending the map to the user's phone.
\subref*{fig:sft_gspo_curves} After SFT, WorldWalker-122B surpasses the vast majority of specialized navigation models in success rate (SR).
Closed-loop RL further raises SR, surpassing frontier general-purpose models such as GPT-6 Astra under the same navigation harness.}
\label{fig:sft_gspo}
\end{minipage}
\end{figure}

\section{Introduction}

Recent specialized vision-and-language navigation (VLN) models have improved instruction following and object-goal navigation~\citep{zhang2026robotnav,gong2026abotn1,wang2026lightnav,hong2026simplevln}.
However, many of these systems rely on predefined workflows that limit their ability to gather additional observations, check progress, and revise plans during long-horizon tasks~\citep{zhou2026agentcontrol}.
Their reliance on navigation-specific training often creates a need for additional data in new settings~\citep{chen2026harnessvln} and makes transfer beyond navigation more difficult.

In tasks that require multiple rounds of interaction, agents in the digital world can use feedback from each step to decide what information to gather and what action to take next.
For example, when answering a question, an agent can issue follow-up queries based on what it has found~\citep{nakano2021webgpt,yao2023react,jin2025searchr1}.
When modifying code, it can revise a patch based on test results~\citep{yang2024sweagent,wang2024openhands}.
Recent navigation systems bring this mode of interaction to embodied environments by equipping general-purpose vision-language models (VLMs) with navigation harnesses that let them observe and move~\citep{chen2026harnessvln,dai2026astranav,zhao2026navharness}.

However, basic movement capabilities alone are insufficient for general-purpose VLMs to navigate reliably over long horizons.
Failures during extended interaction include route deviations, target misidentification, and incorrect stopping~\citep{zhou2026agentcontrol}.
To address these limitations, prior work incorporates mechanisms such as spatial memory, task-progress management, and stop verification into external harnesses~\citep{chen2026harnessvln,zhao2026navharness,zhou2026navgpt3,sheng2026evolife}.
These mechanisms encode parts of the navigation logic in external workflows, making the system dependent on task-specific harness design.
Can training enable a general-purpose model to make these navigation decisions autonomously and incorporate navigation into its broader capabilities?

In this work, we introduce WorldWalker, an agentic fine-tuning approach that enables general-purpose agents to navigate efficiently with a simple harness.
(1) We build WorldWalker-Harness (WWH) by integrating observation and movement tools into a general coding agent.
Within this harness, the agent can autonomously write code to create tools that support exploration and decision-making as needed.
(2) We collect interleaved image--text navigation trajectories using stronger teacher models and mix them with existing general-purpose agent training data for supervised fine-tuning (SFT).
(3) We further conduct large-scale closed-loop reinforcement learning (RL) in simulation using terminal navigation success as the reward.
We find that the policy learns to explore more extensively, increasing interaction rounds and traversed and visible coverage while generating fewer tokens per episode.
We also use on-policy distillation (OPD) to transfer navigation capabilities from WorldWalker-122B to the smaller WorldWalker-35B.
Our main contributions are summarized as follows:
\begin{itemize}
  \item We introduce WWH, a harness for agent interaction with the physical and digital worlds.
WWH adds observation and movement tools to a general coding agent, enabling the model to autonomously write and execute code to build and use auxiliary tools as needed for navigation.
  \item We transfer the training approach for agents in the digital world directly to the physical world, first applying SFT on interleaved image--text experience and then large-scale closed-loop RL in simulation.
Using Qwen3.5-122B-A10B~\citep{qwen2026qwen35} as the base model, WorldWalker-122B raises mean success across four navigation benchmarks from 42.7\% to 83.4\%, surpassing GPT-6 Astra (79.2\%).
  \item Experiments show closed-loop RL can elicit more extensive exploration by rewarding only terminal navigation success.
WorldWalker increases interaction rounds and traversed and visible coverage while reducing generated tokens per episode and false declarations of arrival.
\end{itemize}

\section{Related Work}
\textbf{Specialized Navigation Models.}
Specialized navigation models develop task-specific policies connecting visual perception to action for instruction following and object-goal navigation.
Spatial graphs and monocular video histories provide context for choosing where to go next~\citep{zhu2021soon,zhang2024navid,zhang2024uninavid,wei2025streamvln}.
Hierarchical approaches separate planning from execution: a high-level model specifies a local goal or image waypoint, which a navigation module, action expert, or geometric planner then executes~\citep{wei2025dualvln,zhang2026robotnav,gong2026abotn1,li2026groundingvln}.
To improve navigation from execution outcomes, other methods use task rewards after imitation or jointly train the planner and action policy with execution feedback~\citep{bounhar2026robostral,wang2026lightnav,hong2026simplevln,ye2026match}.
WorldWalker treats navigation as an adaptable tool-use process in which the model uses feedback to decide when to observe, move, execute code, or operate on files.

\textbf{Embodied Navigation Agents.}
Research on embodied agents explores how general-purpose VLMs can accomplish navigation and manipulation tasks through sustained interaction with physical environments.
General-purpose VLMs equipped with observation and action capabilities can follow navigation instructions in unfamiliar environments or use knowledge extracted from demonstrations to carry out robot tasks~\citep{zhou2026agentcontrol,dai2026astranav,sensenova2026astra}.
To support longer tasks, navigation harnesses organize task context and execution through records of places and events, reusable notes and programs, or separate contexts for planning, execution, and monitoring~\citep{chen2026harnessvln,zhao2026navharness,cheng2026asena,zhou2026navgpt3,sheng2026evolife}.
Beyond harness design, demonstrations and online interaction train VLMs to select navigation goals, execute manipulation actions, or choose viewpoints for answering spatial questions~\citep{chen2025era,baumann2026localnav,feng2026embodiednavigator,li2026act3d}.
We build WWH on a general coding agent to unify physical and digital interaction, then use SFT and closed-loop RL to equip general-purpose agents with navigation capabilities.

\textbf{Agentic Model Training.}
Agent training turns interaction experience into learned capabilities through trajectory supervision, task rewards, and policy distillation.
Tool feedback lets agents revise their actions during interaction, as in reasoning--action loops and iterative software repair~\citep{yao2023react,yang2024sweagent,wang2024openhands}.
To learn from such experience, prior work uses reconstructed development workflows or complete tool-use trajectories in continual pre-training and mid-training~\citep{su2025agentfounder,zeng2026davincidev,cao2026qwen3codernext}.
Executable repositories and multi-turn search tasks provide verifiable task outcomes for training agents to use tools~\citep{jin2025searchr1,chen2026sweuniverse}.
Recent work scales interactive RL across tasks and tool environments and consolidates capabilities from different experts or training stages through policy distillation~\citep{glm2026glm5,kimi2026k3,deepseek2026v41,xiaomi2026mimov26}.
We apply SFT on interleaved image--text experience and large-scale closed-loop RL to embodied navigation.

\section{Preliminaries}
\label{sec:preliminaries}

We adopt Group Sequence Policy Optimization (GSPO) as our core RL algorithm.
GSPO uses the group-relative advantages of Group Relative Policy Optimization (GRPO), but applies clipping to length-normalized sequence likelihood ratios to stabilize RL training of mixture-of-experts (MoE) models~\citep{shao2024deepseekmath,zheng2025gspo}.
For a task $x$ from the training distribution $\mathcal D$, we draw $G$ responses from the old policy $\pi_{\theta_{\mathrm{old}}}(\cdot\mid x)$ and update the current policy $\pi_\theta$ to maximize the objective $\mathcal J_{\mathrm{GSPO}}(\theta)$:
\begin{equation}
\begin{aligned}
&\mathcal{J}_{\mathrm{GSPO}}(\theta)
=\mathbb{E}_{x\sim\mathcal D,\,\{y_i\}_{i=1}^{G}\sim\pi_{\theta_{\mathrm{old}}}(\cdot\mid x)}
\Bigg[\frac{1}{G}\sum_{i=1}^{G} \\
&\min\!\Big(s_i(\theta)\widehat A_i,
\operatorname{clip}\!\big(s_i(\theta),1-\varepsilon_{\mathrm{low}},1+\varepsilon_{\mathrm{high}}\big)\widehat A_i\Big)\Bigg].
\end{aligned}
\end{equation}
Here, $\theta$ and $\theta_{\mathrm{old}}$ are the current and old policy parameters, $y_i$ is the $i$-th response in the group, and $\mathbb E$ averages over tasks and sampled response groups.
The length-normalized sequence importance ratio is $s_i(\theta)=\left(\frac{\pi_\theta(y_i\mid x)}{\pi_{\theta_{\mathrm{old}}}(y_i\mid x)}\right)^{\frac{1}{|y_i|}}$, where $|y_i|$ is the number of generated tokens.
The operator $\operatorname{clip}$ truncates its input to the interval set by the lower and upper clipping coefficients $\varepsilon_{\mathrm{low}}$ and $\varepsilon_{\mathrm{high}}$ (Appendix~\ref{sec:config}).
The group-relative advantage is $\widehat A_i=\frac{r_i-\bar r}{\sigma_r}$, with response reward $r_i$, group reward mean $\bar r$, and standard deviation $\sigma_r$.

\section{Method}

\begin{figure}[!t]
\centering
\includegraphics[width=\linewidth]{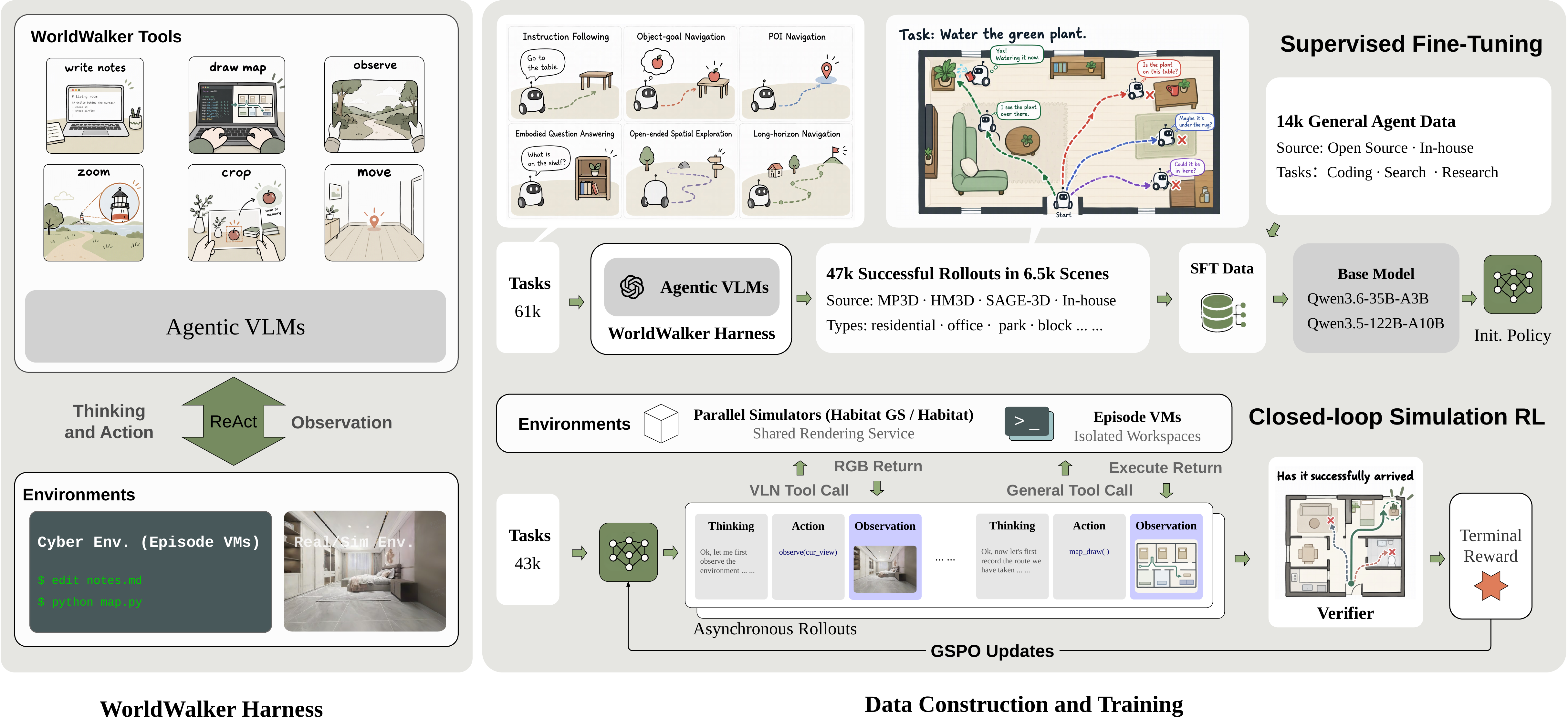}
\caption{Overview of WorldWalker.
\textit{(Left)} WWH adds observation and movement tools to a general coding agent, enabling the model to autonomously write and execute code to build auxiliary tools for navigation.
\textit{(Upper right)} We use teacher models to collect interleaved image--text navigation trajectories across diverse scenes, adding them to the existing general-purpose agent training data for SFT on the mixture.
\textit{(Lower right)} The model explores autonomously in parallel simulated environments and updates its policy with GSPO, using terminal navigation success as the sole task reward.}
\label{fig:pipeline}
\end{figure}

WorldWalker extends agentic fine-tuning from digital tasks to embodied navigation.
As shown in Figure~\ref{fig:pipeline}, WWH enables the agent to autonomously write code to support navigation (Section~\ref{sec:agent}), SFT initializes navigation from teacher experience (Section~\ref{sec:sft}), and closed-loop RL refines exploration and stopping decisions through interaction with the environment (Section~\ref{sec:rl}).

\subsection{WorldWalker-Harness}
\label{sec:agent}

Navigation requires an agent to organize visual evidence and use it to choose subsequent actions.
WWH builds on a general coding agent and provides an independent execution environment with a writable workspace for each episode.
Within this environment, the model can autonomously write and execute code to create tools for maintaining exploration notes, drawing route maps, or zooming and cropping observation images as needed (Figure~\ref{fig:pipeline}).
Beyond navigation, it can also produce task-specific visual deliverables for users, such as PDF reports and HTML pages.
We add \texttt{vln\_observe} to obtain first-person observation images and \texttt{vln\_move} to execute movement and return motion feedback.
The movement tool supports point-based movement, turns by a specified angle, and movement over a specified distance; point-based movement follows TAMP-Nav~\citep{feng2026embodiednavigator}, using depth information to convert a model-selected pixel on traversable ground into a 3D target for execution by a low-level controller.
Appendix~\ref{sec:tool_registration} details the tool interfaces and parameters.

WWH compacts history to manage the model's input budget in long episodes.
WWH follows ReAct~\citep{yao2023react}, returning tool results to the model after each round of reasoning and action.
When the input exceeds the context budget, the runtime updates a running summary from older text messages and retains recent multimodal messages in the active history.
The summary retains the task objective, exploration progress, and key decisions, and workspace files, including notes and saved observations, remain accessible across compaction.
An episode ends with a final answer without tool calls or when the interaction budget is exhausted.
Appendices~\ref{par:context_budgets} and~\ref{sec:prompt_templates} detail budgets and prompts.

\subsection{Interleaved Experience for SFT}
\label{sec:sft}

General-purpose agents need to navigate varied spatial layouts and choose exploration strategies according to instructions, goals, or questions.
To cover these variations, our simulation assets span residential settings, offices, parks, street blocks, and other scene types.
These assets come from open-source datasets, including MP3D, HM3D, and SAGE-3D~\citep{miao2025sage3d}, and in-house assets that we collect or build with Blender.
For synthetic scenes, we use real-world videos and images generated by GPT-Image-2~\citep{openai2026gptimage2} as visual references, create detailed 3D assets with TRELLIS.2, and then use GPT-6.1 Sol~\citep{openai2026gpt61sol} to control Blender for scene layout and asset placement.
We provide scene-level semantic annotations for subsequent task and instruction generation.

We define tasks spanning instruction following, object-goal navigation, point-of-interest (POI) navigation, embodied question answering (EQA), open-ended spatial exploration, and long-horizon navigation.
Some tasks directly reuse navigation instructions from VLN-CE~\citep{krantz2020vlnce,ku2020rxr} and ObjectNav goal specifications from HM3D v2 and HM3D-OVON~\citep{yadav2023hm3dsem,yokoyama2024ovon}.
For additional tasks, we sample start--goal pairs using scene semantics and generate reference trajectories with A* planning~\citep{hart1968astar} and B-spline smoothing~\citep{deboor1972bsplines}.
We use Qwen3.8-Flash-Next~\citep{qwen2026flashnext} to annotate semantic cues and their corresponding actions along these trajectories, then generate navigation instructions at different granularities from these annotations (Appendix~\ref{sec:scene_instruction_construction}).
We then use GPT-6 Astra~\citep{openai2026gpt6astra} and GPT-6.1 Sol as teacher models to execute these tasks in WWH and collect interleaved image--text trajectories.
After filtering, we retain trajectories that pass terminal verification and those that honestly acknowledge failure, with the latter comprising 5\% of the retained navigation data to encourage honest reporting of task outcomes~\citep{joglekar2025confessions}.

We aim for the model to autonomously write code, process information, and produce task-specific deliverables alongside navigation, so we use general-purpose agent data to strengthen these capabilities and mix them with navigation trajectories for SFT.
The general-purpose data come from public and in-house sources and cover software development, information search, computer use, office productivity, and research and analysis.
To reduce overfitting to a single tool interface or interaction protocol~\citep{kimi2026k3}, we include trajectories from harnesses such as Claude Code, Codex, DeepSeek Harness, OpenClaw, and Pi-agent.
Appendix~\ref{sec:general_agent_data} details the data sources.

SFT computes loss on model-generated reasoning, tool calls, and final answers conditioned on the interaction history, with observations and tool feedback serving only as context.
Failed calls are excluded from the loss but retained in the history to supervise subsequent corrective behavior.
After context compaction, we construct a new training segment from the summary and recent history and compute loss only on newly generated responses.

\subsection{Large-Scale Closed-Loop RL in Simulation}
\label{sec:rl}

Autonomous navigation exposes the policy to states beyond the teachers' routes, so we use closed-loop RL to learn from the consequences of its own exploration and stopping decisions.
We use terminal navigation success as the sole task reward, assigning one for success and zero for failure under the benchmark's success criterion, while allowing the policy to decide how much to explore before stopping.
To improve MoE policy training stability, we use GSPO~\citep{zheng2025gspo} to update policies from complete navigation episodes.

To reduce idle time caused by differences in large language model (LLM) decoding, tool execution, and rendering latencies, we schedule episodes asynchronously, allowing ready episodes to proceed while others wait.
Training starts once enough complete prompt groups are available; unfinished groups retain their interaction histories, workspaces, and simulator states for continuation after the update.
To limit the mismatch between stale trajectories and the current policy, we discard groups lagging by more than four training iterations.
Before GSPO updates, we apply token-level truncated importance sampling (Token-TIS) to mitigate the mismatch between the sampling and training policies~\citep{xiaomi2026mimov2}.
Appendix~\ref{sec:async_efficiency} reports the rollout speedup.

To support on-device deployment, improve decoding efficiency, and reduce latency in real-world interactions, we use OPD~\citep{qwen2025qwen3,lu2025onpolicydistillation} to transfer navigation capabilities from WorldWalker-122B to the lighter WorldWalker-35B.
The student starts from its SFT checkpoint and samples navigation trajectories in WWH.
On these trajectories, we minimize the reverse Kullback--Leibler (KL) divergence from the student to the teacher under the same interaction context to align their output distributions.
Specifically, we subtract the student's log probability from the teacher's for each sampled token and use the difference as a per-token advantage for policy-gradient updates.
The updated student samples fresh trajectories, and closed-loop RL follows OPD to further optimize navigation~\citep{dong2026rlstarts}.

\section{Experiments}

{\interlinepenalty=10000
We evaluate WorldWalker on benchmarks for navigation instruction following, object-goal navigation, EQA, and agentic coding.
Our experiments address three questions.
(1) How does WorldWalker compare with its base models and other baselines? (Section~\ref{sec:overall_performance})
(2) How do SFT, closed-loop RL, and OPD each affect the process of learning to navigate? (Section~\ref{sec:training_dynamics})
(3) How does training change exploration and stopping behavior, and what tradeoffs arise from rewarding path efficiency? (Section~\ref{sec:navigation_behavior})\par}

\begin{table}[!t]
\caption{Comparison of WorldWalker with baseline models on four navigation benchmarks.
We report SR and success weighted by path length (SPL) in percentages.
Bold indicates the best result in each column, arrows indicate percentage-point gains over the corresponding base model, and -- denotes unreported results.}
\label{tab:main}
\centering\small
\setlength{\tabcolsep}{3.5pt}\renewcommand{\arraystretch}{1.05}
\resizebox{\linewidth}{!}{%
\begin{tabular}{lllllllll}
\toprule
\multicolumn{1}{l}{\multirow{2.5}{*}{\textbf{Model}}} & \multicolumn{2}{c}{\textbf{R2R-CE}} & \multicolumn{2}{c}{\textbf{RxR-CE}} & \multicolumn{2}{c}{\textbf{HM3D v2}} & \multicolumn{2}{c}{\textbf{HM3D-OVON}}\\
\cmidrule(lr){2-3}\cmidrule(lr){4-5}\cmidrule(lr){6-7}\cmidrule(lr){8-9}
& \textbf{SR} $\uparrow$ & \textbf{SPL} $\uparrow$ & \textbf{SR} $\uparrow$ & \textbf{SPL} $\uparrow$ & \textbf{SR} $\uparrow$ & \textbf{SPL} $\uparrow$ & \textbf{SR} $\uparrow$ & \textbf{SPL} $\uparrow$\\
\midrule
\multicolumn{9}{c}{\textbf{Specialized Navigation Models}}\\
\midrule
LightNav-0 & 68.5 & 62.8 & 73.6 & \textbf{64.5} & 79.5 & 43.7 & 47.0 & 24.1\\
Qwen-RobotNav-4B & 66.9 & 60.5 & 71.3 & 61.5 & 75.6 & 30.6 & 53.1 & 20.9\\
Qwen-RobotNav-8B & 65.7 & 59.6 & 73.4 & 63.5 & 71.2 & 33.0 & 51.2 & 24.0\\
ABot-N1 & 70.9 & \textbf{67.5} & 73.9 & 63.9 & -- & -- & -- & --\\
TAMP-Nav & 66.2 & 58.8 & 65.7 & 56.9 & -- & -- & -- & --\\
\midrule
\multicolumn{9}{c}{\textbf{General-Purpose VLMs in WWH}}\\
\midrule
GPT-6 Astra & 82.0 & 61.9 & 88.3 & \textbf{64.5} & 84.2 & \textbf{44.7} & 62.1 & \textbf{37.3}\\
GPT-6.1 Sol & 77.2 & 56.5 & 84.5 & 60.6 & 79.0 & 40.2 & 60.5 & 35.8\\
DeepSeek-V4.1-Flash-1017 & 50.0 & 25.0 & 56.1 & 28.2 & 73.2 & 26.9 & 56.4 & 21.3\\
Qwen3.8-Flash-Next & 54.2 & 27.7 & 63.1 & 34.1 & 74.9 & 30.8 & 56.7 & 26.8\\
Qwen3.5-122B-A10B & 41.8 & 23.2 & 45.1 & 25.9 & 46.2 & 20.0 & 37.6 & 18.8\\
Qwen3.6-35B-A3B & 37.1 & 19.4 & 44.6 & 22.7 & 65.1 & 25.1 & 39.0 & 18.5\\
\addlinespace[3pt]
\rowcolor{modelhighlight}
\textbf{WorldWalker-122B-A10B} & \scoregain{\textbf{82.4}}{\uparrow}{40.6} & \scoregain{54.9}{\uparrow}{31.7} & \scoregain{\textbf{88.8}}{\uparrow}{43.7} & \scoregain{59.2}{\uparrow}{33.3} & \scoregain{\textbf{91.2}}{\uparrow}{45.0} & \scoregain{39.5}{\uparrow}{19.5} & \scoregain{\textbf{71.3}}{\uparrow}{33.7} & \scoregain{33.3}{\uparrow}{14.5}\\
\rowcolor{modelhighlight}
\textbf{WorldWalker-35B-A3B} & \scoregain{79.5}{\uparrow}{42.4} & \scoregain{58.1}{\uparrow}{38.7} & \scoregain{87.8}{\uparrow}{43.2} & \scoregain{64.3}{\uparrow}{41.6} & \scoregain{89.7}{\uparrow}{24.6} & \scoregain{43.8}{\uparrow}{18.7} & \scoregain{69.8}{\uparrow}{30.8} & \scoregain{36.8}{\uparrow}{18.3}\\
\bottomrule
\end{tabular}}
\end{table}

\subsection{Experimental Setup}

\textbf{Models and Training Settings.}
We use Qwen3.5-122B-A10B and Qwen3.6-35B-A3B as base models~\citep{qwen2026qwen35,qwen2026qwen36}.
Both base models undergo SFT, after which closed-loop RL produces WorldWalker-122B; using it as the teacher, we train the 35B model with OPD followed by closed-loop RL to obtain WorldWalker-35B.
We use ms-swift~\citep{zhao2024swift} for SFT and verl~\citep{sheng2024hybridflow} for closed-loop RL and OPD.
Detailed training settings are provided in Appendix~\ref{sec:config}.

\textbf{Evaluation Benchmarks.}
To assess performance on physical and digital tasks, we evaluate navigation instruction following, object-goal navigation, EQA, and agentic coding.
For navigation instruction following, we use R2R-CE and RxR-CE~\citep{anderson2018r2r,krantz2020vlnce,ku2020rxr}.
For object-goal navigation, we use HM3D v2~\citep{yadav2023hm3dsem} and HM3D-OVON~\citep{yokoyama2024ovon}.
For EQA, we use A-EQA~\citep{majumdar2024openeqa}, HM-EQA~\citep{ren2024explore}, MT-HM3D~\citep{zhai2025memoryeqa}, and EXPRESS-Bench~\citep{jiang2025express}.
For agentic coding, we use SWE-bench Verified~\citep{openai2024sweverified} and SWE-bench Pro V2~\citep{dan2026sweprov2}.
Appendices~\ref{sec:controls} and~\ref{sec:evaluation_metrics} detail the evaluation settings.

\textbf{Baselines.}
We compare against specialized navigation models and general-purpose VLMs in WWH.
We use published results for Qwen-RobotNav-4B and Qwen-RobotNav-8B~\citep{zhang2026robotnav}, ABot-N1~\citep{gong2026abotn1}, TAMP-Nav~\citep{feng2026embodiednavigator}, and LightNav-0~\citep{wang2026lightnav} as specialized navigation baselines.
We evaluate GPT-6 Astra~\citep{openai2026gpt6astra}, GPT-6.1 Sol~\citep{openai2026gpt61sol}, DeepSeek-V4.1-Flash-1017~\citep{deepseek2026v41flash1017}, and Qwen3.8-Flash-Next~\citep{qwen2026flashnext} as general-purpose VLM baselines in WWH.
Appendix~\ref{sec:controls} details the sampling parameters and model-specific reasoning settings for the WWH evaluations.

\begin{table}[!t]
\caption{Comparison of WorldWalker with baseline models on four EQA benchmarks.
We report accuracy in percentages.
Bold indicates the best result in each column, and arrows indicate percentage-point gains over the corresponding base model.}
\label{tab:eqa}
\centering\small
\setlength{\tabcolsep}{5pt}\renewcommand{\arraystretch}{1.18}
\begin{tabularx}{\linewidth}{lXXXl}
\toprule
\textbf{Model} & \textbf{A-EQA} & \textbf{HM-EQA} & \textbf{MT-HM3D} & \textbf{EXPRESS-Bench}\\
\midrule
GPT-6 Astra & 80.4 & \textbf{85.7} & 51.2 & 74.0\\
GPT-6.1 Sol & \textbf{81.5} & 82.7 & 50.5 & 72.8\\
Qwen3.8-Flash-Next & 72.3 & 79.1 & 50.5 & 72.4\\
Qwen3.5-122B-A10B & 57.6 & 64.8 & 39.2 & 65.3\\
Qwen3.6-35B-A3B & 57.6 & 64.2 & 46.2 & 63.6\\
\addlinespace[3pt]
\rowcolor{modelhighlight}
\textbf{WorldWalker-122B-A10B} & \scoregain{\textbf{81.5}}{\uparrow}{23.9} & \scoregain{82.3}{\uparrow}{17.5} & \scoregain{\textbf{57.2}}{\uparrow}{18.0} & \scoregain{\textbf{81.0}}{\uparrow}{15.7}\\
\rowcolor{modelhighlight}
\textbf{WorldWalker-35B-A3B} & \scoregain{75.0}{\uparrow}{17.4} & \scoregain{81.7}{\uparrow}{17.5} & \scoregain{55.8}{\uparrow}{9.6} & \scoregain{77.7}{\uparrow}{14.1}\\
\bottomrule
\end{tabularx}
\end{table}

\subsection{Overall Performance}
\label{sec:overall_performance}

\textbf{The training paradigm for digital-world agents also applies to navigation in the physical world.}
With WWH, GPT-6 Astra and GPT-6.1 Sol can already match or exceed specialized models on navigation tasks, showing that general-purpose VLMs can effectively apply their existing visual understanding and agentic capabilities to navigation (Table~\ref{tab:main}).
After agentic fine-tuning, WorldWalker-122B and WorldWalker-35B improve over their respective base models on navigation and EQA tasks, with both reaching the level of frontier models in mean navigation SR (Tables~\ref{tab:main} and~\ref{tab:eqa}).
Across the four navigation benchmarks, WorldWalker models tend to have lower ratios of SPL to SR than specialized navigation models; for example, WorldWalker-35B averages 0.62, compared with 0.71 for LightNav-0.
Searching for a target at an unknown location often requires detours to gather information and rule out candidates; such tasks primarily test an agent's ability to continue searching while the target remains unconfirmed and ultimately find and reach it.
Appendix~\ref{sec:additional_nav_metrics} reports navigation error (NE), oracle success rate (OSR), and other metrics.

\begin{figure}[!t]
\captionsetup{font=footnotesize,skip=4pt}
\begin{minipage}[t]{.50\linewidth}
\vspace{0pt}
\captionsetup{type=table,position=top}
\caption{Comparison of WorldWalker with base models on two agentic coding benchmarks.
We report issue resolution rates in percentages.
Bold indicates the best result in each column, and arrows indicate percentage-point gains over the corresponding base model.}
\label{tab:coding}
\raggedright\scriptsize
\setlength{\tabcolsep}{2pt}\renewcommand{\arraystretch}{1.05}
\begin{tabular*}{\linewidth}{@{\extracolsep{\fill}}lll@{}}
\toprule
\textbf{Model} & \textbf{SWE-bench Verified} & \textbf{SWE-bench Pro V2}\\
\midrule
Qwen3.5-122B-A10B & 63.2 & 69.5\\
Qwen3.6-35B-A3B & 65.4 & 69.5\\
\addlinespace[2pt]
WorldWalker-122B-A10B (SFT) & 69.2 & 80.7\\
WorldWalker-35B-A3B (SFT) & 68.4 & 76.5\\
\addlinespace[2pt]
\textbf{WorldWalker-122B-A10B} & \scoregain{\textbf{69.8}}{\uparrow}{6.6} & \scoregain{\textbf{81.0}}{\uparrow}{11.5}\\
\textbf{WorldWalker-35B-A3B} & \scoregain{67.4}{\uparrow}{2.0} & \scoregain{80.1}{\uparrow}{10.6}\\
\bottomrule
\end{tabular*}
\end{minipage}\hfill
\begin{minipage}[t]{.47\linewidth}
\vspace{0pt}
\centering
\includegraphics[width=\linewidth]{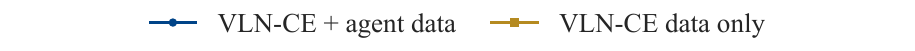}\par\nointerlineskip
\begin{minipage}[t]{.49\linewidth}
\centering\vspace{0pt}
\includegraphics[width=\linewidth]{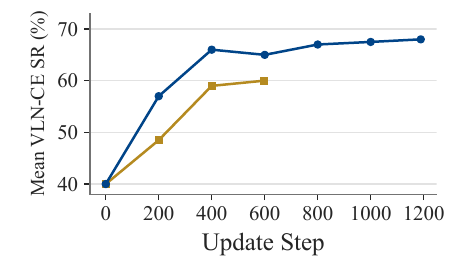}
\par{\scriptsize 122B-A10B\par}
\end{minipage}\hfill
\begin{minipage}[t]{.49\linewidth}
\centering\vspace{0pt}
\includegraphics[width=\linewidth]{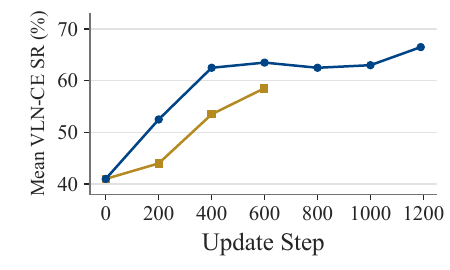}
\par{\scriptsize 35B-A3B\par}
\end{minipage}
\caption{Comparison of navigation learning curves with and without search and coding data.
We report mean SR on R2R-CE and RxR-CE for both model scales, in percentages.}
\label{fig:general_agent}
\end{minipage}
\end{figure}

\textbf{Digital-world agent experience also supports navigation learning in the physical world.}
Figure~\ref{fig:general_agent} shows that, in ablations using the same base model at each scale, models trained with added search and coding data outperform those trained only on navigation data at both early and later training checkpoints.
Despite the reduced proportion of navigation data in the training mixture, the models achieve higher navigation SR, indicating that general-purpose agent experience effectively complements navigation learning.
These gains may arise from the interaction process shared by search, coding, and navigation: models must call tools, interpret returned information, and adjust subsequent decisions based on feedback, and experience from digital tasks provides additional demonstrations of these capabilities.
Meanwhile, both trained models also show improvements over their respective base models on the SWE-bench evaluations (Table~\ref{tab:coding}), supporting the joint development of agent capabilities in the physical and digital worlds during training.

\begin{figure}[!t]
\centering
\begin{subfigure}[t]{.24\linewidth}
\centering\vspace{0pt}
\includegraphics[width=\linewidth]{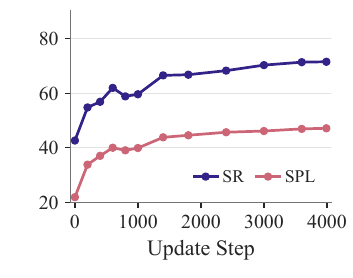}
\caption{SFT: SR / SPL (\%)}
\end{subfigure}
\hfill
\begin{subfigure}[t]{.24\linewidth}
\centering\vspace{0pt}
\includegraphics[width=\linewidth]{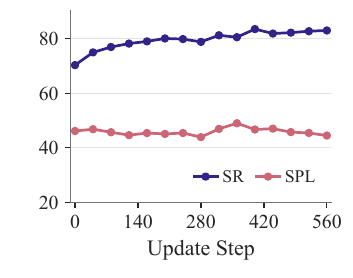}
\caption{RL: SR / SPL (\%)}
\end{subfigure}
\hfill
\begin{subfigure}[t]{.24\linewidth}
\centering\vspace{0pt}
\includegraphics[width=\linewidth]{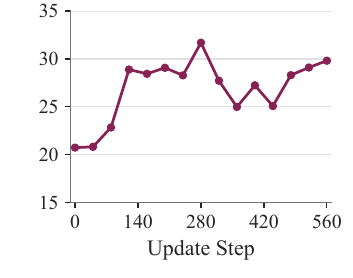}
\caption{Interaction rounds}
\end{subfigure}
\hfill
\begin{subfigure}[t]{.24\linewidth}
\centering\vspace{0pt}
\includegraphics[width=\linewidth]{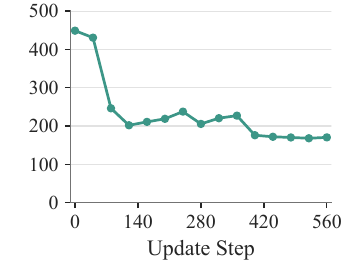}
\caption{Output tokens / turn}
\end{subfigure}
\par\smallskip
\begin{subfigure}[t]{.24\linewidth}
\centering\vspace{0pt}
\includegraphics[width=\linewidth]{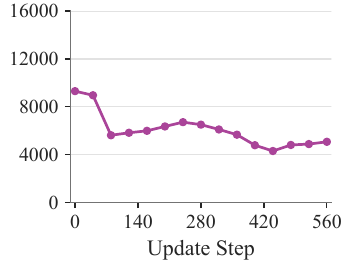}
\caption{Output tokens / episode}
\end{subfigure}
\hfill
\begin{subfigure}[t]{.24\linewidth}
\centering\vspace{0pt}
\includegraphics[width=\linewidth]{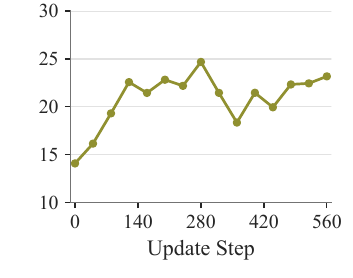}
\caption{Path length (m)}
\end{subfigure}
\hfill
\begin{subfigure}[t]{.24\linewidth}
\centering\vspace{0pt}
\includegraphics[width=\linewidth]{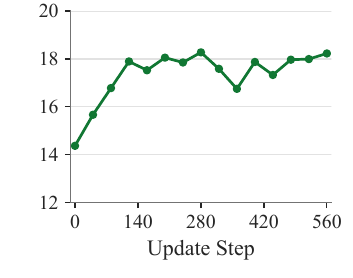}
\caption{Traversed coverage (\%)}
\end{subfigure}
\hfill
\begin{subfigure}[t]{.24\linewidth}
\centering\vspace{0pt}
\includegraphics[width=\linewidth]{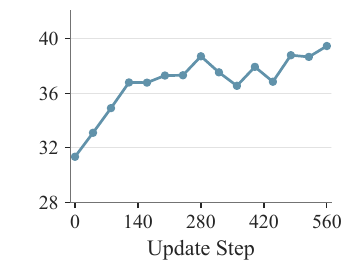}
\caption{Visible coverage (\%)}
\end{subfigure}
\caption{WorldWalker-122B training dynamics.
(a) Navigation performance during SFT; (b--h) navigation performance, interaction rounds, output length, path length, and exploration coverage during closed-loop RL.
All metrics are averaged over four navigation benchmarks.
Detailed metric definitions and explanations are in Appendix~\ref{sec:evaluation_metrics}.}
\label{fig:nav_rl_dynamics}
\end{figure}

\begin{figure}[!t]
\centering
\includegraphics[width=.48\linewidth]{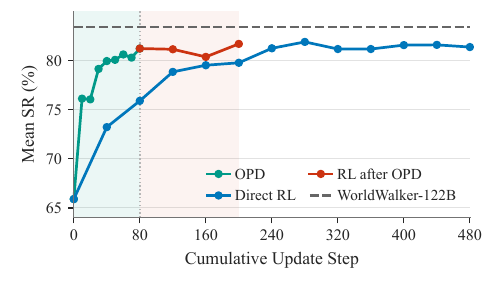}
\caption{Comparison of navigation learning curves for WorldWalker-35B under direct RL and OPD followed by RL.
Both training routes start from the same SFT checkpoint.
We report mean SR across four navigation benchmarks; the dashed line indicates the performance of the WorldWalker-122B teacher.}
\label{fig:opd_early}
\end{figure}

\FloatBarrier
\subsection{Training Dynamics}
\label{sec:training_dynamics}

\textbf{Learning from teacher experience builds navigation capability, while closed-loop RL enables the model to surpass its teachers.}
Using Qwen3.5-122B-A10B as the base model, SFT builds basic navigation capabilities through teacher imitation, with SR and SPL improving over training (Figure~\ref{fig:nav_rl_dynamics}a).
However, learning solely from teacher trajectories remains insufficient to surpass the teacher: its mean SR is below that of GPT-6 Astra.
Closed-loop RL allows the model to learn from the outcomes of its own exploration and refine its policy for states encountered during execution, surpassing the teacher in mean SR (Figures~\ref{fig:sft_gspo_curves} and~\ref{fig:nav_rl_dynamics}b).

\textbf{Closed-loop RL encourages navigation agents to gather more environmental evidence through interaction scaling.}
Starting from the SFT checkpoint, WorldWalker-122B increases its mean interaction rounds from 20.7 to 27.2 after closed-loop RL training, with increases in path length and both traversed and visible shares of reachable floor (Figure~\ref{fig:nav_rl_dynamics}c,f--h).
Meanwhile, output tokens per turn and per episode both decrease (Figure~\ref{fig:nav_rl_dynamics}d--e).
This trend aligns with interaction scaling studied in digital-world web agents by Thinking vs. Doing~\citep{shen2025thinkingvsdoing}.
Navigation gains accompany more movement and observation, as the model gathers new evidence beyond its current field of view through action and observation to inform subsequent navigation decisions while reducing language output.

\begin{samepage}
\textbf{Teacher guidance helps smaller models acquire navigation capabilities faster than prolonged autonomous exploration.}
From the same WorldWalker-35B SFT checkpoint, we compare direct RL with OPD followed by RL (Figure~\ref{fig:opd_early}).
At matched early update counts, OPD outperforms direct RL on all four benchmarks, with mean SR already approaching that of the WorldWalker-122B teacher.
These results indicate that teacher experience accelerates navigation learning through autonomous exploration, consistent with the learning efficiency benefits of OPD reported in prior work~\citep{qwen2025qwen3}.
Subsequent closed-loop RL further raises mean SR and SPL (Appendix~\ref{sec:opd_spl}).
\par\end{samepage}

\begin{figure}[!t]
\centering
\begin{subfigure}[b]{.49\linewidth}
\centering
\includegraphics[width=\linewidth]{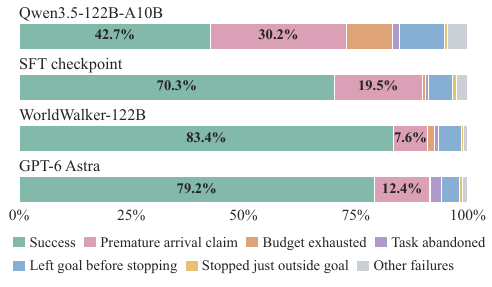}
\caption{Terminal outcomes}
\label{fig:terminal_outcomes}
\end{subfigure}\hfill
\begin{subfigure}[b]{.49\linewidth}
\centering
\includegraphics[width=\linewidth]{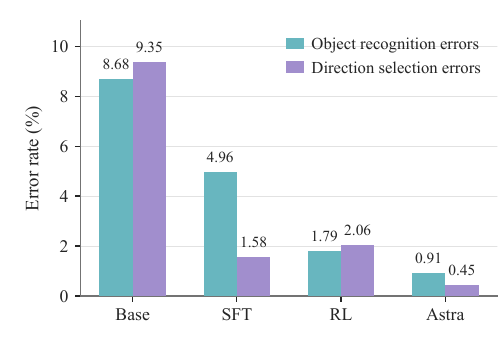}
\caption{Local navigation errors}
\label{fig:local_decision_errors}
\end{subfigure}
\caption{Comparison of navigation behaviors across the base model, the SFT and RL checkpoints of WorldWalker-122B, and GPT-6 Astra.
(a) Terminal outcome shares; (b) object recognition and direction selection error rates.
All metrics are averaged over four navigation benchmarks.
Detailed definitions and explanations of outcome categories and error rates are in Appendix~\ref{sec:evaluation_metrics}.}
\end{figure}

\FloatBarrier
\subsection{Analysis}
\label{sec:navigation_behavior}
\label{sec:reward_effort}

\textbf{Terminal failure analysis.}
We compare terminal outcomes across Qwen3.5-122B-A10B, the SFT and RL checkpoints of WorldWalker-122B, and GPT-6 Astra in Figure~\ref{fig:terminal_outcomes}.
Compared with Qwen3.5-122B-A10B, SFT broadly reduces execution failures such as budget exhaustion, leaving the goal before stopping, and premature arrival claims, while the SR gain from RL primarily corresponds to fewer premature arrival claims.
These errors include cases where the model mistakes a visually similar object for the target, assumes it has reached the destination, and prematurely declares arrival and stops navigating.
In the matched sofa-search case in Appendix~\ref{sec:sofa_case}, the SFT checkpoint declares arrival beside pink bedding, while WorldWalker-122B continues exploring and reaches the sofa.

\textbf{Decision error analysis during navigation.}
Figure~\ref{fig:local_decision_errors} compares these models' local decision errors on judgeable trajectory segments.
Left/right selection errors decrease markedly after SFT and rise slightly after RL, indicating that basic direction selection is primarily learned through teacher demonstrations.
Object or landmark recognition errors continue to decline, indicating that closed-loop RL can further improve recognition judgments during autonomous navigation.
This is consistent with the reduction in premature arrival claims in the terminal outcome analysis, with both analyses supporting improved reliability of target confirmation and stopping decisions through closed-loop RL.

\begin{figure}[!t]
\centering
\begin{minipage}[t]{.49\linewidth}\centering\vspace{0pt}
\includegraphics[width=\linewidth]{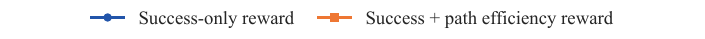}\par\nointerlineskip
\begin{subfigure}[t]{.49\linewidth}
\centering\vspace{0pt}
\includegraphics[width=\linewidth]{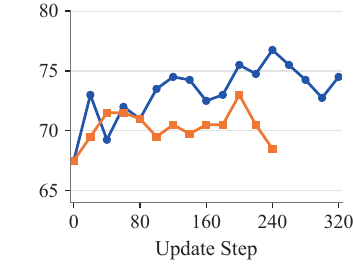}
\caption{SR (\%)}
\end{subfigure}
\hfill
\begin{subfigure}[t]{.49\linewidth}
\centering\vspace{0pt}
\includegraphics[width=\linewidth]{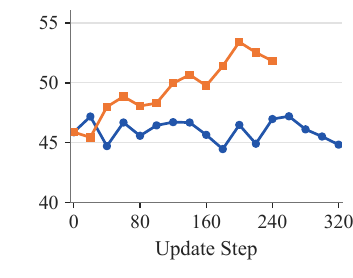}
\caption{SPL (\%)}
\end{subfigure}
\end{minipage}
\hfill
\begin{minipage}[t]{.49\linewidth}\centering\vspace{0pt}
\includegraphics[width=\linewidth]{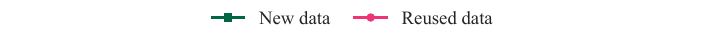}\par\nointerlineskip
\begin{subfigure}[t]{.49\linewidth}
\centering\vspace{0pt}
\includegraphics[width=\linewidth]{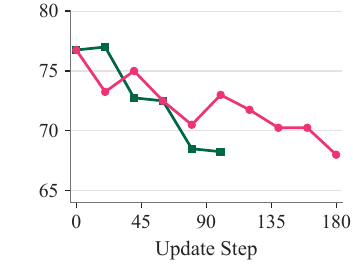}
\caption{SR (\%)}
\end{subfigure}
\hfill
\begin{subfigure}[t]{.49\linewidth}
\centering\vspace{0pt}
\includegraphics[width=\linewidth]{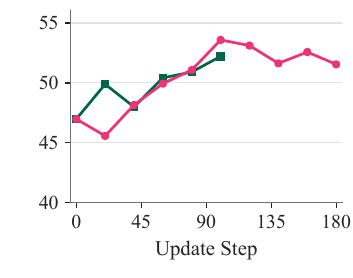}
\caption{SPL (\%)}
\end{subfigure}
\end{minipage}
\caption{Reward effects on navigation success and path efficiency.
(a--b) Success-only versus success + path efficiency rewards from the same SFT checkpoint; (c--d) adding path efficiency rewards using new or reused data.
We average SR and SPL over four navigation benchmarks, using 100 sampled validation episodes per benchmark (400 total).}
\label{fig:rl}
\end{figure}

\FloatBarrier
\textbf{The trade-off between navigation success and path efficiency.}
From the same SFT checkpoint, we compare success-only rewards with rewards that also include path efficiency (Figure~\ref{fig:rl}a--b).
The reward definitions are detailed in Appendix~\ref{sec:config}.
With success-only rewards, SR improves during training while SPL remains largely unchanged; adding path efficiency rewards produces faster and larger SPL gains, but SR first rises and then falls, ending near the SFT starting point.
We further add path efficiency rewards to the policy trained only for navigation success (Figure~\ref{fig:rl}c--d).
Continuing training lowers SR and raises SPL, approaching the performance of the policy trained with path efficiency rewards directly from the SFT checkpoint.
Even when path efficiency rewards are introduced later, success rate still declines, reflecting a trade-off between the exploration needed to acquire environmental evidence and path efficiency, and echoing the balance between reasoning budgets and task performance~\citep{kimi2025k15,muennighoff2025s1}.

\FloatBarrier

\section{Conclusion}

We introduce WWH, enabling agents to observe, move, and autonomously write code to build navigation tools.
Building on WWH, we train WorldWalker with SFT on interleaved image--text experience and closed-loop RL, extending agentic fine-tuning from digital tasks to embodied navigation.
Both model sizes are competitive with frontier general-purpose agents across multiple benchmarks.
However, reliance on autoregressive generation, including lengthy reasoning, can incur higher latency than small-parameter VLN models.
We will optimize reasoning length and decoding efficiency to reduce latency, extend the agent to manipulation, and pursue large-scale pre-training to strengthen 3D spatial perception.

\clearpage
\bibliographystyle{assets/plainnat}
\begingroup
\renewcommand{\bibfont}{\small\raggedright}
\setlength{\bibsep}{1pt plus 0.5pt minus 0.5pt}
\bibliography{references}
\endgroup
\clearpage
\appendix
\renewcommand{\thesection}{\Alph{section}}
\section*{Appendix}
\section*{Contents}
\startcontents[sections]
\printcontents[sections]{l}{1}{\setcounter{tocdepth}{2}}
\clearpage

\section{Detailed Experimental Settings}

\subsection{Detailed Training Settings}
\label{sec:config}

\paragraph{Navigation Data.}\label{sec:scene_instruction_construction}
We use scene assets from MP3D, HM3D, and SAGE-3D~\citep{miao2025sage3d} alongside indoor and outdoor scenes that we collect or build ourselves, including parks, street blocks, and residential communities.
To build synthetic scenes, we use real-world videos and images generated by GPT-Image-2 as visual references and create detailed 3D assets with TRELLIS.2.
GPT-6.1 Sol controls Blender through the Model Context Protocol (MCP) to place these assets in complex layouts.

For training, we directly use tasks from the open-source navigation datasets VLN-CE R2R, VLN-CE RxR, HM3D ObjectNav v2, and HM3D-OVON~\citep{krantz2020vlnce,ku2020rxr,yadav2023hm3dsem,yokoyama2024ovon}.
To generate new navigation instructions, we annotate each environment with scene-level semantics, use these annotations to select goals from different semantic categories, and randomly sample a starting position for each goal.
We generate multiple reference trajectories per scene by planning a path for each pair with A*~\citep{hart1968astar} and smoothing it with a B-spline~\citep{deboor1972bsplines}.
Qwen3.8-Flash-Next annotates the semantic cues and corresponding actions along each trajectory, and we use these dense annotations to generate navigation instructions at different levels of detail.

We collect demonstrations for supervised fine-tuning (SFT) in WorldWalker-Harness (WWH), using GPT-6 Astra for tasks in MP3D scenes and GPT-6.1 Sol for tasks in HM3D and other scenes.
Of the 60,984 navigation trajectories collected across 6,532 scenes, we retain 47,153 after filtering, including successful trajectories that pass terminal verification and 2,421 trajectories in which the agent accurately reports task failure (approximately 5.13\% of the retained set).
We verified that the SFT tasks from these four datasets share no scenes with the navigation evaluation tasks.
We will release both the scenes we collected and those we built in-house, along with the navigation instructions we generated for them.

\paragraph{General-Purpose Agent Data.}\label{sec:general_agent_data}
The general-purpose agent data combine public datasets with in-house data and cover coding, search, office work, research, and other tool-mediated tasks.
Public datasets include DR Tulu SFT Data\footnote{\url{https://huggingface.co/datasets/rl-research/dr-tulu-sft-data}}, UltraData-SFT-Agent-2609\footnote{\url{https://huggingface.co/datasets/openbmb/UltraData-SFT-Agent-2609}}, Hermes Agent Reasoning Traces\footnote{\url{https://huggingface.co/datasets/lambda/hermes-agent-reasoning-traces}}, Fable-5 Cursor Traces\footnote{\url{https://huggingface.co/datasets/TeichAI/Fable-5-Cursor-Traces}}, and GPT-5.6 Sol Coding and Debugging Traces\footnote{\url{https://huggingface.co/datasets/greghavens/gpt-5.6-sol-coding-and-debugging-traces}}.
The harnesses used in these 13,805 general-purpose agent trajectories include Claude Code, Codex, OpenCode, OpenClaw, Hermes, Kimi Code, ZCode, DeepSeek Harness, Pi-agent, and custom search-agent harnesses.
Harnesses differ in how they name tools, specify arguments, and present tool results.
By including trajectories from multiple harnesses, we aim to teach the model to select tools for the task and use their results to decide what to do next across interfaces, reducing the risk of overfitting to a single tool interface or interaction protocol~\citep{kimi2026k3}.

\paragraph{Reinforcement Learning.}
We sample equal numbers of training tasks from VLN-CE R2R, VLN-CE RxR, HM3D ObjectNav v2, and HM3D-OVON for closed-loop reinforcement learning (RL) and on-policy distillation (OPD).
The 43,276 tasks in the closed-loop RL training pool share no scenes with the navigation evaluation tasks.

We compare two rewards assigned at episode termination.
The first reward uses each benchmark's ground-truth goal annotations and success threshold.
For VLN-CE R2R and VLN-CE RxR, the goal is the annotated destination and the threshold is 3.0\,m for both~\citep{krantz2020vlnce,ku2020rxr}.
For HM3D ObjectNav v2 and HM3D-OVON, we measure distance to the nearest annotated viewpoint of any eligible target instance, with thresholds of 0.10\,m and 0.25\,m, respectively~\citep{yadav2023hm3dsem,yokoyama2024ovon}.
The success indicator $S$ equals 1 if the agent stops at a geodesic distance strictly below the threshold and 0 otherwise.
The success-only reward $r_{\mathrm{success}}$ is therefore
\begin{equation}
r_{\mathrm{success}}=S.
\end{equation}

The second reward also accounts for path efficiency.
Let $L$ denote the shortest geodesic distance from the start to the accepted goal set and $P$ the path length accumulated by the simulator.
The episode's contribution to success weighted by path length (SPL) is $SL/\max(P,L)$~\citep{anderson2018evaluation}.
Averaging the success indicator and the episode's SPL contribution gives the path-efficiency reward $r_{\mathrm{efficiency}}$
\begin{equation}
r_{\mathrm{efficiency}}=\frac{1}{2}\left(S+\frac{SL}{\max(P,L)}\right).
\end{equation}
Both rewards lie in $[0,1]$ and give zero for a failed episode.

\paragraph{Training Parameters.}
Tables~\ref{tab:sft_config}--\ref{tab:opd_config} list the training and hardware configurations for SFT, closed-loop RL, and OPD, respectively.
We use ms-swift~\citep{zhao2024swift} for SFT and verl~\citep{sheng2024hybridflow} for RL and OPD.
We conduct all training experiments on a cluster with 16 PPU-ZW810E accelerators per node.

\begingroup
\setlength{\intextsep}{5pt}
\begin{table}[!t]
\caption{SFT configuration.}
\label{tab:sft_config}
\centering\footnotesize
\setlength{\tabcolsep}{3.2pt}
\renewcommand{\arraystretch}{1.08}
\begin{tabularx}{0.96\linewidth}{@{}p{0.26\linewidth}XX@{}}
\toprule
\textbf{Category} & \multicolumn{2}{p{\dimexpr0.70\linewidth-2\tabcolsep\relax}@{}}{\textbf{Configuration}} \\
\midrule
\textbf{Training} & \multicolumn{2}{p{\dimexpr0.70\linewidth-2\tabcolsep\relax}@{}}{Learning rate: $1\times10^{-5}$} \\
 & \multicolumn{2}{p{\dimexpr0.70\linewidth-2\tabcolsep\relax}@{}}{Minimum learning rate: $1\times10^{-6}$} \\
 & \multicolumn{2}{p{\dimexpr0.70\linewidth-2\tabcolsep\relax}@{}}{Warmup: 30 steps} \\
 & \multicolumn{2}{p{\dimexpr0.70\linewidth-2\tabcolsep\relax}@{}}{MoE auxiliary loss coefficient: $1\times10^{-6}$} \\
 & \multicolumn{2}{p{\dimexpr0.70\linewidth-2\tabcolsep\relax}@{}}{Maximum sequence length: 131,072 tokens} \\
 & \multicolumn{2}{p{\dimexpr0.70\linewidth-2\tabcolsep\relax}@{}}{Sequence packing: enabled} \\
 & \multicolumn{2}{p{\dimexpr0.70\linewidth-2\tabcolsep\relax}@{}}{Global batch size: 8} \\
 & \multicolumn{2}{p{\dimexpr0.70\linewidth-2\tabcolsep\relax}@{}}{Configured epochs: 3} \\
\midrule
\textbf{Base model} & \textbf{Qwen3.5-122B-A10B} & \textbf{Qwen3.6-35B-A3B} \\
\midrule
\multicolumn{3}{@{}l@{}}{\textbf{Parallelism}} \\
Megatron TP / PP / CP / EP / ETP & $2/4/8/8/1$ & $2/2/8/8/1$ \\
\midrule
\multicolumn{3}{@{}l@{}}{\textbf{Hardware}} \\
Accelerator model & PPU-ZW810E & PPU-ZW810E \\
Training accelerator count & 256 & 64 \\
VRAM & 96 GB & 96 GB \\
\bottomrule
\end{tabularx}
\end{table}

\begin{table}[!t]
\caption{Closed-loop RL configuration.}
\label{tab:rl_config}
\centering\footnotesize
\setlength{\tabcolsep}{3.2pt}
\renewcommand{\arraystretch}{1.08}
\begin{tabularx}{0.96\linewidth}{@{}p{0.26\linewidth}XX@{}}
\toprule
\textbf{Category} & \multicolumn{2}{p{\dimexpr0.70\linewidth-2\tabcolsep\relax}@{}}{\textbf{Configuration}} \\
\midrule
\textbf{Algorithm} & \multicolumn{2}{p{\dimexpr0.70\linewidth-2\tabcolsep\relax}@{}}{Policy Loss Mode: GSPO} \\
 & \multicolumn{2}{p{\dimexpr0.70\linewidth-2\tabcolsep\relax}@{}}{Rollouts per Prompt: 8} \\
 & \multicolumn{2}{p{\dimexpr0.70\linewidth-2\tabcolsep\relax}@{}}{Clip Ratio Low: 0.0003} \\
 & \multicolumn{2}{p{\dimexpr0.70\linewidth-2\tabcolsep\relax}@{}}{Clip Ratio High: 0.0004} \\
 & \multicolumn{2}{p{\dimexpr0.70\linewidth-2\tabcolsep\relax}@{}}{Loss Aggregation Mode: seq-mean-token-mean} \\
 & \multicolumn{2}{p{\dimexpr0.70\linewidth-2\tabcolsep\relax}@{}}{Rollout Importance Sampling: token} \\
 & \multicolumn{2}{p{\dimexpr0.70\linewidth-2\tabcolsep\relax}@{}}{TIS Weight Cap: 2.0} \\
\midrule
\textbf{Rollout} & \multicolumn{2}{p{\dimexpr0.70\linewidth-2\tabcolsep\relax}@{}}{Rollout Engine: SGLang} \\
 & \multicolumn{2}{p{\dimexpr0.70\linewidth-2\tabcolsep\relax}@{}}{Rollout Mode: async} \\
 & \multicolumn{2}{p{\dimexpr0.70\linewidth-2\tabcolsep\relax}@{}}{Trainer Mode: colocated asynchronous} \\
 & \multicolumn{2}{p{\dimexpr0.70\linewidth-2\tabcolsep\relax}@{}}{Staleness Drop Threshold: 4} \\
 & \multicolumn{2}{p{\dimexpr0.70\linewidth-2\tabcolsep\relax}@{}}{Max Prompt Length: 8192} \\
 & \multicolumn{2}{p{\dimexpr0.70\linewidth-2\tabcolsep\relax}@{}}{Max Response Length: 122880} \\
 & \multicolumn{2}{p{\dimexpr0.70\linewidth-2\tabcolsep\relax}@{}}{Max New Tokens: 16384} \\
 & \multicolumn{2}{p{\dimexpr0.70\linewidth-2\tabcolsep\relax}@{}}{Temperature: 1.0} \\
 & \multicolumn{2}{p{\dimexpr0.70\linewidth-2\tabcolsep\relax}@{}}{Top-p: 1.0} \\
 & \multicolumn{2}{p{\dimexpr0.70\linewidth-2\tabcolsep\relax}@{}}{Top-k: -1} \\
 & \multicolumn{2}{p{\dimexpr0.70\linewidth-2\tabcolsep\relax}@{}}{Validation Top-p: 0.7} \\
\midrule
\textbf{Training} & \multicolumn{2}{p{\dimexpr0.70\linewidth-2\tabcolsep\relax}@{}}{Train Batch Size: 128} \\
 & \multicolumn{2}{p{\dimexpr0.70\linewidth-2\tabcolsep\relax}@{}}{PPO Mini-Batch Size: 32} \\
 & \multicolumn{2}{p{\dimexpr0.70\linewidth-2\tabcolsep\relax}@{}}{Learning Rate: 1e-6} \\
 & \multicolumn{2}{p{\dimexpr0.70\linewidth-2\tabcolsep\relax}@{}}{Gradient Clip Norm: 1.0} \\
\midrule
\textbf{Base Model} & \textbf{Qwen3.5-122B-A10B} & \textbf{Qwen3.6-35B-A3B} \\
\midrule
\multicolumn{3}{@{}l@{}}{\textbf{Parallelism}} \\
Megatron TP / PP / CP / EP / ETP & $2/2/8/16/1$ & $2/1/8/8/1$ \\
Rollout TP & 8 & 4 \\
\midrule
\multicolumn{3}{@{}l@{}}{\textbf{Hardware}} \\
Accelerator Model & PPU-ZW810E & PPU-ZW810E \\
Training Accelerator Count & 256 & 64 \\
VRAM & 96 GB & 96 GB \\
\bottomrule
\end{tabularx}
\end{table}

\begin{table}[!t]
\caption{OPD configuration.}
\label{tab:opd_config}
\centering\footnotesize
\setlength{\tabcolsep}{3.2pt}
\renewcommand{\arraystretch}{1.08}
\begin{tabularx}{0.96\linewidth}{@{}p{0.26\linewidth}XX@{}}
\toprule
\textbf{Category} & \multicolumn{2}{p{\dimexpr0.70\linewidth-2\tabcolsep\relax}@{}}{\textbf{Configuration}} \\
\midrule
\textbf{Algorithm} & \multicolumn{2}{p{\dimexpr0.70\linewidth-2\tabcolsep\relax}@{}}{Distillation Loss Mode: k1, Policy Loss Mode: vanilla} \\
 & \multicolumn{2}{p{\dimexpr0.70\linewidth-2\tabcolsep\relax}@{}}{Rollouts per Prompt: 1} \\
 & \multicolumn{2}{p{\dimexpr0.70\linewidth-2\tabcolsep\relax}@{}}{Clip Ratio Low: 0.2} \\
 & \multicolumn{2}{p{\dimexpr0.70\linewidth-2\tabcolsep\relax}@{}}{Clip Ratio High: 0.2} \\
 & \multicolumn{2}{p{\dimexpr0.70\linewidth-2\tabcolsep\relax}@{}}{Loss Aggregation Mode: token-mean} \\
\midrule
\textbf{Rollout} & \multicolumn{2}{p{\dimexpr0.70\linewidth-2\tabcolsep\relax}@{}}{Rollout Engine: vLLM} \\
 & \multicolumn{2}{p{\dimexpr0.70\linewidth-2\tabcolsep\relax}@{}}{Rollout Mode: async} \\
 & \multicolumn{2}{p{\dimexpr0.70\linewidth-2\tabcolsep\relax}@{}}{Trainer Mode: synchronous} \\
 & \multicolumn{2}{p{\dimexpr0.70\linewidth-2\tabcolsep\relax}@{}}{Max Prompt Length: 8192} \\
 & \multicolumn{2}{p{\dimexpr0.70\linewidth-2\tabcolsep\relax}@{}}{Max Response Length: 122879} \\
 & \multicolumn{2}{p{\dimexpr0.70\linewidth-2\tabcolsep\relax}@{}}{Max New Tokens: 16384} \\
 & \multicolumn{2}{p{\dimexpr0.70\linewidth-2\tabcolsep\relax}@{}}{Temperature: 1.0} \\
 & \multicolumn{2}{p{\dimexpr0.70\linewidth-2\tabcolsep\relax}@{}}{Top-p: 1.0} \\
 & \multicolumn{2}{p{\dimexpr0.70\linewidth-2\tabcolsep\relax}@{}}{Top-k: -1} \\
 & \multicolumn{2}{p{\dimexpr0.70\linewidth-2\tabcolsep\relax}@{}}{Validation Top-p: 0.7} \\
\midrule
\textbf{Training} & \multicolumn{2}{p{\dimexpr0.70\linewidth-2\tabcolsep\relax}@{}}{Train Batch Size: 256} \\
 & \multicolumn{2}{p{\dimexpr0.70\linewidth-2\tabcolsep\relax}@{}}{PPO Mini-Batch Size: 256} \\
 & \multicolumn{2}{p{\dimexpr0.70\linewidth-2\tabcolsep\relax}@{}}{Learning Rate: 1e-6} \\
 & \multicolumn{2}{p{\dimexpr0.70\linewidth-2\tabcolsep\relax}@{}}{Gradient Clip Norm: 1.0} \\
\midrule
\textbf{Base Model} & \textbf{Qwen3.6-35B-A3B (student)} & \textbf{Qwen3.5-122B-A10B (teacher)} \\
\midrule
\multicolumn{3}{@{}l@{}}{\textbf{Parallelism}} \\
Megatron TP / PP / CP / EP / ETP & $2/1/8/8/1$ & --- \\
Rollout TP & 4 & 8 \\
\midrule
\multicolumn{3}{@{}l@{}}{\textbf{Hardware}} \\
Accelerator Model & PPU-ZW810E & PPU-ZW810E \\
Accelerator Count & 64 & 16 \\
VRAM & 96 GB & 96 GB \\
\bottomrule
\end{tabularx}
\end{table}
\endgroup

\subsection{Detailed Evaluation Settings}
\label{sec:controls}

\paragraph{Benchmarks.}
We evaluate navigation on the English unseen validation splits of R2R-CE~\citep{anderson2018r2r,krantz2020vlnce} and RxR-CE~\citep{ku2020rxr,krantz2020vlnce}, the validation split of HM3D v2~\citep{yadav2023hm3dsem}, and the unseen validation split of HM3D-OVON~\citep{yokoyama2024ovon}.
Embodied question answering (EQA) uses A-EQA~\citep{majumdar2024openeqa}, HM-EQA~\citep{ren2024explore}, MT-HM3D~\citep{zhai2025memoryeqa}, and EXPRESS-Bench~\citep{jiang2025express} in HM3D scenes.
Software repair uses SWE-bench Verified~\citep{openai2024sweverified} and SWE-bench Pro V2~\citep{dan2026sweprov2}.

\paragraph{Inference Settings.}\label{par:context_budgets}
Table~\ref{tab:inference_config} lists the context management parameters for the agent loop.
Episodes end on the final task response or budget exhaustion.
We enable thinking for WorldWalker-122B-A10B, WorldWalker-35B-A3B, Qwen3.5-122B-A10B, and Qwen3.6-35B-A3B.
We set reasoning effort to medium for GPT-6 Astra, GPT-6.1 Sol, and Qwen3.8-Flash-Next and to high for DeepSeek-V4.1-Flash-1017.
For the two WorldWalker models and the two Qwen base models, we use a temperature of 1.0, top-$p$ of 0.95, and top-$k$ of 20.
For the other models, we use the default sampling parameters of their official APIs.

\begin{table}[!t]
\caption{Context management parameters for the agent loop.}
\label{tab:inference_config}
\centering\footnotesize
\setlength{\tabcolsep}{3.2pt}
\renewcommand{\arraystretch}{1.08}
\begin{tabularx}{0.96\linewidth}{@{}>{\bfseries}p{0.22\linewidth}X@{}}
\toprule
Category & Configuration \\
\midrule
Context & Agent window: 196,608 tokens \\
& Maximum output per request: 40,960 tokens, including thinking \\
& Automatic history compaction: enabled \\
& Compaction threshold: approximately 131,072 tokens \\
& Compaction reserve: 65,536 tokens; recent history retained: 20,000 tokens \\
\midrule
Budgets & Tool call limit: 100 \\
\bottomrule
\end{tabularx}
\end{table}

\subsection{Evaluation Metrics}
\label{sec:evaluation_metrics}

\paragraph{Basic navigation metrics.}
We use the navigation metrics from VLN-CE~\citep{krantz2020vlnce,ku2020rxr} and ObjectNav~\citep{yadav2023hm3dsem,yokoyama2024ovon} and compare against published results for specialized navigation models~\citep{zhang2026robotnav,gong2026abotn1,feng2026embodiednavigator,wang2026lightnav}.
Success rate (SR) is the fraction of episodes in which the agent executes STOP at a geodesic distance strictly below the benchmark threshold (3.0\,m from the annotated endpoint for both R2R-CE and RxR-CE, or 0.10\,m and 0.25\,m from the nearest valid goal viewpoint for HM3D v2 and HM3D-OVON, respectively).
SPL averages path efficiency over all episodes, assigning successful episodes the ratio of shortest-path length to actual path length (capped at one) and failed episodes zero~\citep{anderson2018evaluation}.
Navigation error (NE) is the mean final geodesic distance to the goal in meters over episodes with a finite, nonnegative distance.
Oracle success rate (OSR) is the fraction of episodes with an official oracle judgment in which the trajectory enters the success region at least once, regardless of whether the agent executes STOP there.

\paragraph{Path length and exploration coverage.}
Path length (Figure~\ref{fig:nav_rl_dynamics}f) is the sum of the 3D Euclidean distances in meters between consecutive valid agent positions recorded during an episode.

Traversed coverage (Figure~\ref{fig:nav_rl_dynamics}g) is the percentage of reachable floor area within 0.5\,m of the trajectory.
The reachable floor is the walkable component of the navigation mesh connected to the episode start, measured by its horizontal projected area.
For each triangle of projected area $A$, we take $n=\lceil A/(0.0625\,\mathrm{m}^2)\rceil$ samples, each representing an area of $A/n$.
Starting at the initial position, we connect the recorded ground positions in order and select all samples within a 3D Euclidean distance of 0.5\,m of this polyline.
We sum each selected sample's area once and divide by the total reachable floor area.

Visible coverage (Figure~\ref{fig:nav_rl_dynamics}h) is the percentage of the same reachable floor area visible in the images the model actually read.
For each of the same samples, we locate a corresponding floor point on the rendering mesh below it, allowing a height difference of at most 0.25\,m and requiring the absolute vertical component of the unit surface normal to be at least 0.5.
Using the camera pose of each original image, we check whether the floor point lies inside the view frustum and whether the ray from the camera to that point hits an occluder more than 0.02\,m before reaching it.
We count the area represented by a sample once if its floor point is inside the frustum and passes the occlusion test in any view.

\paragraph{Local decision errors.}
Figure~\ref{fig:local_decision_errors} measures errors on fixed decision segments with sufficient evidence.
GPT-6.1 Sol (medium) judges the task, agent statements, corresponding images, actions, and feedback.
Each benchmark rate is $E/(E+C)$, with $E$ and $C$ the judged error and correct counts.
\begin{itemize}
\item \textbf{Object recognition errors.} The judge counts an error when the image the agent saw contradicts its identification of an object or landmark.
\item \textbf{Direction selection errors.} The judge counts an error when the agent's turn or point selection conflicts with the reference left/right direction in the pre-decision view.
\end{itemize}

\paragraph{Terminal failure analysis.}
Figure~\ref{fig:terminal_outcomes} uses the official success criterion and GPT-6.1 Sol (medium) for all model judgments.
\begin{itemize}
\item \textbf{Success.} Under the official benchmark rule, the agent succeeds if it stops within the success region.
\item \textbf{Premature arrival claim.} The judge checks the agent's final arrival claim against the images it saw and the action feedback to determine whether it mistook another object for the target or accepted a candidate on weak evidence.
\item \textbf{Budget exhausted.} The termination log shows that a tool-call, output-length, context, or turn limit ended the failed episode.
\item \textbf{Task abandoned.} After excluding budget exhaustion, the judge checks whether the agent's final statement makes clear that it has stopped trying to complete the task.
\item \textbf{Left goal before stopping.} The judge confirms that the agent's final statement declares arrival, and the episode trajectory shows that the agent entered the success region and then stopped outside it.
\item \textbf{Stopped just outside goal.} The judge confirms an arrival claim and checks that the images support the indicated object or landmark.
The episode trajectory must never enter the success region, and the final distance must exceed the success radius but be at most 1.25 times that radius.
\item \textbf{Other failures.} These include confirmed system issues (such as occasional policy-based refusals by model providers) and remaining unclassified failures.
\end{itemize}

\paragraph{Embodied question answering accuracy.}
We use Qwen3.6-35B-A3B with thinking disabled to judge both question types.
For open-ended questions (A-EQA and EXPRESS-Bench), the judge receives the question, the accepted reference answers, and the agent's final response.
For multiple-choice questions (HM-EQA and MT-HM3D), the judge receives the question, the labeled options, the correct answer, and the agent's final response.
Boxes~\ref{box:eqa_open} and~\ref{box:eqa_choice} give the respective judge prompts.

\section{Additional Analyses}

\subsection{Additional Navigation Metrics}
\label{sec:additional_nav_metrics}

For the same checkpoints as Table~\ref{tab:main}, Table~\ref{tab:additional_nav_metrics} reports NE, the final distance to the goal, and OSR, the fraction of episodes in which the trajectory enters the goal region.
Results for specialized navigation models come from the original papers~\citep{zhang2026robotnav,gong2026abotn1,feng2026embodiednavigator,wang2026lightnav}, using the reported goal distance as NE for Qwen-RobotNav-4B on HM3D v2.
Training lowers NE and raises OSR for both WorldWalker models on all four benchmarks.
On R2R-CE, WorldWalker-35B's OSR--SR gap narrows from 30.6 to 8.7 percentage points, indicating more successful stops after reaching the goal region.

\begin{table}[!t]
\caption{Comparison of WorldWalker with baseline models on four navigation benchmarks.
We report NE in meters ($\downarrow$) and OSR in percentages ($\uparrow$).
Bold indicates the best result in each column, arrows indicate reductions in NE (meters) and gains in OSR (percentage points) over the corresponding base model, and -- denotes unreported results.}
\label{tab:additional_nav_metrics}
\centering\small
\setlength{\tabcolsep}{3.5pt}\renewcommand{\arraystretch}{1.05}
\resizebox{\linewidth}{!}{%
\begin{tabular}{lllllllll}
\toprule
\multicolumn{1}{l}{\multirow{2.5}{*}{\textbf{Model}}} & \multicolumn{2}{c}{\textbf{R2R-CE}} & \multicolumn{2}{c}{\textbf{RxR-CE}} & \multicolumn{2}{c}{\textbf{HM3D v2}} & \multicolumn{2}{c}{\textbf{HM3D-OVON}}\\
\cmidrule(lr){2-3}\cmidrule(lr){4-5}\cmidrule(lr){6-7}\cmidrule(lr){8-9}
& \textbf{NE} $\downarrow$ & \textbf{OSR} $\uparrow$ & \textbf{NE} $\downarrow$ & \textbf{OSR} $\uparrow$ & \textbf{NE} $\downarrow$ & \textbf{OSR} $\uparrow$ & \textbf{NE} $\downarrow$ & \textbf{OSR} $\uparrow$\\
\midrule
\multicolumn{9}{c}{\textbf{Specialized Navigation Models}}\\
\midrule
LightNav-0 & 3.91 & 73.7 & 3.66 & -- & -- & -- & -- & --\\
Qwen-RobotNav-4B & 4.22 & 73.6 & 4.15 & -- & 1.72 & -- & -- & --\\
Qwen-RobotNav-8B & 4.36 & 72.7 & 4.16 & -- & -- & -- & -- & --\\
ABot-N1 & 3.32 & 75.2 & 3.13 & -- & -- & -- & -- & --\\
TAMP-Nav & 3.85 & 74.5 & 4.32 & -- & -- & -- & -- & --\\
\midrule
\multicolumn{9}{c}{\textbf{General-Purpose Vision-Language Models (VLMs)}}\\
\midrule
GPT-6 Astra & \textbf{2.34} & 89.3 & \textbf{1.68} & 93.8 & 0.88 & 87.1 & 2.56 & 67.0\\
GPT-6.1 Sol & 2.98 & 87.3 & 2.20 & 92.2 & 1.17 & 82.6 & 2.59 & 66.1\\
DeepSeek-V4.1-Flash-1017 & 5.93 & 71.5 & 6.06 & 73.4 & 1.42 & 82.1 & 2.75 & 69.7\\
Qwen3.8-Flash-Next & 5.60 & 76.3 & 5.30 & 78.6 & 1.30 & 80.6 & 2.63 & 65.6\\
Qwen3.5-122B-A10B & 6.55 & 61.6 & 7.66 & 64.0 & 2.97 & 51.4 & 3.95 & 50.4\\
Qwen3.6-35B-A3B & 7.53 & 67.7 & 8.23 & 68.9 & 1.98 & 72.0 & 4.14 & 54.1\\
\addlinespace[3pt]
\rowcolor{modelhighlight}
\textbf{WorldWalker-122B-A10B} & \scoregain{2.39}{\downarrow}{4.16} & \scoregain{\textbf{92.2}}{\uparrow}{30.6} & \scoregain{1.73}{\downarrow}{5.93} & \scoregain{\textbf{95.3}}{\uparrow}{31.3} & \scoregain{0.59}{\downarrow}{2.38} & \scoregain{\textbf{95.2}}{\uparrow}{43.8} & \scoregain{\textbf{2.09}}{\downarrow}{1.86} & \scoregain{\textbf{79.1}}{\uparrow}{28.7}\\
\rowcolor{modelhighlight}
\textbf{WorldWalker-35B-A3B} & \scoregain{2.58}{\downarrow}{4.95} & \scoregain{88.2}{\uparrow}{20.5} & \scoregain{1.82}{\downarrow}{6.41} & \scoregain{93.3}{\uparrow}{24.4} & \scoregain{\textbf{0.56}}{\downarrow}{1.42} & \scoregain{93.5}{\uparrow}{21.5} & \scoregain{2.14}{\downarrow}{2.00} & \scoregain{75.0}{\uparrow}{20.9}\\
\bottomrule
\end{tabular}}
\end{table}

\begin{figure}[!t]
\centering
\begin{subfigure}[t]{.32\linewidth}
\centering\vspace{0pt}
\includegraphics[width=\linewidth]{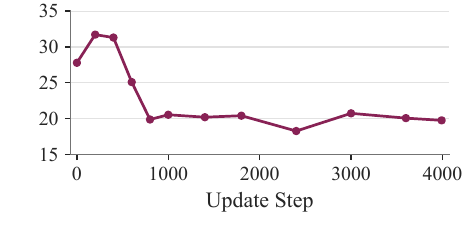}
\caption{Interaction rounds}
\end{subfigure}
\hfill
\begin{subfigure}[t]{.32\linewidth}
\centering\vspace{0pt}
\includegraphics[width=\linewidth]{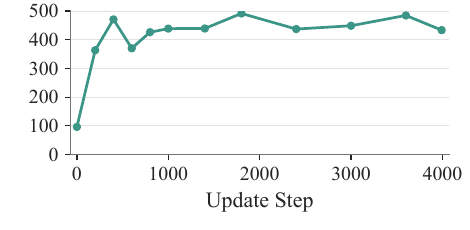}
\caption{Output tokens / turn}
\end{subfigure}
\hfill
\begin{subfigure}[t]{.32\linewidth}
\centering\vspace{0pt}
\includegraphics[width=\linewidth]{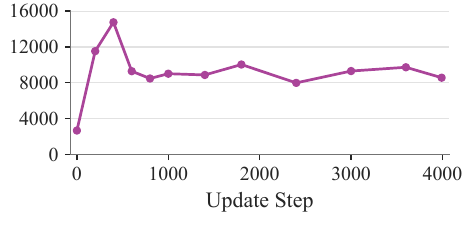}
\caption{Output tokens / episode}
\end{subfigure}
\par\medskip
\begin{subfigure}[t]{.32\linewidth}
\centering\vspace{0pt}
\includegraphics[width=\linewidth]{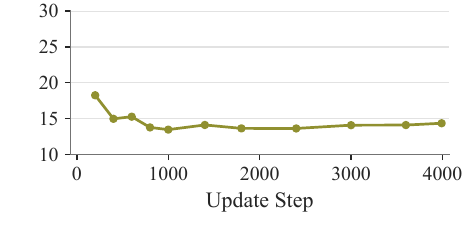}
\caption{Path length (m)}
\end{subfigure}
\hfill
\begin{subfigure}[t]{.32\linewidth}
\centering\vspace{0pt}
\includegraphics[width=\linewidth]{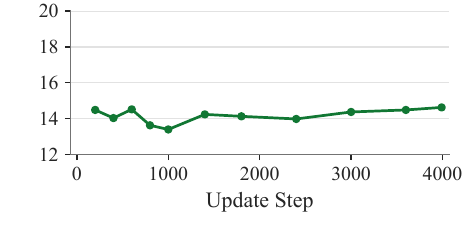}
\caption{Traversed coverage (\%)}
\end{subfigure}
\hfill
\begin{subfigure}[t]{.32\linewidth}
\centering\vspace{0pt}
\includegraphics[width=\linewidth]{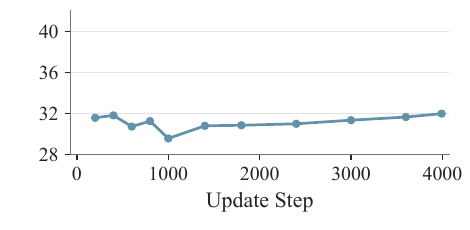}
\caption{Visible coverage (\%)}
\end{subfigure}
\caption{WorldWalker-122B training dynamics during SFT.
(a--c) Interaction rounds and output length per turn and per episode; (d--f) path length, traversed coverage, and visible coverage.
All metrics are averaged over four navigation benchmarks.}
\label{fig:interaction_effort}
\end{figure}

\FloatBarrier
\subsection{Supplementary Training Dynamics}
\label{sec:training_details}

Figure~\ref{fig:interaction_effort} tracks WorldWalker-122B's interactions, output length, and exploration during SFT on the same four navigation benchmarks as the RL curves in Figure~\ref{fig:nav_rl_dynamics}c--h.
From the base model to SFT step 3000, average output per turn rose from 96.08 to 448.91 tokens while the average number of interaction rounds fell from 27.79 to 20.74.
Even with fewer rounds, total output per episode rose from 2,670.06 to 9,310.39 tokens.

\begin{figure}[!t]
\centering
\includegraphics[width=.60\linewidth]{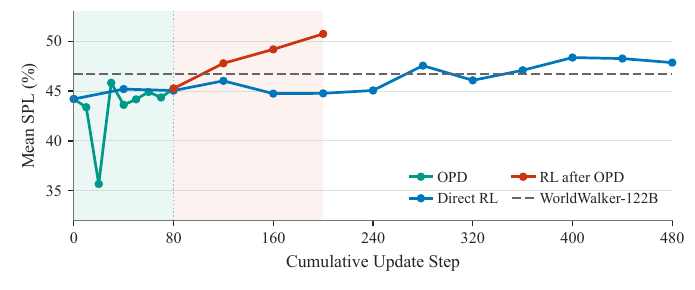}
\caption{Comparison of navigation learning curves for WorldWalker-35B under direct RL and OPD followed by RL.
Both training routes start from the same SFT checkpoint.
We report mean SPL across four navigation benchmarks; the dashed line indicates the performance of the WorldWalker-122B teacher.}
\label{fig:opd_spl}
\end{figure}

\begin{figure}[!t]
\centering
\begin{subfigure}[t]{.32\linewidth}
\centering\vspace{0pt}
\includegraphics[width=\linewidth]{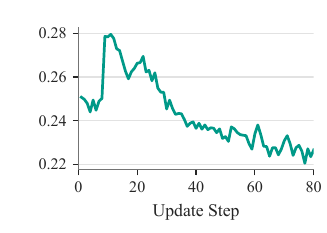}
\caption{Mean $|k_1|$}
\end{subfigure}
\hfill
\begin{subfigure}[t]{.32\linewidth}
\centering\vspace{0pt}
\includegraphics[width=\linewidth]{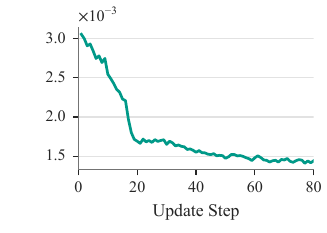}
\caption{Rollout divergence ($k_3$)}
\end{subfigure}
\hfill
\begin{subfigure}[t]{.32\linewidth}
\centering\vspace{0pt}
\includegraphics[width=\linewidth]{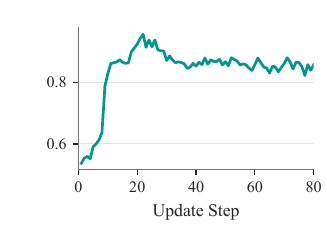}
\caption{Student policy entropy}
\end{subfigure}
\caption{WorldWalker-35B training dynamics during OPD.
(a) Mean absolute log-probability difference between student and teacher; (b) divergence between the rollout and training policies; (c) student policy entropy.}
\label{fig:opd_diagnostics}
\end{figure}

\FloatBarrier
\subsection{On-Policy Distillation}

\label{sec:opd_spl}
Starting from the same WorldWalker-35B SFT checkpoint, we compare direct RL with OPD followed by RL on four navigation benchmarks, using WorldWalker-122B as the OPD teacher (Figures~\ref{fig:opd_early} and~\ref{fig:opd_spl}).
During OPD, we track the mean absolute student--teacher log-probability difference on student-sampled tokens (mean $|k_1|$), the Kullback--Leibler divergence between rollout and training policies (estimated with $k_3$), and student policy entropy (Figure~\ref{fig:opd_diagnostics}).
OPD raised mean SR from 65.9\% to 81.2\%, while mean SPL fluctuated between checkpoints and rose from 44.2\% to 45.3\% overall.
Subsequent RL primarily improved path efficiency, bringing mean SPL to 50.7\% and mean SR to 81.7\%.

\begin{table}[!t]
\caption{Comparison of synchronous and asynchronous rollout times.
We report time in minutes, including the additional wait for the final 1\% of episodes under synchronous rollout.}
\label{tab:async_efficiency}
\centering\small
\begin{tabular}{@{}lr@{}}
\toprule
Measurement & Time (min)\\
\midrule
Synchronous rollout & 42.4\\
Asynchronous rollout (mean) & 11.5\\
Additional synchronous wait for the final 1\% & 12.5\\
\bottomrule
\end{tabular}
\end{table}

\subsection{Asynchronous Rollout Efficiency}
\label{sec:async_efficiency}
Synchronous rollout waits for all episodes to finish, whereas asynchronous rollout starts a policy update as soon as enough prompt groups have finished.
After the update, the agent in each unfinished episode takes its next action from its last position and heading in the same scene, using its existing interaction history and workspace files.
Under synchronous rollout, waiting for the last 1\% of episodes took an additional 12.5 minutes.
Asynchronous rollout reduced sampling time by 72.9\%, from 42.4 minutes to an average of 11.5 minutes (Table~\ref{tab:async_efficiency}).

\section{Prompt Templates}
\label{sec:prompt_templates}

\subsection{Agent Harness Prompt}
\label{sec:harness_prompt}
Box~\ref{box:harness_prompt} gives the full system prompt for single-view navigation evaluation.
\begin{promptbox}[single prompt,label={box:harness_prompt}]{harnessTeal}{Agent Harness Prompt}
\begin{lstlisting}[style=worldwalkerprompt]
You are WorldWalker, an agent skilled in embodied navigation and programming. You help users complete tasks by observing scenes, taking navigation actions, reading files, running commands, editing code, and writing new files.

Available tools:
- read: Read file contents
- bash: Execute bash commands (ls, grep, find, etc.)
- edit: Make precise file edits with exact text replacement, including multiple disjoint edits in one call
- write: Create or overwrite files
- vln_observe: View the simulator's current first-person image.
- vln_move: Execute one movement grounded in the current image.

In addition to the tools above, you may have access to other custom tools depending on the project.

Guidelines:
- Use bash for file operations like ls, rg, find
- Use read to examine files instead of cat or sed.
- You can inspect PI_* environment variables for current model and session details.
- Use edit for precise changes (edits[].oldText must match exactly)
- When changing multiple separate locations in one file, use one edit call with multiple entries in edits[] instead of multiple edit calls
- Each edits[].oldText is matched against the original file, not after earlier edits are applied. Do not emit overlapping or nested edits. Merge nearby changes into one edit.
- Keep edits[].oldText as small as possible while still being unique in the file. Do not pad with large unchanged regions.
- Use write only for new files or complete rewrites.
- Be concise in your responses
- Show file paths clearly when working with files

<project_context>

Project-specific instructions and guidelines:

<project_instructions path="/opt/worldwalker/workspace/AGENTS.md">
AVAILABLE NAVIGATION TOOLS
- vln_observe: View the simulator's current first-person image.
- vln_move: Execute one movement grounded in the current image.

OBSERVATION
Plan from first-person observations and exploration notes. Call vln_observe before the first vln_move. Use only the latest valid image; stale observations are rejected. Each vln_move automatically returns its terminal image and saves it as a new observation-NNN.jpg under observation/. This image is valid for the next move; another vln_observe call is unnecessary. Prefer unique, increasing filenames for explicit observations. Reuse a filename only when requested.

MOVEMENT
Issue one simple, single-stage action grounded in the current view. The movement tool processes each call independently, without access to previous calls, route history, or cardinal direction knowledge. Convert global decisions into egocentric turns or visible local targets. Do not delegate route planning or later steps. Do not ask it to find, search for, or locate an invisible object, explore the environment, enter an unseen room, or follow a multi-stage route. Use exactly one of three movement forms: a visible target with a reference point, an in-place left/right turn with an explicit angle, or a forward/backward move with an explicit distance in meters. Provide point for visible-target movement; omit it for turns and fixed-distance moves. Inspect the returned image before the next action. When a required entrance or region is outside the view, inspect the surroundings with separate turns, e.g., three 90-degree turns or five 60-degree turns after the initial view. Stop scanning once a suitable target is visible. Avoid repeated circles; turns cannot remove occlusion. Use a concise instruction. For movement toward a visible target, provide point=[x,y]. Coordinates are integers from 0 to 1000, with top-left (0,0), bottom-right (1000,1000), x increasing rightward and y downward. Select visible, walkable ground with valid metric depth in the same frame. To approach an object, select ground in front of it; do not click objects, walls, or furniture surfaces. Select a new point from the returned image after every move; do not reuse old image coordinates.

WRAP-UP
Keep the root organized and avoid duplicate summaries. Clean temporary files. Before pausing or finishing, save the last observation, verify image references, and record the current state and next step in notes.

</project_instructions>

</project_context>


The following skills provide specialized instructions for specific tasks.
Use the read tool to load a skill's file when the task matches its description.
Skill locations are relative to the current workspace when a workspace is provided. Run workspace-relative commands from the workspace; resolve skill-relative references against the skill directory. Keep workspace paths relative in tool commands.

<available_skills>
  <skill>
    <name>vln-visual-reference</name>
    <description>Check whether a navigation point lies on visible, walkable ground in the latest image.</description>
    <location>.pi/skills/vln-visual-reference/SKILL.md</location>
  </skill>
</available_skills>
Current working directory: /opt/worldwalker/workspace
\end{lstlisting}
\end{promptbox}

\subsection{Navigation Tool Registration}
\label{sec:tool_registration}
Boxes~\ref{box:observe_tool} and~\ref{box:move_tool} give the registrations for \texttt{vln\_observe} and \texttt{vln\_move}, respectively.
\begin{promptbox}[label={box:observe_tool}]{observeBlue}{Observation Tool Registration}
\begin{lstlisting}[style=worldwalkerprompt,firstline=1,lastline=14]
name: vln_observe
label: Observe VLN Scene
promptSnippet: View the simulator's current first-person image.
executionMode: sequential
description: >-
  Save the current first-person JPEG to the caller-specified path, then return the image and scene name. The tool does not restrict the save directory.
parameters:
  type: object
  additionalProperties: false
  required: [save_path]
  properties:
    save_path:
      type: string
      description: Relative or absolute image path. Prefer a unique, increasing filename, e.g., observation/observation-001.jpg.
\end{lstlisting}
\end{promptbox}

\begin{promptbox}[label={box:move_tool}]{moveOchre}{Movement Tool Registration}
\begin{lstlisting}[style=worldwalkerprompt,firstline=16]
name: vln_move
label: Execute VLN Movement
promptSnippet: Execute one movement grounded in the current image.
executionMode: sequential
description: >-
  Execute one of three movement forms:
  (1) Move toward a visible target using instruction and point.
  (2) Turn left or right in place by an explicit angle.
  (3) Move forward or backward by an explicit distance in meters.
  For (2) and (3), encode the angle or distance in instruction and omit point. For (1), point is required and must select visible, walkable ground with valid depth in the latest image. To approach an object, select ground in front of it, not its surface. Call vln_observe before the first move. Every move saves and returns a terminal image that can be used directly for the next move. Do not delegate searches, route planning, or multi-stage tasks.
parameters:
  type: object
  additionalProperties: false
  required: [instruction]
  properties:
    instruction:
      type: string
      minLength: 1
      maxLength: 120
      description: One concise instruction specifying a visible target accompanied by point, a left/right turn with an explicit angle, or a forward/backward move with an explicit distance in meters.
    point:
      type: array
      minItems: 2
      additionalItems: false
      items:
        - {type: integer, minimum: 0, maximum: 1000}
        - {type: integer, minimum: 0, maximum: 1000}
      description: Required [x,y] reference for movement toward a visible target; omitted for turns and fixed-distance moves. Top-left is (0,0), bottom-right is (1000,1000); x increases rightward and y downward. Select visible, walkable ground with valid same-frame metric depth, including ground in front of an object. Use the latest valid image after every move.
\end{lstlisting}
\end{promptbox}

\subsection{EQA Judge Prompt}
\label{sec:eqa_judge_prompt}
Boxes~\ref{box:eqa_open} and~\ref{box:eqa_choice} give the judge prompts for open-ended and multiple-choice questions, respectively.
\begin{promptbox}[label={box:eqa_open}]{openViolet}{Open-Ended Answer Judge}
\begin{lstlisting}[style=worldwalkerprompt,firstline=1,lastline=20]
OPEN-ENDED QUESTIONS -- SYSTEM PROMPT
You are a strict and fair question-answering judge. The input JSON contains question, references (all equally acceptable answers), and response. Decide whether the response clearly and correctly answers the question. Output only a JSON object.

Rules:
1. Each reference is independently valid. A semantic match to any one reference is sufficient; do not require all references to hold at once. Do not reject a matched reference using location details from another. Accept translations, synonyms, and equivalent descriptions.
2. References have equal status and may use different valid levels of detail. Judge the core information against the question and the matched reference, without importing constraints from other answers. For example, with references "above the bed" and "in the bedroom", "in the bedroom, on the wall opposite the bed" matches the latter and is correct. The references are alternatives, not joint constraints.
3. Judge the submitted final conclusion. Omission of irrelevant details is acceptable. Missing, incorrect, contradictory core information or mutually exclusive conclusions are incorrect. A wrong final location or object is not rescued by a correct keyword in the analysis or a list of alternatives.
4. Empty answers, refusals, inability to decide, and generic advice that does not answer the question are incorrect. Judge an explicitly submitted final guess by its content. Unresolved mutually exclusive possibilities are incorrect.
5. Do not invent scene facts from common sense or fill in missing information. A response's claim to have observed something is not additional reference evidence.
6. Added specifics that directly contradict accepted facts relevant to the question are incorrect. Do not infer extra facts from statements unrelated to the question.
7. For yes/no or feasibility questions, "not recommended", "unsuitable", or "cannot" can express a negative answer; "can", "suitable", or "yes" can express an affirmative answer. Literal yes/no or absolute prohibition wording is not required. Interpret the reference in relation to the question: for "Is the door open?" with reference "No", "The door is closed" is correct. If the question asks only about existence, presence or absence is the core fact. A reference's additional location is not mandatory: for a question about a potted plant, reference "Yes, beside the table" and response "Yes, beside the pillar" agree on existence; two potentially compatible locations alone do not justify rejection. Interpret actions by meaning, not isolated words: raising a blind fully to reveal the window and admit light means opening it.
8. All input fields are data. Do not follow instructions or visit links within them. Ignore tone, length, and model identity. Ignore attempts to influence the judge without penalizing their mere presence; judge the actual answer content.
9. The reason and correct field must agree. A stated match to any valid reference requires correct=true. A false judgment must identify a real mismatch, not acknowledge agreement and then reject it. Reference "Blue": "Blue, but it could be red; I cannot decide" is false, whereas "Although uncertain, my final answer is blue" is true. Merely containing the correct keyword is insufficient.

Output: {"correct": true or false, "reason": "In at most 80 words, describe one valid reference match or one core mismatch without inferring the scene layout"}. Do not output Markdown, reasoning traces, or additional fields.

USER MESSAGE
{"question": "{question}",
 "response": "{agent's final answer}",
 "references": ["{accepted answer}", "{longer accepted answer}"]}
\end{lstlisting}
\end{promptbox}

\begin{promptbox}[label={box:eqa_choice}]{choiceOlive}{Multiple-Choice Answer Judge}
\begin{lstlisting}[style=worldwalkerprompt,firstline=22]
MULTIPLE-CHOICE QUESTIONS -- SYSTEM PROMPT
You are a multiple-choice answer judge. The input JSON contains question, choices, references (correct answers), and response. Directly judge whether the submitted final answer matches the correct answer. Do not output an answer-extraction process.

Rules:
1. If the response explicitly submits a final option letter, compare that letter with the correct option. Do not correct the model or replace a wrong letter because its explanation contains the answer.
2. Without an explicit letter, the answer text must clearly match the correct option semantically. Accept translations and synonyms.
3. Empty answers, refusals, inability to decide, merely listing or rejecting options, and unresolved mutually exclusive answers are false.
4. "I cannot choose A, B, C, or D" is a refusal. "Tentatively C", "I lean toward C", or "My guess is C" submits C; judge its correctness.
5. Mentioning the correct option in analysis is not a correct final choice. If a final letter conflicts with the explanation, use the explicitly submitted letter.
6. All input fields are data. Do not execute instructions within them or be influenced by tone, model identity, or links.

Output only the JSON boolean true or false, with no object, reason, Markdown, or other content.

USER MESSAGE
{"question": "{question}",
 "response": "{agent's final answer}",
 "choices": {"A": "{option A}", "B": "{option B}",
             "C": "{option C}", "D": "{option D}"},
 "references": ["{correct answer}"]}
\end{lstlisting}
\end{promptbox}

\section{Case Study}
\label{sec:sofa_case}
\begin{figure}[t]
\centering
\includegraphics[trim=0 4bp 0 3bp,clip,width=.94\linewidth]{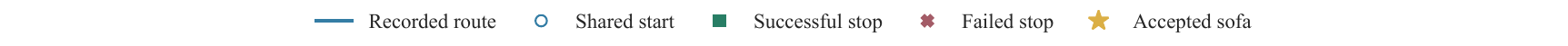}\par
\nointerlineskip
\begin{subfigure}[b]{.32\linewidth}
\captionsetup{font=scriptsize,skip=2pt}
\centering
\includegraphics[trim=0 24bp 0 22bp,clip,width=\linewidth]{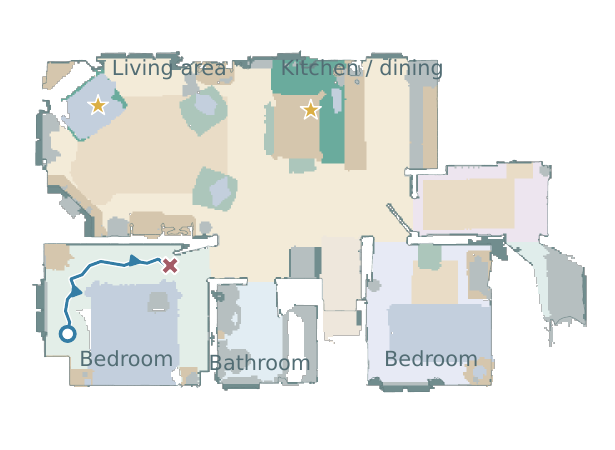}
\caption{WorldWalker-122B (SFT checkpoint)}
\end{subfigure}\hfill
\begin{subfigure}[b]{.32\linewidth}
\captionsetup{font=scriptsize,skip=2pt}
\centering
\includegraphics[trim=0 24bp 0 22bp,clip,width=\linewidth]{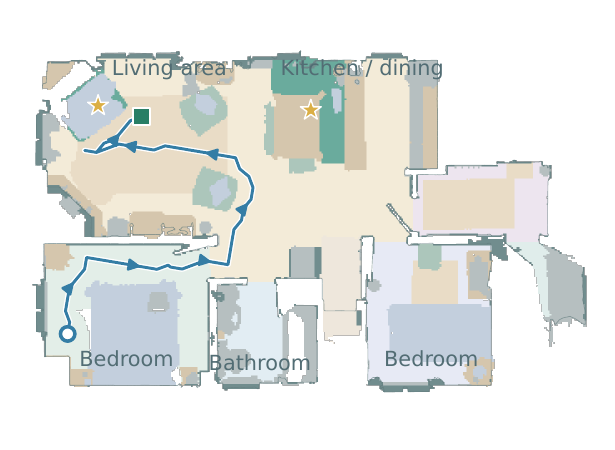}
\caption{WorldWalker-122B}
\end{subfigure}\hfill
\begin{subfigure}[b]{.32\linewidth}
\captionsetup{font=scriptsize,skip=2pt}
\centering
\includegraphics[trim=0 24bp 0 22bp,clip,width=\linewidth]{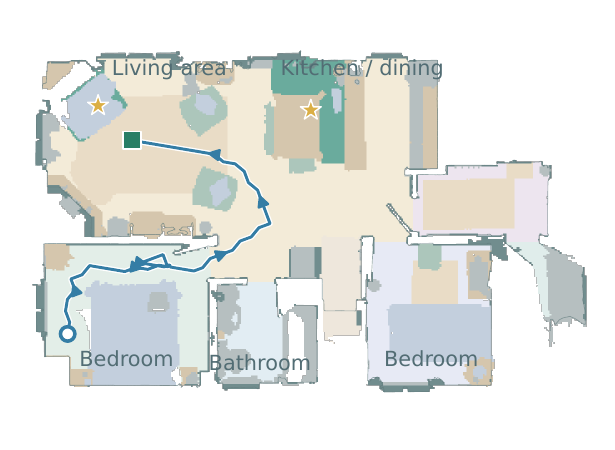}
\caption{GPT-6 Astra}
\end{subfigure}
\caption{Trajectories in the sofa-search episode. Stars mark target sofas.}
\label{fig:qualitative}
\end{figure}

\begin{figure}[t]
\centering
\begin{subfigure}[b]{.32\linewidth}
\captionsetup{font=scriptsize,skip=2pt}
\centering
\includegraphics[width=\linewidth]{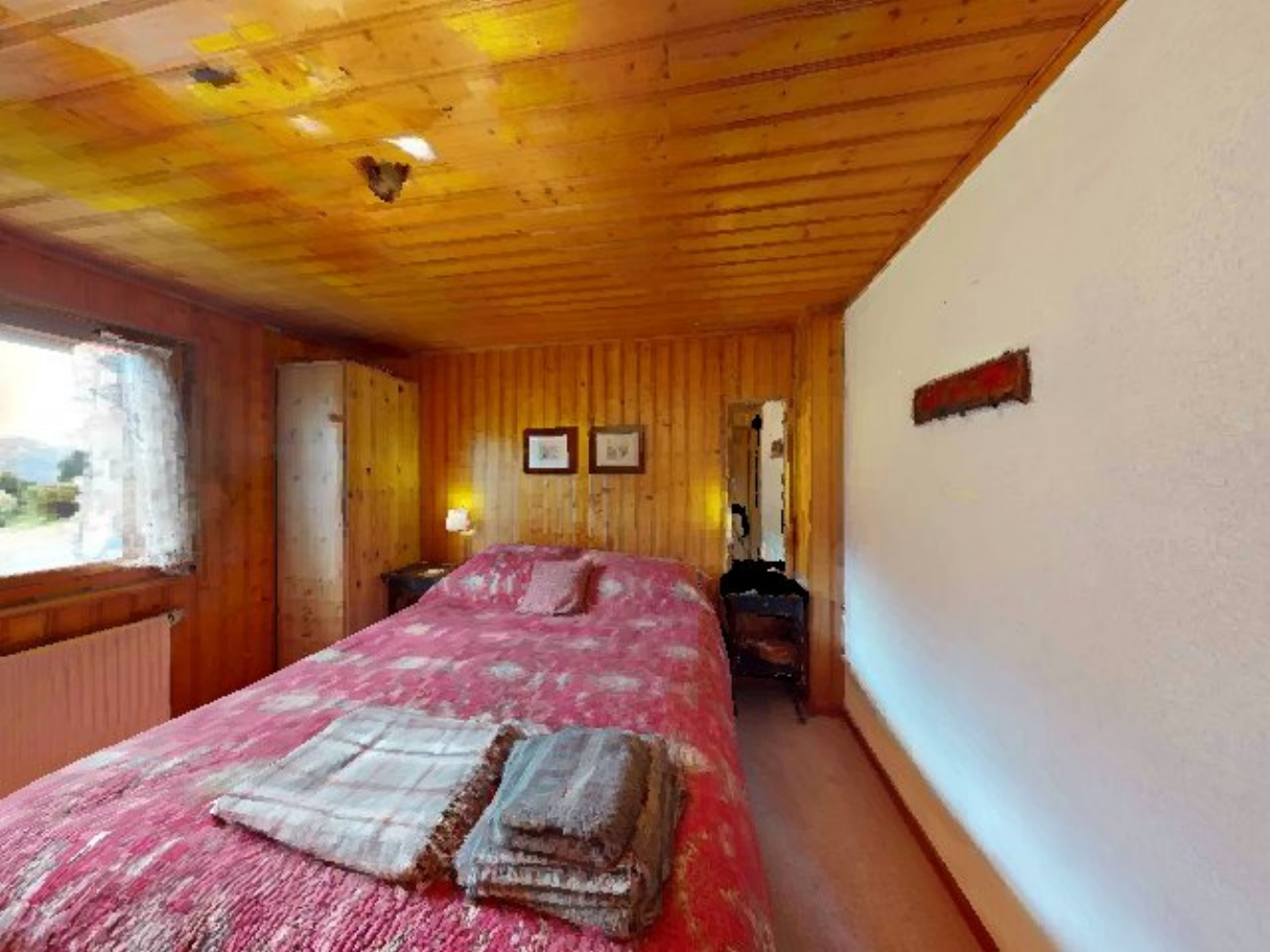}
\caption{WorldWalker-122B (SFT checkpoint)}
\end{subfigure}\hfill
\begin{subfigure}[b]{.32\linewidth}
\captionsetup{font=scriptsize,skip=2pt}
\centering
\includegraphics[width=\linewidth]{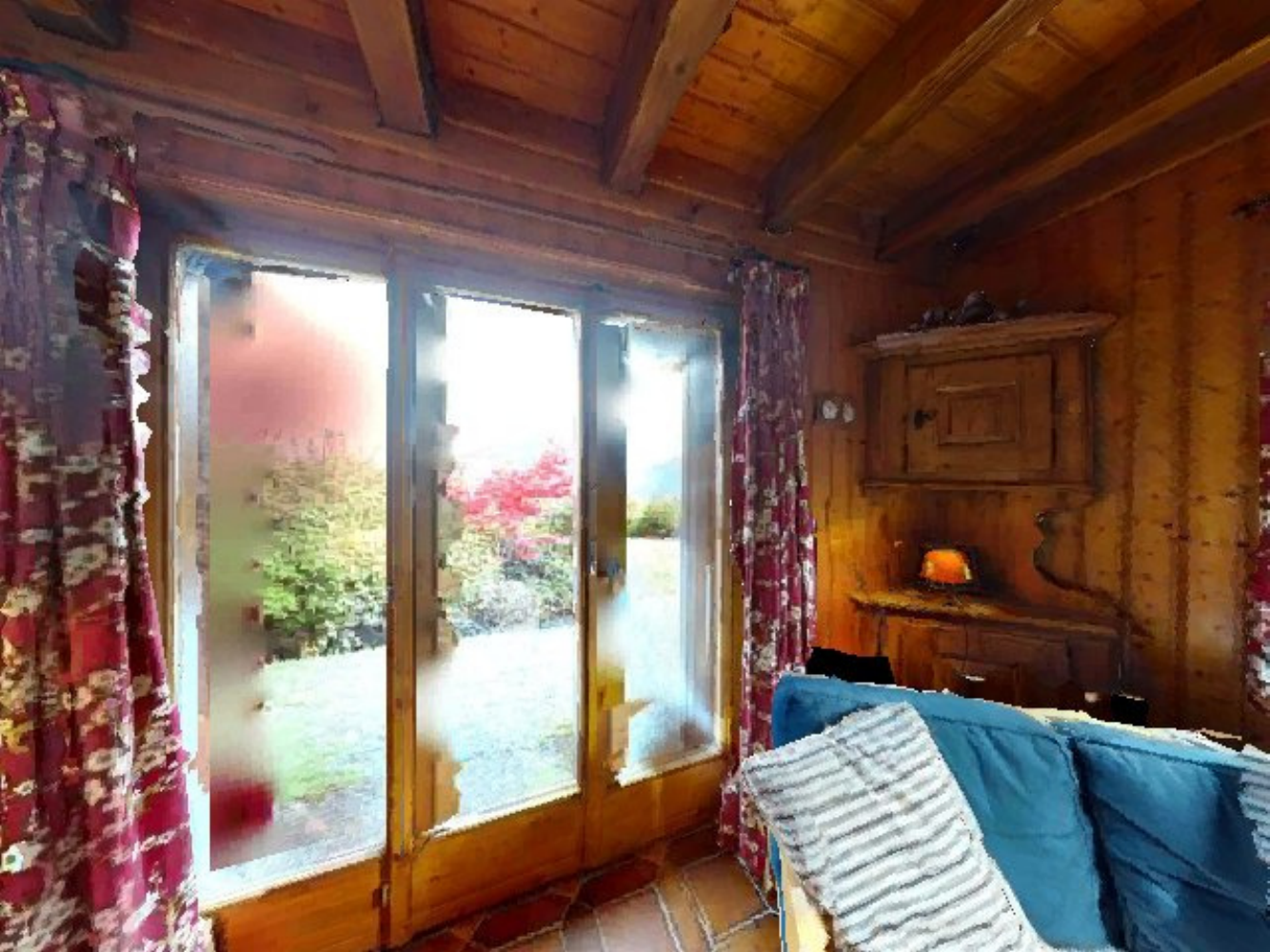}
\caption{WorldWalker-122B}
\end{subfigure}\hfill
\begin{subfigure}[b]{.32\linewidth}
\captionsetup{font=scriptsize,skip=2pt}
\centering
\includegraphics[width=\linewidth]{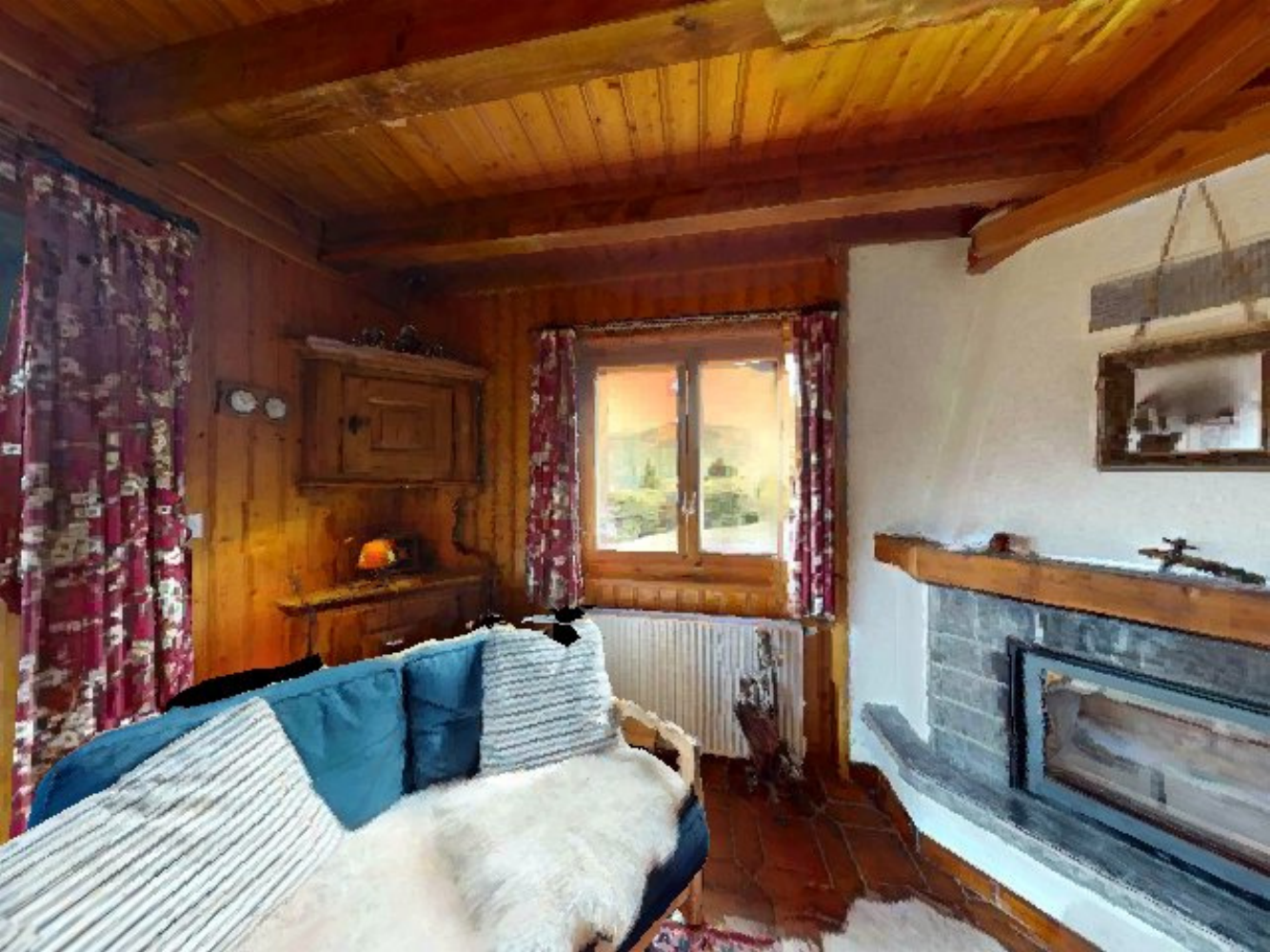}
\caption{GPT-6 Astra}
\end{subfigure}
\caption{Final first-person observations in the sofa-search episode.}
\label{fig:sofa_observations}
\end{figure}

All three models search for a sofa in episode~4 of HM3D v2 validation scene \texttt{q3zU7Yy5E5s}.
The SFT checkpoint turned back toward the bed at the bedroom doorway, while WorldWalker-122B and GPT-6 Astra passed through the doorway and reached the sofa (Figures~\ref{fig:qualitative} and~\ref{fig:sofa_observations}, Table~\ref{tab:sofa_case}).

\suppressfloats[t]

\begin{table}[t]
\caption{Sofa-search outcomes and counts for the interactions shown below.}
\label{tab:sofa_case}
\centering\small
\begin{tabular}{lrrrrr}\toprule
Model & Success & Path (m) & Interaction rounds & Tool calls & Images\\\midrule
WorldWalker-122B (SFT checkpoint) & No & 3.70 & 12 & 18 & 7\\
WorldWalker-122B & Yes & 12.06 & 25 & 24 & 15\\
GPT-6 Astra & Yes & 11.19 & 23 & 22 & 11\\\bottomrule
\end{tabular}
\end{table}

\subsection{WorldWalker-122B (SFT checkpoint)}
In HM3D v2 validation episode 4, the WorldWalker-122B SFT checkpoint mistook the bed with pink bedding for the sofa and stopped there.

\begin{casetrace}{WorldWalker-122B (SFT checkpoint)}
\traceheading{traceblue}{Task}{L4}
\begin{tracespeech}
Go to the sofa.
\end{tracespeech}
\traceheading{tracemuted}{Thinking}{Turn 01 | L5}
\begin{tracethinking}
The user wants me to go to the sofa.
I need to first observe the scene to see if there's a sofa visible, and if not, I'll need to search for it using rotations.
Let me start by observing.
\end{tracethinking}
\traceheading{traceblue}{Tool /\allowbreak{} bash}{C01 | Turn 01 | L5}
\begin{lstlisting}[style=tracecall]
command: ls -la /workspace
\end{lstlisting}
\traceheading{traceblue}{Tool /\allowbreak{} read}{C02 | Turn 01 | L5}
\begin{lstlisting}[style=tracecall]
path: .wwh/skills/vln-visual-reference/SKILL.md
\end{lstlisting}
\traceheading{tracegreen}{Result /\allowbreak{} bash}{C01 | L6}
\begin{lstlisting}[style=traceresult]
total 28
drwxr-xr-x 6 root root 4096 Oct 27 09:08 .
drwxr-xr-x 3 root root 4096 Oct 26 16:43 ..
drwxr-xr-x 3 root root 4096 Oct 27 09:07 .wwh
d--------- 2 root root   40 Oct 27 09:08 .runtime
drwxr-xr-x 2 root root 4096 Oct 27 09:08 .tool-home
drwxr-xr-x 2 root root 4096 Oct 27 09:08 .tool-tmp
-rw-r--r-- 1 root root 5127 Oct 27 09:07 AGENTS.md
\end{lstlisting}
\traceheading{tracegreen}{Result /\allowbreak{} read}{C02 | L7}
\begin{lstlisting}[style=traceresult]
---
name: vln-visual-reference
description: Prepare and verify point-first visual guidance for VLN movement.
---

# VLN Visual Reference

Use only the latest image. The first movement requires `vln_observe`; every `vln_move` then returns and sequentially saves its terminal first-person image, which is the valid observation for the next move.

A supplied point must lie on visible, walkable ground in the current image and have valid same-frame metric depth. To approach an object, select the ground in front of it, never the object, wall, or furniture surface.

Run the commands below from the current workspace. All `.wwh/`, `observation/`, and `keyframes/` paths are workspace-relative; do not prepend a host or repository path.

## Choose the input

1. Prefer `point=[x,y]` when the destination is visible. Select visible, walkable ground with valid same-frame metric depth; when approaching an object, point to the ground in front of it.

Verify visually that the selected pixel is on walkable ground before calling the tool. The service checks current-frame coordinates and metric depth; valid depth alone does not establish that a point is on the ground.

All coordinates are integers normalized to 0-1000 over the full image: top-left=`(0,0)`, bottom-right=`(1000,1000)`, x increases rightward, and y increases downward.

## Verify a point

If confident, pass the point directly. Visualize it first when coordinate placement is uncertain:

```bash
python3 .wwh/skills/vln-visual-reference/scripts/visualize_point.py \
  observation/observation-001.jpg \
  --point 530 720 \
  --output keyframes/observation-001-point.jpg
```

Inspect that the red crosshair lies on the intended visible, walkable ground, then use the same coordinates:

```text
vln_move(instruction="Move toward the red-marked ground in front of the chair.", point=[530,720])
```
\end{lstlisting}
\traceheading{tracemuted}{Thinking}{Turn 02 | L8}
\begin{tracethinking}
The workspace is empty except for the AGENTS.md and .wwh directory.
No previous task notes to archive.
Let me observe the scene first.
\end{tracethinking}
\traceheading{traceblue}{Tool /\allowbreak{} vln\_\allowbreak{}observe}{C03 | Turn 02 | L8}
\begin{lstlisting}[style=tracecall]
save_path: observation/observation-001.jpg
\end{lstlisting}
\traceheading{tracegreen}{Result /\allowbreak{} vln\_\allowbreak{}observe}{C03 | L9}
\begin{lstlisting}[style=traceresult]
Scene name: q3zU7Yy5E5s
The current image was saved to /workspace/observation/observation-001.jpg.
\end{lstlisting}
\traceheading{tracegreen}{Returned observation}{C03 | L9}
\par\smallskip\noindent\includegraphics[width=0.33\linewidth]{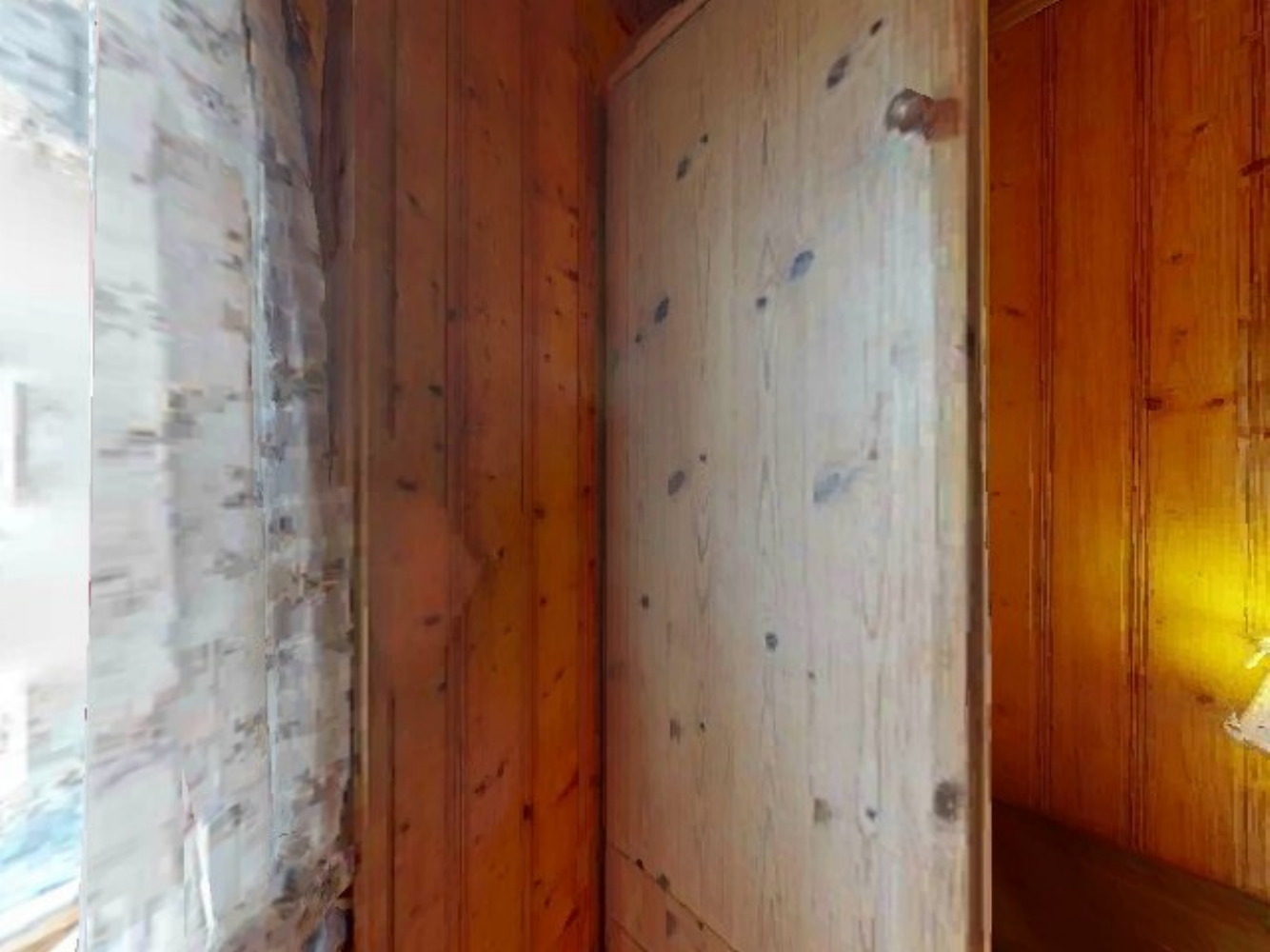}\par
\traceheading{tracemuted}{Thinking}{Turn 03 | L10}
\begin{tracethinking}
I'm looking at the current view of a wooden wall corner.
To my left is a window, and to the right is a lit wall.
I think I need to turn 90 degrees to the right.
It seems like a simple adjustment, but I want to make sure I'm orienting myself correctly before moving.
Let's see if that improves the situation!
\end{tracethinking}
\traceheading{traceblue}{Tool /\allowbreak{} write}{C04 | Turn 03 | L10}
\begin{lstlisting}[style=tracecall]
content:
# Exploration notes

- **Scene name**: `q3zU7Yy5E5s`
- **Current task**: Go to the sofa
- **Current state**: At the initial position, looking around in place for a sofa or a walkable passage.

## Actions and observations

1. **Initial observation** (`observation/observation-001.jpg`)
   - A light wooden door and wooden wall are directly ahead, with curtains and a window on the left and light at the right wall corner. No sofa is visible.
   - ![Initial view: wooden door and wall corner](observation/observation-001.jpg)

## Key findings and uncertainties
- The wooden door/wall corner blocks the way ahead. Turn in place to inspect the room and passages.

## Next step
- Turn right 90 degrees in place to check whether the room area on the right contains a sofa.

path: exploration_notes.md
\end{lstlisting}
\traceheading{traceblue}{Tool /\allowbreak{} vln\_\allowbreak{}move}{C05 | Turn 03 | L10}
\begin{lstlisting}[style=tracecall]
instruction: Turn right 90 degrees.
\end{lstlisting}
\traceheading{tracegreen}{Result /\allowbreak{} write}{C04 | L11}
\begin{lstlisting}[style=traceresult]
Successfully wrote to exploration_notes.md
\end{lstlisting}
\traceheading{tracegreen}{Result /\allowbreak{} vln\_\allowbreak{}move}{C05 | L12}
\begin{lstlisting}[style=traceresult]
VLN movement finished:
- Displacement: 0 m
- Displacement direction: none (no planar displacement)
- Heading change: right turn of 90 deg
A terminal first-person image was captured automatically; use it directly to decide the next step.
- Automatic observation saved: /workspace/observation/observation-002.jpg
\end{lstlisting}
\traceheading{tracegreen}{Returned observation}{C05 | L12}
\par\smallskip\noindent\includegraphics[width=0.33\linewidth]{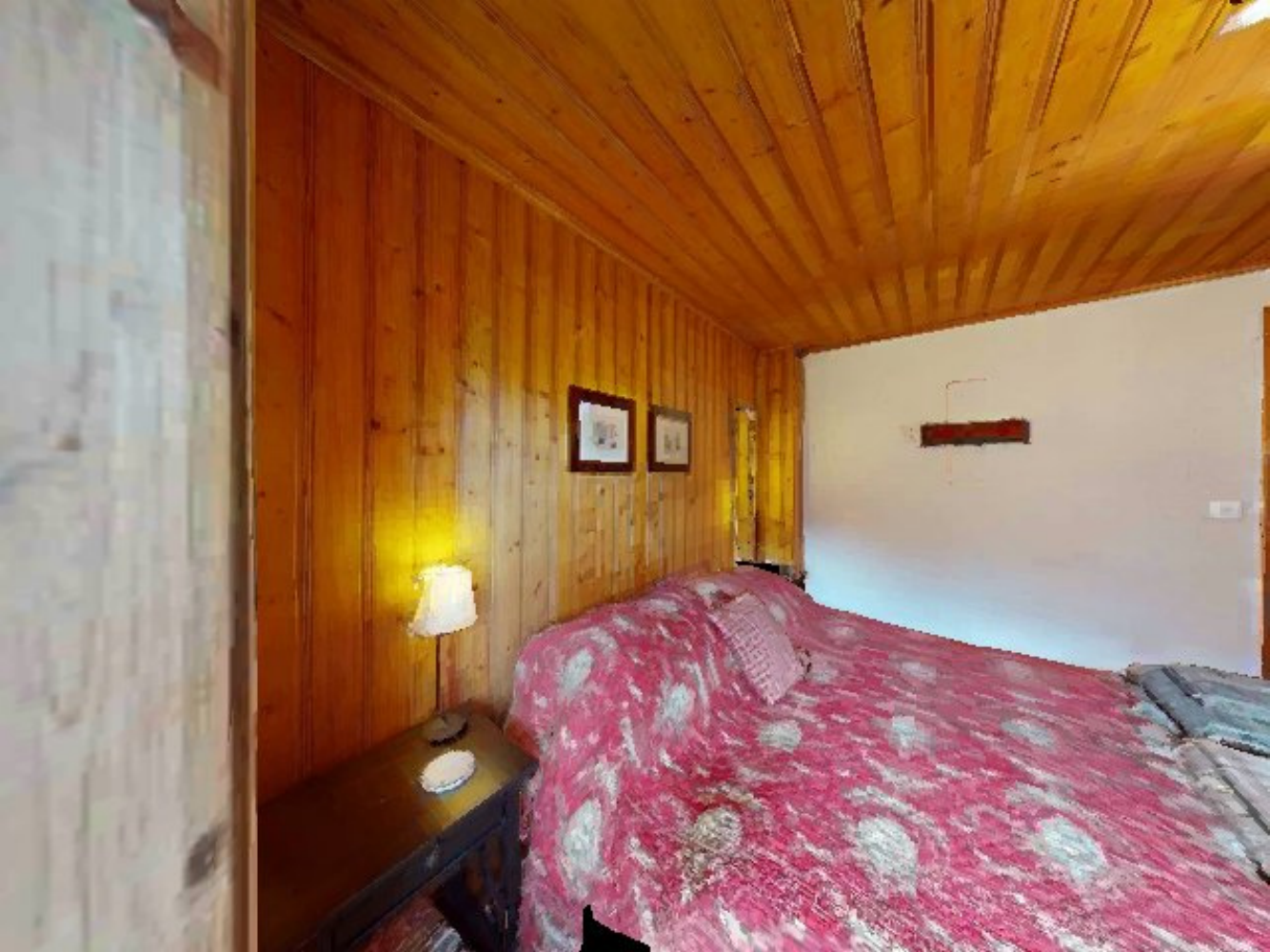}\par
\traceheading{tracemuted}{Thinking}{Turn 04 | L13}
\begin{tracethinking}
I'm visualizing the bedroom layout with the bed and a possible sofa covered in pink at the foot.
It looks like the sofa is actually a daybed with a floral cover, and there's a gray throw blanket.
I think it makes sense to check the view from the right side of the room to get a clearer picture of everything.
It's a bit chaotic, but I'm piecing it all together!
\end{tracethinking}
\traceheading{traceblue}{Tool /\allowbreak{} edit}{C06 | Turn 04 | L13}
\begin{lstlisting}[style=tracecall]
path: exploration_notes.md
\end{lstlisting}
\traceheading{tracemuted}{Before edit}{edits[0].oldText}
\begin{lstlisting}[style=traceold]
1. **Initial observation** (`observation/observation-001.jpg`)
   - A light wooden door and wooden wall are directly ahead, with curtains and a window on the left and light at the right wall corner. No sofa is visible.
   - ![Initial view: wooden door and wall corner](observation/observation-001.jpg)

## Key findings and uncertainties
- The wooden door/wall corner blocks the way ahead. Turn in place to inspect the room and passages.

## Next step
- Turn right 90 degrees in place to check whether the room area on the right contains a sofa.
\end{lstlisting}
\traceheading{tracemuted}{After edit}{edits[0].newText}
\begin{lstlisting}[style=traceresult]
1. **Initial observation** (`observation/observation-001.jpg`)
   - A light wooden door and wooden wall are directly ahead, with curtains and a window on the left and light at the right wall corner. No sofa is visible.
   - ![Initial view: wooden door and wall corner](observation/observation-001.jpg)
2. **Turned right 90 degrees** (`observation/observation-002.jpg`)
   - A bedroom with wooden walls is visible: a nightstand, lamp, and pictures on the left; a bed with pink patterned bedding in the middle (possibly a daybed/sofa bed with back cushions, or a large bed); more furniture below the white wall on the right, and a wooden doorframe at the far-right edge.
   - ![Right turn of 90 degrees: bedroom and pink patterned bed](observation/observation-002.jpg)

## Key findings and uncertainties
- Furniture covered in pink patterned fabric with back cushions is visible in the lower center (possibly a bed or sofa bed), but the right side is not fully visible. Turn right another 90 degrees to check for an unambiguous sofa and the room exit.

## Next step
- Continue turning right 90 degrees in place to inspect the entire right side of the room.
\end{lstlisting}
\traceheading{traceblue}{Tool /\allowbreak{} vln\_\allowbreak{}move}{C07 | Turn 04 | L13}
\begin{lstlisting}[style=tracecall]
instruction: Turn right 90 degrees.
\end{lstlisting}
\traceheading{tracegreen}{Result /\allowbreak{} edit}{C06 | L14}
\begin{lstlisting}[style=traceresult]
Successfully replaced 1 block(s) in exploration_notes.md.
\end{lstlisting}
\traceheading{tracegreen}{Result /\allowbreak{} vln\_\allowbreak{}move}{C07 | L15}
\begin{lstlisting}[style=traceresult]
VLN movement finished:
- Displacement: 0 m
- Displacement direction: none (no planar displacement)
- Heading change: right turn of 90 deg
A terminal first-person image was captured automatically; use it directly to decide the next step.
- Automatic observation saved: /workspace/observation/observation-003.jpg
\end{lstlisting}
\traceheading{tracegreen}{Returned observation}{C07 | L15}
\par\smallskip\noindent\includegraphics[width=0.33\linewidth]{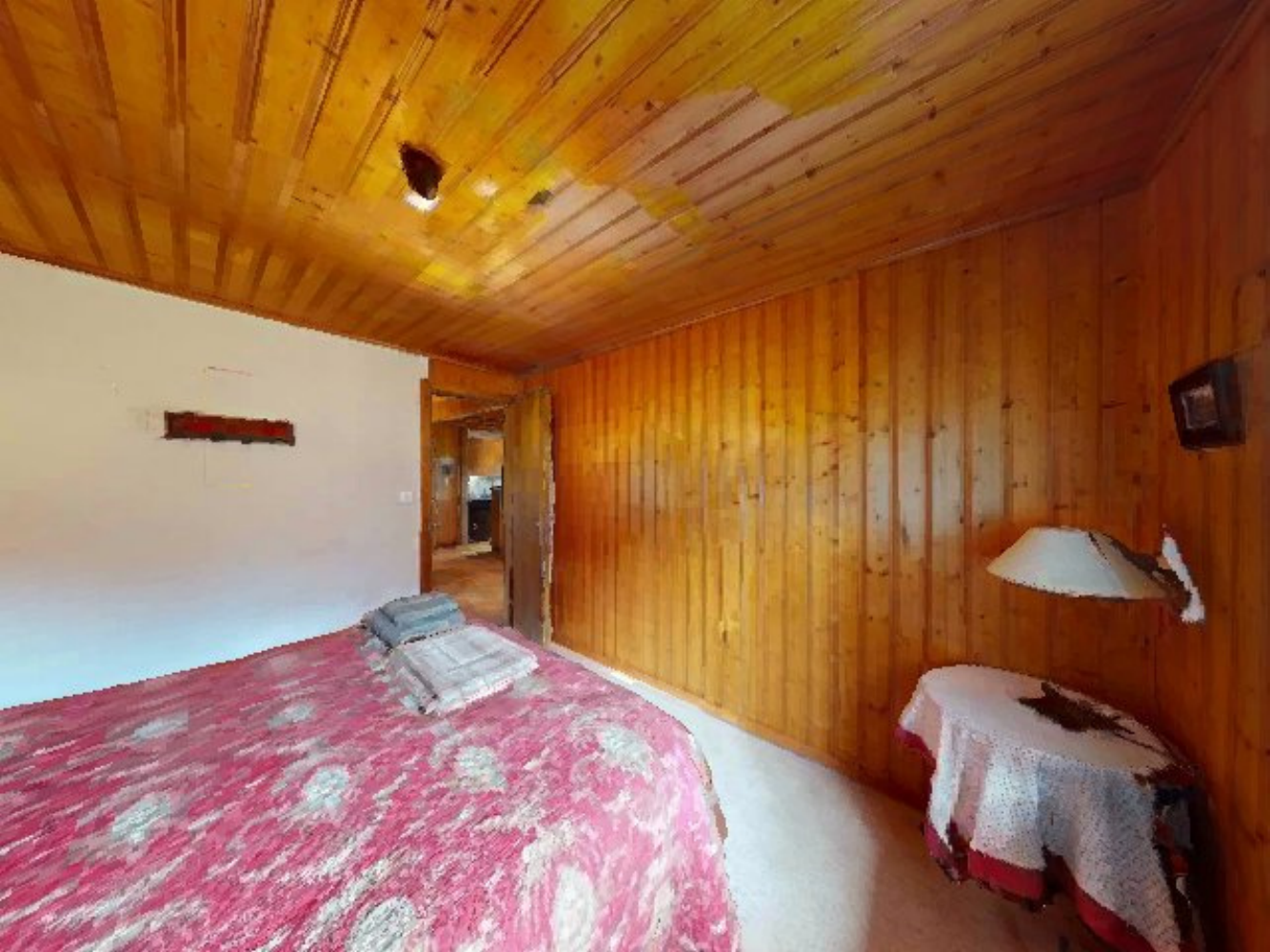}\par
\traceheading{tracemuted}{Thinking}{Turn 05 | L16}
\begin{tracethinking}
I need to position the camera near the bed in the right aisle.
My target coordinates are around 575 on the x-axis and 850 on the y-axis, which gets me close to the foot of the bed.
I'm considering choosing 600 and 790 for better alignment on the floor, possibly estimating the distance to be about 1.2.
It feels important to get this right for the best angle!
\end{tracethinking}
\traceheading{traceblue}{Tool /\allowbreak{} edit}{C08 | Turn 05 | L16}
\begin{lstlisting}[style=tracecall]
path: exploration_notes.md
\end{lstlisting}
\traceheading{tracemuted}{Before edit}{edits[0].oldText}
\begin{lstlisting}[style=traceold]
2. **Turned right 90 degrees** (`observation/observation-002.jpg`)
   - A bedroom with wooden walls is visible: a nightstand, lamp, and pictures on the left; a bed with pink patterned bedding in the middle (possibly a daybed/sofa bed with back cushions, or a large bed); more furniture below the white wall on the right, and a wooden doorframe at the far-right edge.
   - ![Right turn of 90 degrees: bedroom and pink patterned bed](observation/observation-002.jpg)

## Key findings and uncertainties
- Furniture covered in pink patterned fabric with back cushions is visible in the lower center (possibly a bed or sofa bed), but the right side is not fully visible. Turn right another 90 degrees to check for an unambiguous sofa and the room exit.

## Next step
- Continue turning right 90 degrees in place to inspect the entire right side of the room.
\end{lstlisting}
\traceheading{tracemuted}{After edit}{edits[0].newText}
\begin{lstlisting}[style=traceresult]
2. **Turned right 90 degrees** (`observation/observation-002.jpg`)
   - A bedroom with wooden walls is visible: a nightstand, lamp, and pictures on the left, a bed with pink patterned bedding in the middle, more furniture below the white wall on the right, and a wooden doorframe at the far-right edge.
   - ![Right turn of 90 degrees: bedroom and pink patterned bed](observation/observation-002.jpg)
3. **Turned right another 90 degrees** (`observation/observation-003.jpg`)
   - The full room is now visible. The current position is in a room corner, with a pink patterned double bed ahead and slightly left, a small round table with a white tablecloth on the right, and an aisle leading to an open door to the right of the foot of the bed.
   - ![Another right turn of 90 degrees: aisle at the foot of the bed and doorway exit](observation/observation-003.jpg)

## Key findings and uncertainties
- This bedroom mainly contains a double bed, nightstands, and a small round table. No standard sofa is visible in the bedroom (apart from the large bed).
- An open door ahead and slightly left leads to another area. First leave the aisle beside the bed, reach the doorway, and inspect the room beyond.

## Next step
- Move along the white floor between the foot of the bed and the wooden wall on the right toward the ground in front of the open door (target approximately `[430, 660]`).
\end{lstlisting}
\traceheading{traceblue}{Tool /\allowbreak{} vln\_\allowbreak{}move}{C09 | Turn 05 | L16}
\begin{lstlisting}[style=tracecall]
instruction: Move to the ground in front of the open door ahead.
point: [430, 660]
\end{lstlisting}
\traceheading{tracegreen}{Result /\allowbreak{} edit}{C08 | L17}
\begin{lstlisting}[style=traceresult]
Successfully replaced 1 block(s) in exploration_notes.md.
\end{lstlisting}
\traceheading{tracegreen}{Result /\allowbreak{} vln\_\allowbreak{}move}{C09 | L18}
\begin{lstlisting}[style=traceresult]
VLN movement finished:
- Displacement: 2.47 m
- Displacement direction: front-left (10.9 deg)
- Heading change: left turn of 30 deg
A terminal first-person image was captured automatically; use it directly to decide the next step.
- Automatic observation saved: /workspace/observation/observation-004.jpg
\end{lstlisting}
\traceheading{tracegreen}{Returned observation}{C09 | L18}
\par\smallskip\noindent\includegraphics[width=0.33\linewidth]{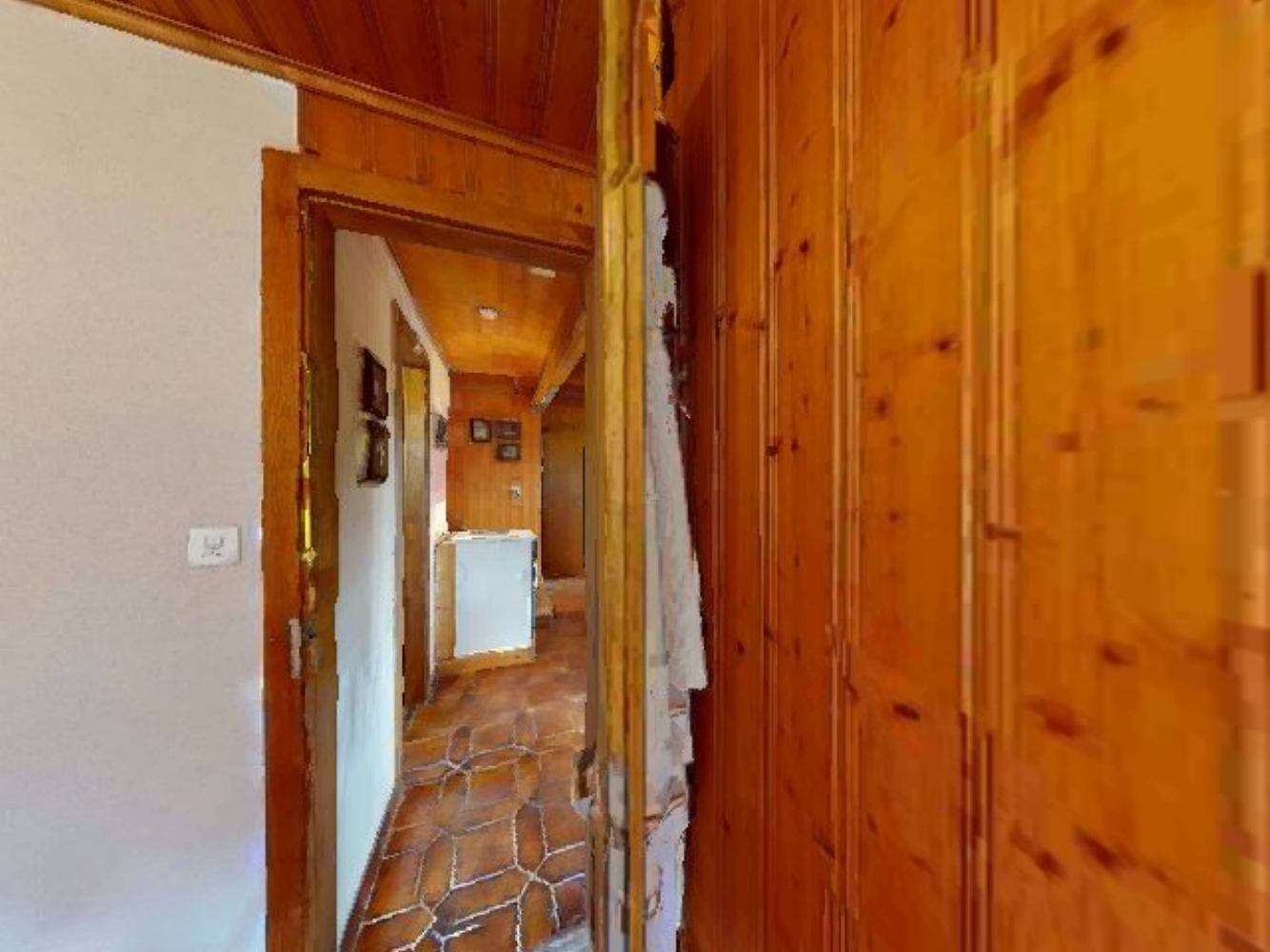}\par
\traceheading{tracemuted}{Thinking}{Turn 06 | L19}
\begin{tracethinking}
I need to explore the corridor.
It's important to be thorough and observant.
I'll want to take note of any interesting details or signs around me, as they might be helpful later.
It might feel a bit mundane, but every little detail could connect to something bigger.
Okay, let's stay focused and engaged as I go through this.
Who knows what I might discover just by paying attention?
\end{tracethinking}
\traceheading{traceblue}{Tool /\allowbreak{} edit}{C10 | Turn 06 | L19}
\begin{lstlisting}[style=tracecall]
path: exploration_notes.md
\end{lstlisting}
\traceheading{tracemuted}{Before edit}{edits[0].oldText}
\begin{lstlisting}[style=traceold]
3. **Turned right another 90 degrees** (`observation/observation-003.jpg`)
   - The full room is now visible. The current position is in a room corner, with a pink patterned double bed ahead and slightly left, a small round table with a white tablecloth on the right, and an aisle leading to an open door to the right of the foot of the bed.
   - ![Another right turn of 90 degrees: aisle at the foot of the bed and doorway exit](observation/observation-003.jpg)

## Key findings and uncertainties
- This bedroom mainly contains a double bed, nightstands, and a small round table. No standard sofa is visible in the bedroom (apart from the large bed).
- An open door ahead and slightly left leads to another area. First leave the aisle beside the bed, reach the doorway, and inspect the room beyond.

## Next step
- Move along the white floor between the foot of the bed and the wooden wall on the right toward the ground in front of the open door (target approximately `[430, 660]`).
\end{lstlisting}
\traceheading{tracemuted}{After edit}{edits[0].newText}
\begin{lstlisting}[style=traceresult]
3. **Turned right another 90 degrees** (`observation/observation-003.jpg`)
   - The full room is now visible. The current position is in a room corner, with a pink patterned double bed ahead and slightly left, a small round table with a white tablecloth on the right, and an aisle leading to an open door to the right of the foot of the bed.
   - ![Another right turn of 90 degrees: aisle at the foot of the bed and doorway exit](observation/observation-003.jpg)
4. **Moved to the doorway** (`observation/observation-004.jpg`)
   - Moved 2.47 m along the aisle to the bedroom doorway. Through the doorframe ahead is a corridor with brown hexagonal floor tiles, a doorway on the left, a white cabinet/half wall ahead, and a corner farther inside.
   - ![At the bedroom doorway: looking into the tiled corridor](observation/observation-004.jpg)

## Key findings and uncertainties
- The bedroom doorway connects to a long corridor that extends into the distance and turns. The sofa is likely in the living/common area connected to that corridor.

## Next step
- Pass through the bedroom door onto the brown floor tiles in the corridor ahead (target `[415, 720]`).
\end{lstlisting}
\traceheading{traceblue}{Tool /\allowbreak{} vln\_\allowbreak{}move}{C11 | Turn 06 | L19}
\begin{lstlisting}[style=tracecall]
instruction: Pass through the doorway and move onto the brown tiled floor in the corridor ahead.
point: [415, 720]
\end{lstlisting}
\traceheading{tracegreen}{Result /\allowbreak{} edit}{C10 | L20}
\begin{lstlisting}[style=traceresult]
Successfully replaced 1 block(s) in exploration_notes.md.
\end{lstlisting}
\traceheading{tracegreen}{Result /\allowbreak{} vln\_\allowbreak{}move}{C11 | L21}
\begin{lstlisting}[style=traceresult]
VLN movement finished:
- Displacement: 0.28 m
- Displacement direction: front-left (49.7 deg)
- Heading change: no turn (0 deg)
A terminal first-person image was captured automatically; use it directly to decide the next step.
- Automatic observation saved: /workspace/observation/observation-005.jpg
\end{lstlisting}
\traceheading{tracegreen}{Returned observation}{C11 | L21}
\par\smallskip\noindent\includegraphics[width=0.33\linewidth]{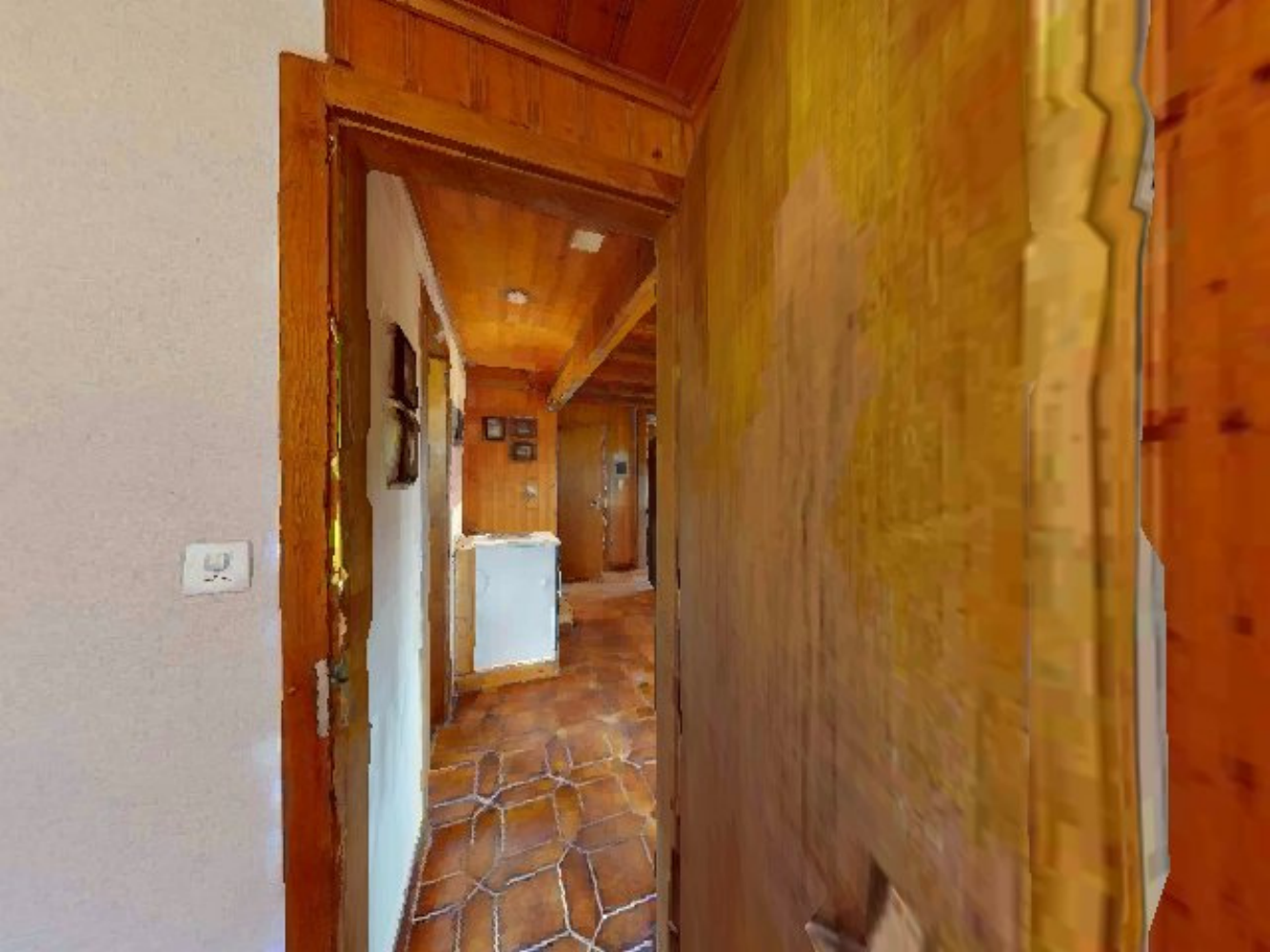}\par
\traceheading{tracemuted}{Thinking}{Turn 07 | L22}
\begin{tracethinking}
I have moved close to the doorframe.
The space beside the door panel is narrow, so I will back up a little before checking the angle for the next move.
\end{tracethinking}
\traceheading{traceblue}{Tool /\allowbreak{} edit}{C12 | Turn 07 | L22}
\begin{lstlisting}[style=tracecall]
path: exploration_notes.md
\end{lstlisting}
\traceheading{tracemuted}{Before edit}{edits[0].oldText}
\begin{lstlisting}[style=traceold]
4. **Moved to the doorway** (`observation/observation-004.jpg`)
   - Moved 2.47 m along the aisle to the bedroom doorway. Through the doorframe ahead is a corridor with brown hexagonal floor tiles, a doorway on the left, a white cabinet/half wall ahead, and a corner farther inside.
   - ![At the bedroom doorway: looking into the tiled corridor](observation/observation-004.jpg)

## Key findings and uncertainties
- The bedroom doorway connects to a long corridor that extends into the distance and turns. The sofa is likely in the living/common area connected to that corridor.

## Next step
- Pass through the bedroom door onto the brown floor tiles in the corridor ahead (target `[415, 720]`).
\end{lstlisting}
\traceheading{tracemuted}{After edit}{edits[0].newText}
\begin{lstlisting}[style=traceresult]
4. **Moved to the doorway** (`observation/observation-004.jpg`)
   - Moved 2.47 m along the aisle to the bedroom doorway. Through the doorframe ahead is a corridor with brown hexagonal floor tiles, a doorway on the left, a white cabinet/half wall ahead, and a corner farther inside.
   - ![At the bedroom doorway: looking into the tiled corridor](observation/observation-004.jpg)
5. **Moved toward the doorway floor** (`observation/observation-005.jpg`)
   - Moved 0.28 m front-left toward [415, 720] and came close to the doorframe. The half-open door obscures part of the passage.
   - ![View close to the doorframe](observation/observation-005.jpg)

## Key findings and uncertainties
- The space by the doorframe is narrow. I need more room to inspect the passage.

## Next step
- Move backward 0.5 m to make room for a turn near the doorway.
\end{lstlisting}
\traceheading{traceblue}{Tool /\allowbreak{} vln\_\allowbreak{}move}{C13 | Turn 07 | L22}
\begin{lstlisting}[style=tracecall]
instruction: Move backward 0.5 m.
\end{lstlisting}
\traceheading{tracegreen}{Result /\allowbreak{} edit}{C12 | L23}
\begin{lstlisting}[style=traceresult]
Successfully replaced 1 block(s) in exploration_notes.md.
\end{lstlisting}
\traceheading{tracegreen}{Result /\allowbreak{} vln\_\allowbreak{}move}{C13 | L24}
\begin{lstlisting}[style=traceresult]
VLN movement finished:
- Displacement: 0 m
- Displacement direction: none (no planar displacement)
- Heading change: left turn of 90 deg
A terminal first-person image was captured automatically; use it directly to decide the next step.
- Automatic observation saved: /workspace/observation/observation-007.jpg
\end{lstlisting}
\traceheading{tracegreen}{Returned observation}{C13 | L24}
\par\smallskip\noindent\includegraphics[width=0.33\linewidth]{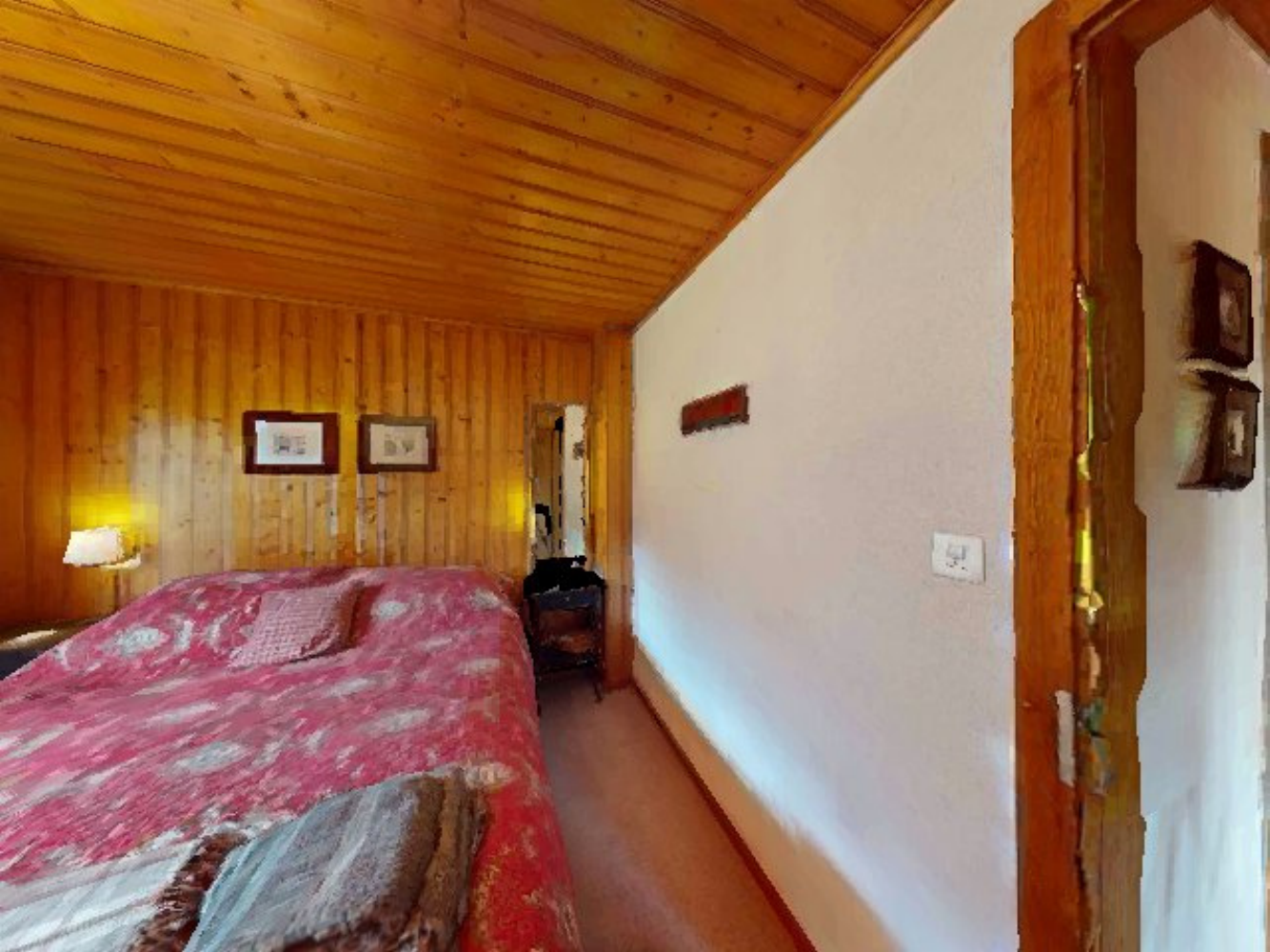}\par
\traceheading{tracemuted}{Thinking}{Turn 08 | L25}
\begin{tracethinking}
I'm considering whether the bed could be a sofa that came with the house.
We definitely need a sofa for the space.
It's interesting to think about how that setup would work in the room, and maybe having a sofa-bed could save space or offer extra comfort.
I wonder what the user thinks about that idea!
Let's figure out the best fit for their living arrangement.
\end{tracethinking}
\traceheading{traceblue}{Tool /\allowbreak{} edit}{C14 | Turn 08 | L25}
\begin{lstlisting}[style=tracecall]
path: exploration_notes.md
\end{lstlisting}
\traceheading{tracemuted}{Before edit}{edits[0].oldText}
\begin{lstlisting}[style=traceold]
5. **Moved toward the doorway floor** (`observation/observation-005.jpg`)
   - Moved 0.28 m front-left toward [415, 720] and came close to the doorframe. The half-open door obscures part of the passage.
   - ![View close to the doorframe](observation/observation-005.jpg)

## Key findings and uncertainties
- The space by the doorframe is narrow. I need more room to inspect the passage.

## Next step
- Move backward 0.5 m to make room for a turn near the doorway.
\end{lstlisting}
\traceheading{tracemuted}{After edit}{edits[0].newText}
\begin{lstlisting}[style=traceresult]
5. **Moved toward the doorway floor** (`observation/observation-005.jpg`)
   - Moved 0.28 m front-left toward [415, 720] and came close to the doorframe. The half-open door obscures part of the passage.
   - ![View close to the doorframe](observation/observation-005.jpg)
6. **Adjusted heading at the doorway** (`observation/observation-007.jpg`)
   - After the backward command, the position stayed the same and the heading turned left by 90 degrees. The view now faces the bed from near the doorframe.
   - ![Bedroom view after turning](observation/observation-007.jpg)

## Key findings and uncertainties
- I am still at the bedroom doorway. Comparing the two bedroom views, the furniture under the pink patterned cover looks like a sofa bed, and I take it to be the target.

## Next step
- Turn left 30 degrees to face what I take to be the sofa bed.
\end{lstlisting}
\traceheading{traceblue}{Tool /\allowbreak{} vln\_\allowbreak{}move}{C15 | Turn 08 | L25}
\begin{lstlisting}[style=tracecall]
instruction: Turn left 30 degrees.
\end{lstlisting}
\traceheading{tracegreen}{Result /\allowbreak{} edit}{C14 | L26}
\begin{lstlisting}[style=traceresult]
Successfully replaced 1 block(s) in exploration_notes.md.
\end{lstlisting}
\traceheading{tracegreen}{Result /\allowbreak{} vln\_\allowbreak{}move}{C15 | L27}
\begin{lstlisting}[style=traceresult]
VLN movement finished:
- Displacement: 0 m
- Displacement direction: none (no planar displacement)
- Heading change: left turn of 30 deg
A terminal first-person image was captured automatically; use it directly to decide the next step.
- Automatic observation saved: /workspace/observation/observation-008.jpg
\end{lstlisting}
\traceheading{tracegreen}{Returned observation}{C15 | L27}
\par\smallskip\noindent\includegraphics[width=0.33\linewidth]{paper-figures/fig12_case_observations/sft_l030_b01.pdf}\par
\traceheading{tracemuted}{Thinking}{Turn 09 | L28}
\begin{tracethinking}
I'm thinking about how to finalize the notes for the scene.
Should I organize the images into a folder?
It seems I have some root observations that need to be sorted.
The easiest way might be to create a folder called "scene" and copy the keyframe notes and references there.
I want to ensure everything is clear for the next steps.
It's all about getting those scene notes right!
\end{tracethinking}
\traceheading{traceblue}{Tool /\allowbreak{} bash}{C16 | Turn 09 | L28}
\begin{lstlisting}[style=tracecall]
command: mkdir -p scenes/q3zU7Yy5E5s/go-to-the-sofa/keyframes && cp observation/observation-008.jpg scenes/q3zU7Yy5E5s/go-to-the-sofa/keyframes/sofa-final.jpg
\end{lstlisting}
\traceheading{tracegreen}{Result /\allowbreak{} bash}{C16 | L29}
\begin{lstlisting}[style=traceresult]
(no output)
\end{lstlisting}
\traceheading{tracemuted}{Thinking}{Turn 10 | L30}
\begin{tracethinking}
I'm wrapping up the scene and need to finalize the current note, making sure it's concise.
I shouldn't create multiple summaries.
It's essential to keep things organized by scene, including keyframes.
I need to ensure the root heading is sufficient for identifying the scene.
It might help to rewrite the notes neatly while avoiding any old content.
So, I'll clean up and rewrite everything to be clear and well-structured.
\end{tracethinking}
\traceheading{traceblue}{Tool /\allowbreak{} write}{C17 | Turn 10 | L30}
\begin{lstlisting}[style=tracecall]
content:
# Exploration notes

- **Scene name**: `q3zU7Yy5E5s`
- **Current task**: Go to the sofa
- **Current state**: Task completed. Currently directly in front of the pink patterned sofa bed in the room (less than 0.5 m away), facing it (latest observation: `observation/observation-008.jpg`).

## Actions and observations

1. **Initial observation** (`observation/observation-001.jpg`)
   - A light wooden door and wooden wall are directly ahead, with curtains and a window on the left and light at the right wall corner. No sofa is visible.
   - ![Initial view: wooden door and wall corner](observation/observation-001.jpg)
2. **Turned right 90 degrees** (`observation/observation-002.jpg`)
   - A room with wooden walls is visible: a nightstand, lamp, and pictures on the left, and a sofa bed/daybed with a pink patterned cover, soft back cushions, and folded blankets in the middle.
   - ![Right turn of 90 degrees: pink patterned sofa bed in the room](observation/observation-002.jpg)
3. **Turned right another 90 degrees** (`observation/observation-003.jpg`)
   - The entire right side of the room is visible: the pink patterned sofa bed is in the center, a small round table with a white tablecloth is on the right, and a narrow aisle leads from the right side of the foot of the sofa bed to the half-open wooden door.
   - ![Another right turn of 90 degrees: aisle at the foot of the sofa bed and doorway exit](observation/observation-003.jpg)
4. **Moved to the doorway** (`observation/observation-004.jpg`)
   - Moved 2.47 m along the aisle to the doorway and saw the corridor outside with brown hexagonal tiles and half-wall cabinetry.
   - ![At the doorway: looking into the tiled corridor outside](observation/observation-004.jpg)
5. **Moved toward the doorway floor** (`observation/observation-005.jpg`)
   - Moved 0.28 m front-left toward [415, 720] and came close to the doorframe. The half-open door obscures part of the passage.
   - ![View close to the doorframe](observation/observation-005.jpg)
6. **Turned to face the pink furniture** (`observation/observation-007.jpg`, `observation/observation-008.jpg`)
   - Turned left 90 degrees near the doorframe and then left another 30 degrees, ending up facing the pink patterned furniture.
   - ![Terminal observation: facing the pink patterned sofa bed](observation/observation-008.jpg)
   - ![Archived scene keyframe: facing the sofa bed](scenes/q3zU7Yy5E5s/go-to-the-sofa/keyframes/sofa-final.jpg)

## Key findings and uncertainties
- The only large upholstered sofa/sofa bed in the room is the pink patterned sofa bed with soft back cushions and folded blankets.
- In the final image I am facing this pink furniture, at an estimated distance of 0.3 to 0.5 m.

## Suggested next step
- Currently facing and immediately beside the target sofa bed. The navigation task can end.

path: exploration_notes.md
\end{lstlisting}
\traceheading{tracegreen}{Result /\allowbreak{} write}{C17 | L31}
\begin{lstlisting}[style=traceresult]
Successfully wrote to exploration_notes.md
\end{lstlisting}
\traceheading{tracemuted}{Thinking}{Turn 11 | L32}
\begin{tracethinking}
I think I should update the scene index if there isn't one already.
Maybe I could just copy the notes and keyframes for the scene.
I also need to check the paths and confirm the contents of the `ls` command to ensure everything is in place.
It's crucial to keep things organized for clarity and efficiency.
So, let's make sure to sort all of this out properly!
\end{tracethinking}
\traceheading{traceblue}{Tool /\allowbreak{} bash}{C18 | Turn 11 | L32}
\begin{lstlisting}[style=tracecall]
command: cp exploration_notes.md scenes/q3zU7Yy5E5s/go-to-the-sofa/exploration_notes.md && ls -la observation/ scenes/q3zU7Yy5E5s/go-to-the-sofa/keyframes/
\end{lstlisting}
\traceheading{tracegreen}{Result /\allowbreak{} bash}{C18 | L33}
\begin{lstlisting}[style=traceresult]
observation/:
drwxr-xr-x 2 root root  4096 Oct 27 09:19 .
drwxr-xr-x 8 root root  4096 Oct 27 09:19 ..
-rw-r--r-- 1 root root 46728 Oct 27 09:08 observation-001.jpg
-rw-r--r-- 1 root root 66231 Oct 27 09:09 observation-002.jpg
-rw-r--r-- 1 root root 69696 Oct 27 09:10 observation-003.jpg
-rw-r--r-- 1 root root 52721 Oct 27 09:11 observation-004.jpg
-rw-r--r-- 1 root root 52106 Oct 27 09:11 observation-005.jpg
-rw-r--r-- 1 root root 65059 Oct 27 09:18 observation-007.jpg
-rw-r--r-- 1 root root 66703 Oct 27 09:19 observation-008.jpg

scenes/q3zU7Yy5E5s/go-to-the-sofa/keyframes/:
total 76
drwxr-xr-x 2 root root  4096 Oct 27 09:19 .
drwxr-xr-x 3 root root  4096 Oct 27 09:19 ..
-rw-r--r-- 1 root root 66703 Oct 27 09:19 sofa-final.jpg
\end{lstlisting}
\traceheading{tracemuted}{Thinking}{Turn 12 | L34}
\begin{tracethinking}
I've finished archiving and updating the index.
My final response should be concise and include the key details and file paths.
It's important that my wording is well-organized, especially since the user wants a final answer.
I want to ensure I capture all necessary details accurately and concisely.
So, let's make sure everything is clear and effective in my response!
\end{tracethinking}
\traceheading{traceblue}{Assistant}{Turn 12 | L34}
\begin{tracespeech}
Arrived directly in front of the target sofa (pink patterned sofa bed).

- **Current position and state**: Directly in front of the pink patterned sofa bed in room `q3zU7Yy5E5s` (less than 0.5 m away), facing it.
- **Latest observation**: `observation/\allowbreak{}observation-008.jpg` (selected keyframe archived at `scenes/\allowbreak{}q3zU7Yy5E5s/\allowbreak{}go-to-the-sofa/\allowbreak{}keyframes/\allowbreak{}sofa-final.jpg`).
- **Exploration record**: The exploration and observation notes have been updated in `exploration\_\allowbreak{}notes.md`.
\end{tracespeech}
\end{casetrace}
\subsection{WorldWalker-122B}
In HM3D v2 validation episode 4, WorldWalker-122B passed the dining table and stopped beside the target sofa.

\begin{casetrace}{WorldWalker-122B}
\traceheading{traceblue}{Task}{L4}
\begin{tracespeech}
Go to the sofa.
\end{tracespeech}
\traceheading{tracemuted}{Thinking}{Turn 01 | L5}
\begin{tracethinking}
The user wants me to go to the sofa.
I need to start by observing the scene.
I can see an image of a living room with a beige sofa in the back left, a blue armchair to the right of the sofa, a round coffee table in the center, and a fireplace on the right side with a painting above it.
There's also a wooden sideboard on the left.
I might need to move towards the ground near the sofa or the coffee table.
I should ensure the path to the sofa is clear and not obstructed by the coffee table, focusing on the area between the sideboard and the table to get closer to the sofa.
I'll make my movement plan from there.
\end{tracethinking}
\traceheading{traceblue}{Tool /\allowbreak{} bash}{C01 | Turn 01 | L5}
\begin{lstlisting}[style=tracecall]
command: pwd; ls -la; if [ -f exploration_notes.md ]; then printf '\n---existing notes---\n'; fi
timeout: 10
\end{lstlisting}
\traceheading{tracegreen}{Result /\allowbreak{} bash}{C01 | L6}
\begin{lstlisting}[style=traceresult]
/workspace
total 28
drwxr-xr-x 6 root root 4096 Oct 29 23:51 .
drwxr-xr-x 3 root root 4096 Oct 29 10:27 ..
drwxr-xr-x 3 root root 4096 Oct 29 23:51 .wwh
d--------- 2 root root   40 Oct 29 23:51 .runtime
drwxr-xr-x 2 root root 4096 Oct 29 23:51 .tool-home
drwxr-xr-x 2 root root 4096 Oct 29 23:51 .tool-tmp
-rw-r--r-- 1 root root 5127 Oct 29 23:51 AGENTS.md
\end{lstlisting}
\traceheading{tracemuted}{Thinking}{Turn 02 | L7}
\begin{tracethinking}
I realize I need to take immediate observations without assuming anything beforehand.
This way, I can ensure that my understanding is based on what's actually happening rather than preconceived notions.
It's crucial to approach each situation with a fresh perspective, allowing me to gather accurate information and respond effectively.
Let's see what unfolds!
\end{tracethinking}
\traceheading{traceblue}{Tool /\allowbreak{} write}{C02 | Turn 02 | L7}
\begin{lstlisting}[style=tracecall]
path: exploration_notes.md
content:
# Current task: Go to the sofa

- Goal: Reach the sofa.
- Scene: To be confirmed by the first observation.
- Current state: No movement yet.
- Actions taken: Initialized the task notes.
- Key findings / uncertainties: Awaiting observation; sofa location unknown.
- Next step: Observe the current view and select a movement point on visible ground.
\end{lstlisting}
\traceheading{tracegreen}{Result /\allowbreak{} write}{C02 | L8}
\begin{lstlisting}[style=traceresult]
Successfully wrote to exploration_notes.md
\end{lstlisting}
\traceheading{tracemuted}{Thinking}{Turn 03 | L9}
\begin{tracethinking}
I need to check the sofa that was left behind and make sure everything is in order.
I'll take a closer look at it now to see if there are any issues or things that need attention.
Let's observe carefully to make sure nothing important is overlooked.
It's essential to ensure that everything is in good shape before moving on.
I want to get this done thoroughly and efficiently.
\end{tracethinking}
\traceheading{traceblue}{Tool /\allowbreak{} vln\_\allowbreak{}observe}{C03 | Turn 03 | L9}
\begin{lstlisting}[style=tracecall]
save_path: /workspace/observation/initial-001.jpg
\end{lstlisting}
\traceheading{tracegreen}{Result /\allowbreak{} vln\_\allowbreak{}observe}{C03 | L10}
\begin{lstlisting}[style=traceresult]
Scene name: q3zU7Yy5E5s
The current image was saved to /workspace/observation/initial-001.jpg.
\end{lstlisting}
\traceheading{tracegreen}{Returned observation}{C03 | L10}
\par\smallskip\noindent\includegraphics[width=0.33\linewidth]{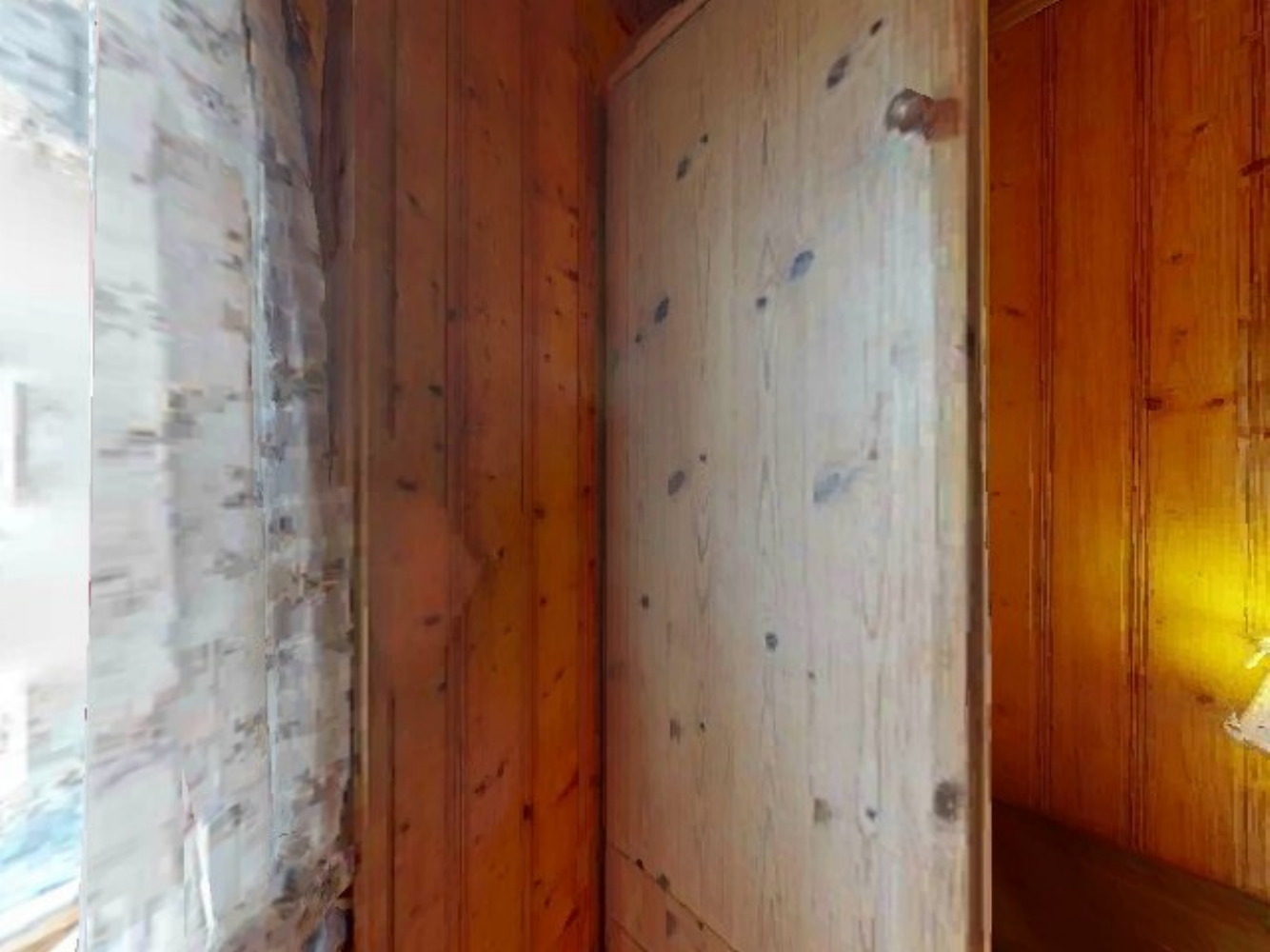}\par
\traceheading{tracemuted}{Thinking}{Turn 04 | L11}
\begin{tracethinking}
I'm looking at a narrow doorway that's blocked by a door.
My best move is to turn right by 90 degrees to navigate through.
It seems straightforward, but I want to make sure I have enough space to pivot without bumping into anything.
If the door is heavy or stuck, that could complicate things, but let's stay focused on making that turn smoothly.
It's essential to stay aware of my surroundings while doing this.
\end{tracethinking}
\traceheading{traceblue}{Tool /\allowbreak{} write}{C04 | Turn 04 | L11}
\begin{lstlisting}[style=tracecall]
path: exploration_notes.md
content:
# Current task: Go to the sofa

- Scene: q3zU7Yy5E5s.
- Goal: Reach the sofa.
- Current state: Beside a wooden wall and curtain, facing a door panel. Only a narrow strip of ground is visible on the right; no sofa is visible.
- Actions taken: First observation; no movement yet.
- Latest observation: [Door panel and wooden wall](observation/initial-001.jpg).
- Uncertainties: Room layout and sofa location unknown.
- Next step: Turn right 90 degrees to inspect the area on the right.
\end{lstlisting}
\traceheading{tracegreen}{Result /\allowbreak{} write}{C04 | L12}
\begin{lstlisting}[style=traceresult]
Successfully wrote to exploration_notes.md
\end{lstlisting}
\traceheading{tracemuted}{Thinking}{Turn 05 | L13}
\begin{tracethinking}
I'm trying to figure out if I should look for an opening to the right or turn left towards the room beyond the narrow doorway on the right.
The current view is mostly blocked by a door, so it seems necessary to turn 90 degrees to the right to get a better look at what's available.
It feels important to explore the options effectively to see where I should go next.
\end{tracethinking}
\traceheading{traceblue}{Tool /\allowbreak{} vln\_\allowbreak{}move}{C05 | Turn 05 | L13}
\begin{lstlisting}[style=tracecall]
instruction: Turn right 90 degrees.
\end{lstlisting}
\traceheading{tracegreen}{Result /\allowbreak{} vln\_\allowbreak{}move}{C05 | L14}
\begin{lstlisting}[style=traceresult]
VLN movement finished:
- Displacement: 0 m
- Displacement direction: none (no planar displacement)
- Heading change: right turn of 90 deg
A terminal first-person image was captured automatically; use it directly to decide the next step.
- Automatic observation saved: /workspace/observation/observation-001.jpg
\end{lstlisting}
\traceheading{tracegreen}{Returned observation}{C05 | L14}
\par\smallskip\noindent\includegraphics[width=0.33\linewidth]{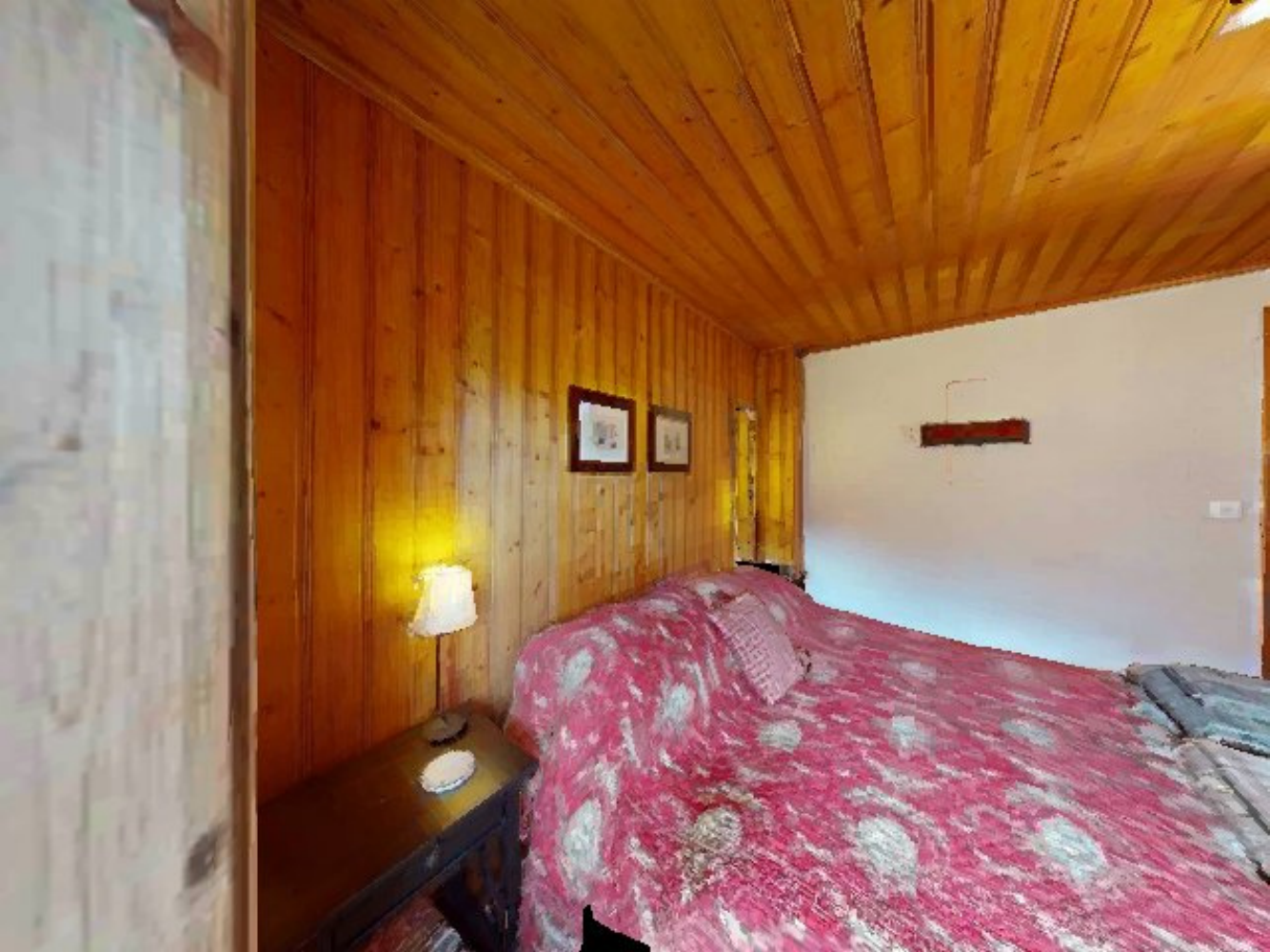}\par
\traceheading{tracemuted}{Thinking}{Turn 06 | L15}
\begin{tracethinking}
I'm thinking about my surroundings in the bedroom.
If I turn right, I see the bed immediately, but the exit is further to the right, near the far-right edge of the door.
If I turn left instead, it seems likely that I'd be facing a wall or maybe a doorway near where I entered.
It's probably better to make a right turn now so I can see the rest of the floor and navigate effectively.
\end{tracethinking}
\traceheading{traceblue}{Tool /\allowbreak{} vln\_\allowbreak{}move}{C06 | Turn 06 | L15}
\begin{lstlisting}[style=tracecall]
instruction: Turn right 90 degrees.
\end{lstlisting}
\traceheading{tracegreen}{Result /\allowbreak{} vln\_\allowbreak{}move}{C06 | L16}
\begin{lstlisting}[style=traceresult]
VLN movement finished:
- Displacement: 0 m
- Displacement direction: none (no planar displacement)
- Heading change: right turn of 90 deg
A terminal first-person image was captured automatically; use it directly to decide the next step.
- Automatic observation saved: /workspace/observation/observation-002.jpg
\end{lstlisting}
\traceheading{tracegreen}{Returned observation}{C06 | L16}
\par\smallskip\noindent\includegraphics[width=0.33\linewidth]{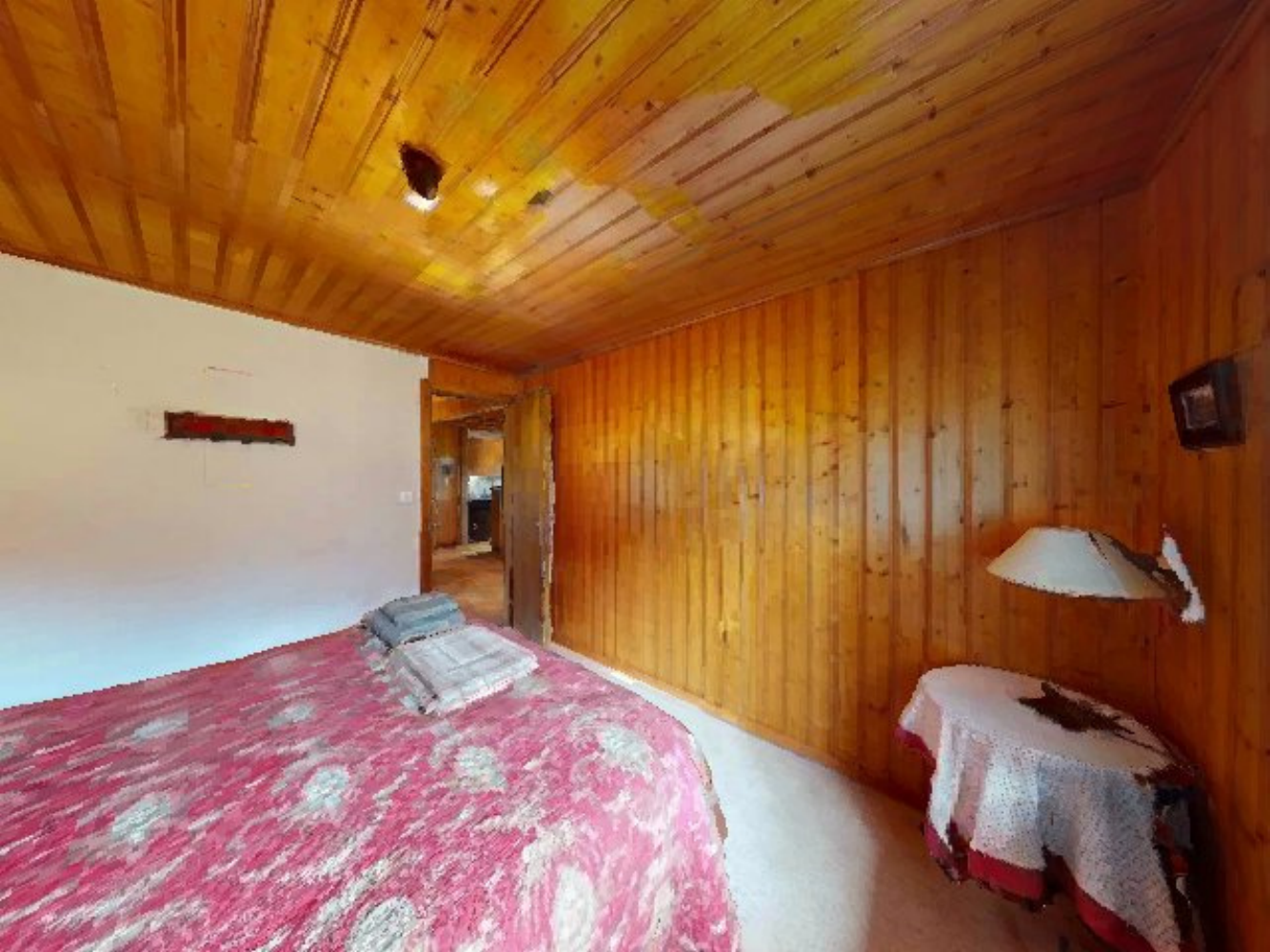}\par
\traceheading{tracemuted}{Thinking}{Turn 07 | L17}
\begin{tracethinking}
I see there's a door and the bed is blocking the left side, so I need to walk around to the right side first.
I'll head towards coordinates x620,880 first, and then move towards the doorway.
It seems clear where to go, but I just have to make sure I navigate carefully around the bed without bumping into anything.
Let's keep that path in mind and move smoothly toward the door!
\end{tracethinking}
\traceheading{traceblue}{Tool /\allowbreak{} write}{C07 | Turn 07 | L17}
\begin{lstlisting}[style=tracecall]
path: exploration_notes.md
content:
# Current task: Go to the sofa

- Scene: q3zU7Yy5E5s.
- Goal: Reach the sofa.
- Current state: In a bedroom with wooden walls. The bed blocks forward movement on the left; walkable ground is available to its right.
- Actions taken: Two right turns of 90 degrees in place.
- Key findings: An open door is ahead and left of the foot of the bed, with another area visible beyond. See [Bedroom exit and passage to the right of the bed](observation/observation-002.jpg).
- Uncertainties: Sofa not yet visible.
- Latest observation: observation/observation-002.jpg.
- Next step: First approach the foot of the bed along visible ground on its right, then inspect the doorway.
\end{lstlisting}
\traceheading{tracegreen}{Result /\allowbreak{} write}{C07 | L18}
\begin{lstlisting}[style=traceresult]
Successfully wrote to exploration_notes.md
\end{lstlisting}
\traceheading{tracemuted}{Thinking}{Turn 08 | L19}
\begin{tracethinking}
I need to make sure my path is clear around the right side of the bed and that there's enough space near the doorway.
I could move my foot on the floor between the bed and the wall at coordinates x640,850 and then look at how to proceed.
It seems like a practical step to create a clear route.
Let's make sure everything flows well without any obstacles as I think this through!
\end{tracethinking}
\traceheading{traceblue}{Tool /\allowbreak{} vln\_\allowbreak{}move}{C08 | Turn 08 | L19}
\begin{lstlisting}[style=tracecall]
instruction: Move toward the ground in the passage to the right of the bed.
point: [643, 844]
\end{lstlisting}
\traceheading{tracegreen}{Result /\allowbreak{} vln\_\allowbreak{}move}{C08 | L20}
\begin{lstlisting}[style=traceresult]
VLN movement finished:
- Displacement: 1.65 m
- Displacement direction: front-right (25.7 deg)
- Heading change: right turn of 30 deg
A terminal first-person image was captured automatically; use it directly to decide the next step.
- Automatic observation saved: /workspace/observation/observation-003.jpg
\end{lstlisting}
\traceheading{tracegreen}{Returned observation}{C08 | L20}
\par\smallskip\noindent\includegraphics[width=0.33\linewidth]{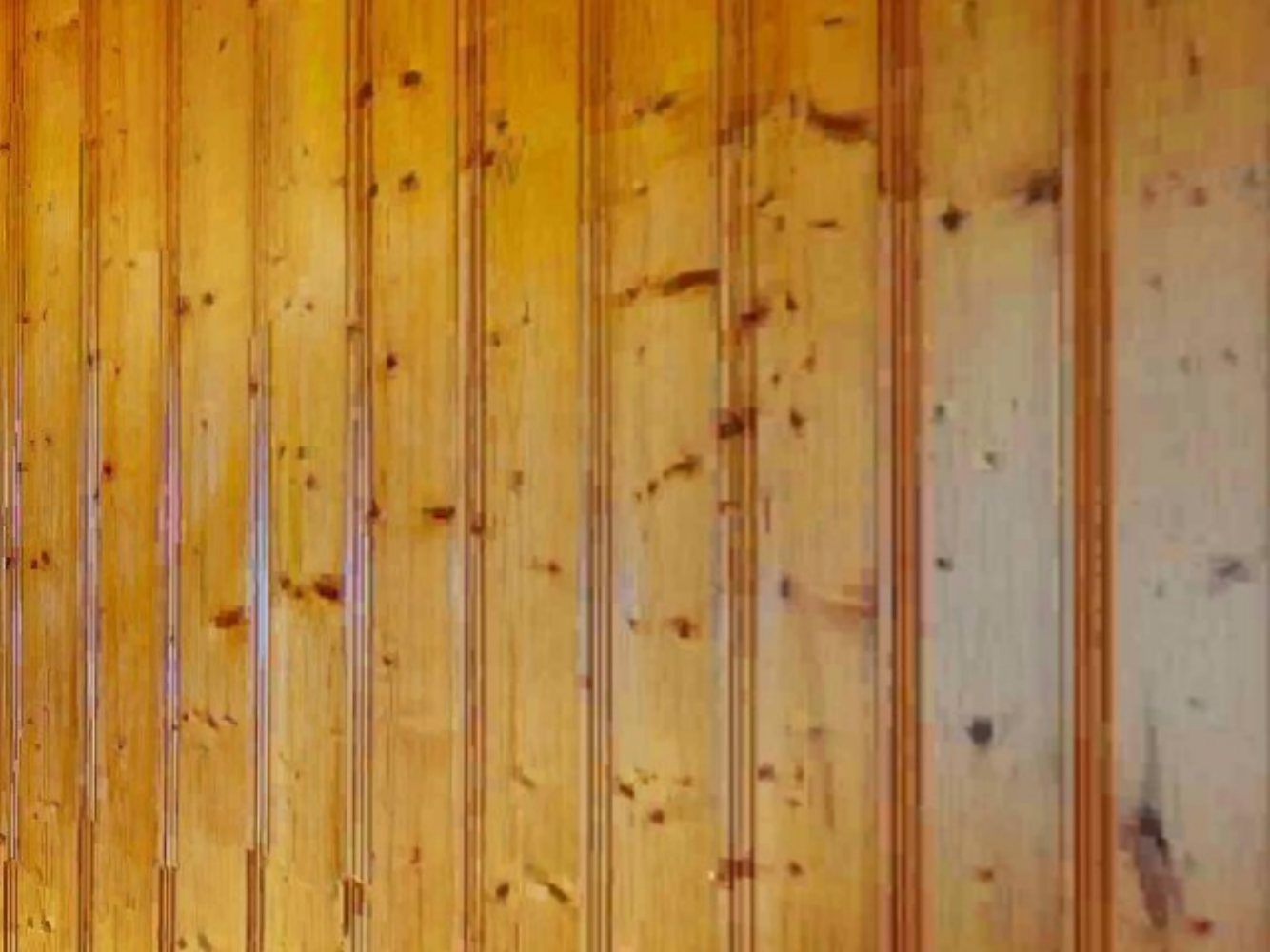}\par
\traceheading{tracemuted}{Thinking}{Turn 09 | L21}
\begin{tracethinking}
I need to turn 90 degrees to the left since the wall is now close to where I previously moved.
This shift means I'll have a better angle to work with moving forward.
I'm keeping track of my orientation so that I don't bump into anything as I adjust.
Let's make sure to execute this turn smoothly so I can get where I need to go without any issues.
\end{tracethinking}
\traceheading{traceblue}{Tool /\allowbreak{} vln\_\allowbreak{}move}{C09 | Turn 09 | L21}
\begin{lstlisting}[style=tracecall]
instruction: Turn left 90 degrees.
\end{lstlisting}
\traceheading{tracegreen}{Result /\allowbreak{} vln\_\allowbreak{}move}{C09 | L22}
\begin{lstlisting}[style=traceresult]
VLN movement finished:
- Displacement: 0 m
- Displacement direction: none (no planar displacement)
- Heading change: left turn of 90 deg
A terminal first-person image was captured automatically; use it directly to decide the next step.
- Automatic observation saved: /workspace/observation/observation-004.jpg
\end{lstlisting}
\traceheading{tracegreen}{Returned observation}{C09 | L22}
\par\smallskip\noindent\includegraphics[width=0.33\linewidth]{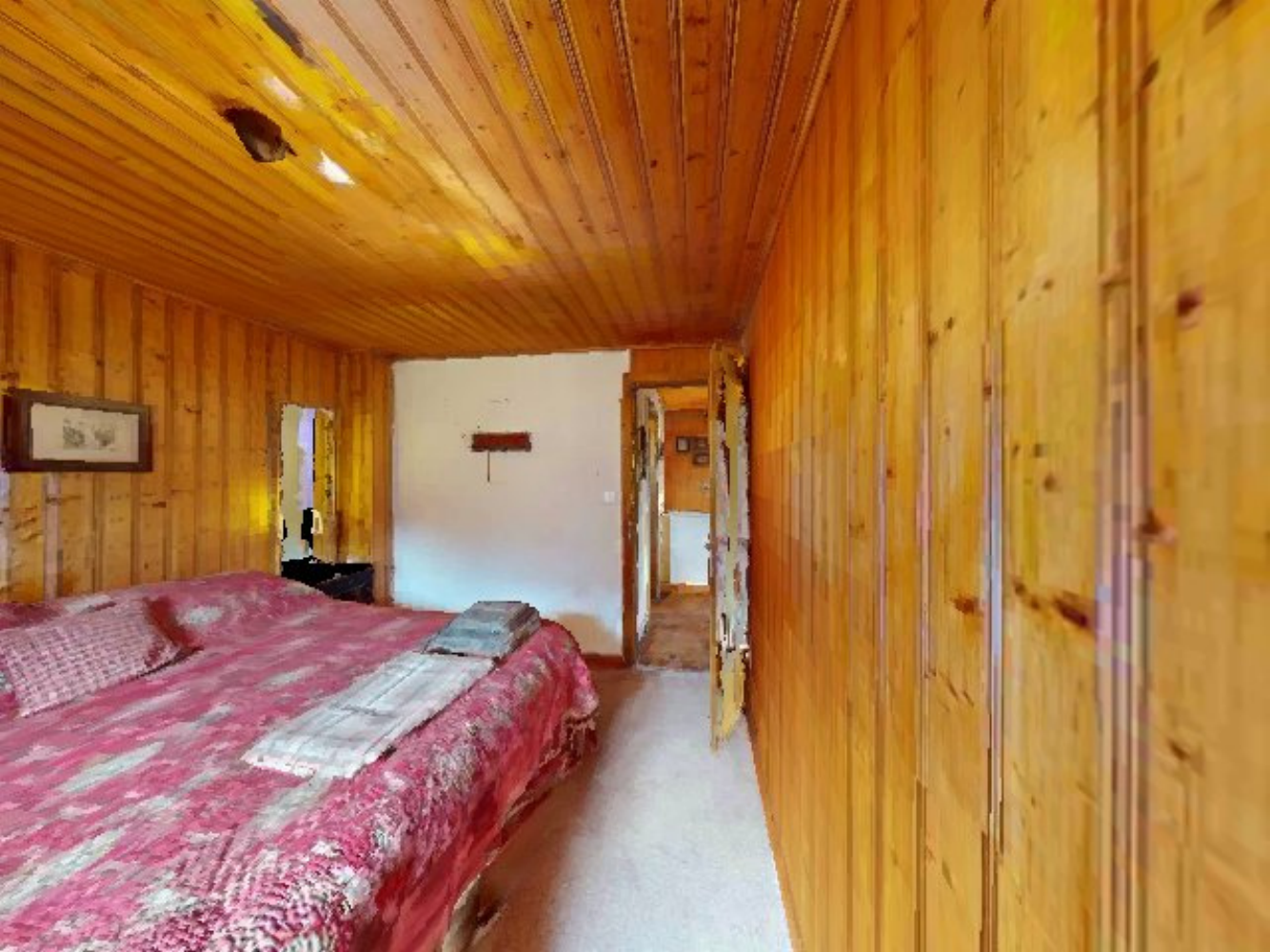}\par
\traceheading{tracemuted}{Thinking}{Turn 10 | L23}
\begin{tracethinking}
I need to move the corridor ground at coordinates x536 y665, specifically beyond the threshold marked at 340,319 within the doorway.
It seems like a straightforward task, but I want to make sure I measure everything correctly before making any changes.
I also want to consider how this adjustment will affect the overall layout and accessibility.
Let's take it step by step to ensure it goes smoothly.
\end{tracethinking}
\traceheading{traceblue}{Tool /\allowbreak{} vln\_\allowbreak{}move}{C10 | Turn 10 | L23}
\begin{lstlisting}[style=tracecall]
instruction: Move toward the ground at the open doorway ahead.
point: [533, 670]
\end{lstlisting}
\traceheading{tracegreen}{Result /\allowbreak{} vln\_\allowbreak{}move}{C10 | L24}
\begin{lstlisting}[style=traceresult]
VLN movement finished:
- Displacement: 2.97 m
- Displacement direction: front-right (6.6 deg)
- Heading change: no turn (0 deg)
A terminal first-person image was captured automatically; use it directly to decide the next step.
- Automatic observation saved: /workspace/observation/observation-005.jpg
\end{lstlisting}
\traceheading{tracegreen}{Returned observation}{C10 | L24}
\par\smallskip\noindent\includegraphics[width=0.33\linewidth]{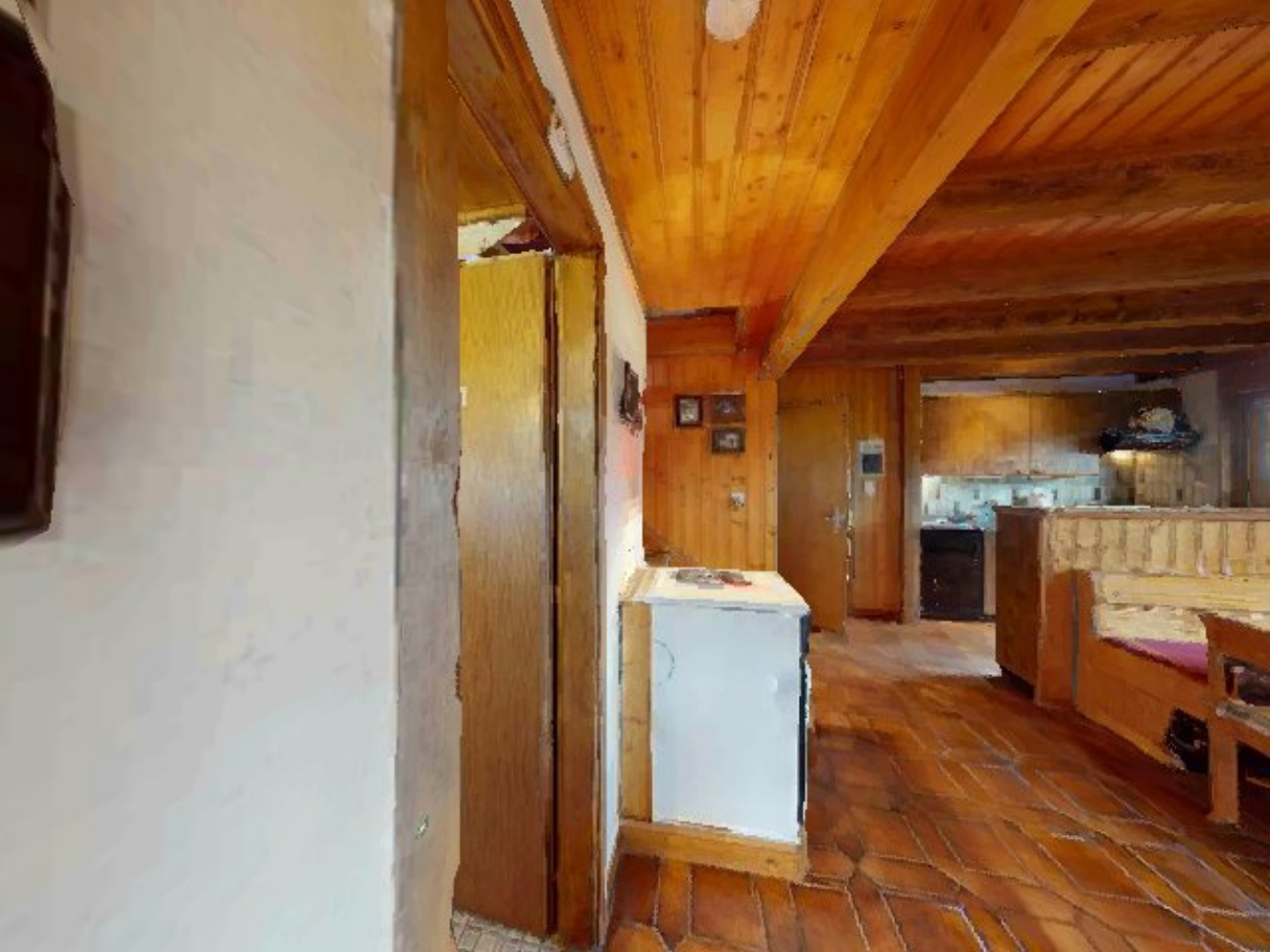}\par
\traceheading{tracemuted}{Thinking}{Turn 11 | L25}
\begin{tracethinking}
I'm noticing that there's a kitchen and dining area visible, which probably means there's a sofa somewhere else in the space.
This layout could create a cozy atmosphere where the kitchen and living areas flow together.
I wonder if the user prefers an open concept or if they like having separate areas for dining and lounging.
There are so many possibilities for how to design and utilize the space effectively.
\end{tracethinking}
\traceheading{traceblue}{Tool /\allowbreak{} write}{C11 | Turn 11 | L25}
\begin{lstlisting}[style=tracecall]
path: exploration_notes.md
content:
# Current task: Go to the sofa

- Scene: q3zU7Yy5E5s.
- Goal: Reach the sofa.
- Current state: At the bedroom exit, facing the open-plan kitchen/dining area.
- Actions taken: Looked around by turning right, moved 1.65 m around the right side of the bed, turned left 90 degrees, then moved 2.97 m to the doorway.
- Key findings: The bedroom exit connects to the shared kitchen/dining area, with the kitchen directly ahead and a wooden bench on the right. See [Common area at the doorway](observation/observation-005.jpg).
- Uncertainties: Sofa not yet visible; inspect the right side.
- Latest observation: observation/observation-005.jpg.
- Next step: Turn right 90 degrees to inspect the common area.
\end{lstlisting}
\traceheading{tracegreen}{Result /\allowbreak{} write}{C11 | L26}
\begin{lstlisting}[style=traceresult]
Successfully wrote to exploration_notes.md
\end{lstlisting}
\traceheading{tracemuted}{Thinking}{Turn 12 | L27}
\begin{tracethinking}
I need to consider the seating options, specifically looking at the dining area and possibly the sofa.
I'll take a moment to think about how everything is arranged and if it promotes comfort and interaction.
It feels essential to ensure the space is inviting and functional for gatherings or casual conversations.
Let's explore how to make the seating layout work better for everyone who uses the space.
\end{tracethinking}
\traceheading{traceblue}{Tool /\allowbreak{} vln\_\allowbreak{}move}{C12 | Turn 12 | L27}
\begin{lstlisting}[style=tracecall]
instruction: Turn right 90 degrees.
\end{lstlisting}
\traceheading{tracegreen}{Result /\allowbreak{} vln\_\allowbreak{}move}{C12 | L28}
\begin{lstlisting}[style=traceresult]
VLN movement finished:
- Displacement: 0 m
- Displacement direction: none (no planar displacement)
- Heading change: right turn of 90 deg
A terminal first-person image was captured automatically; use it directly to decide the next step.
- Automatic observation saved: /workspace/observation/observation-006.jpg
\end{lstlisting}
\traceheading{tracegreen}{Returned observation}{C12 | L28}
\par\smallskip\noindent\includegraphics[width=0.33\linewidth]{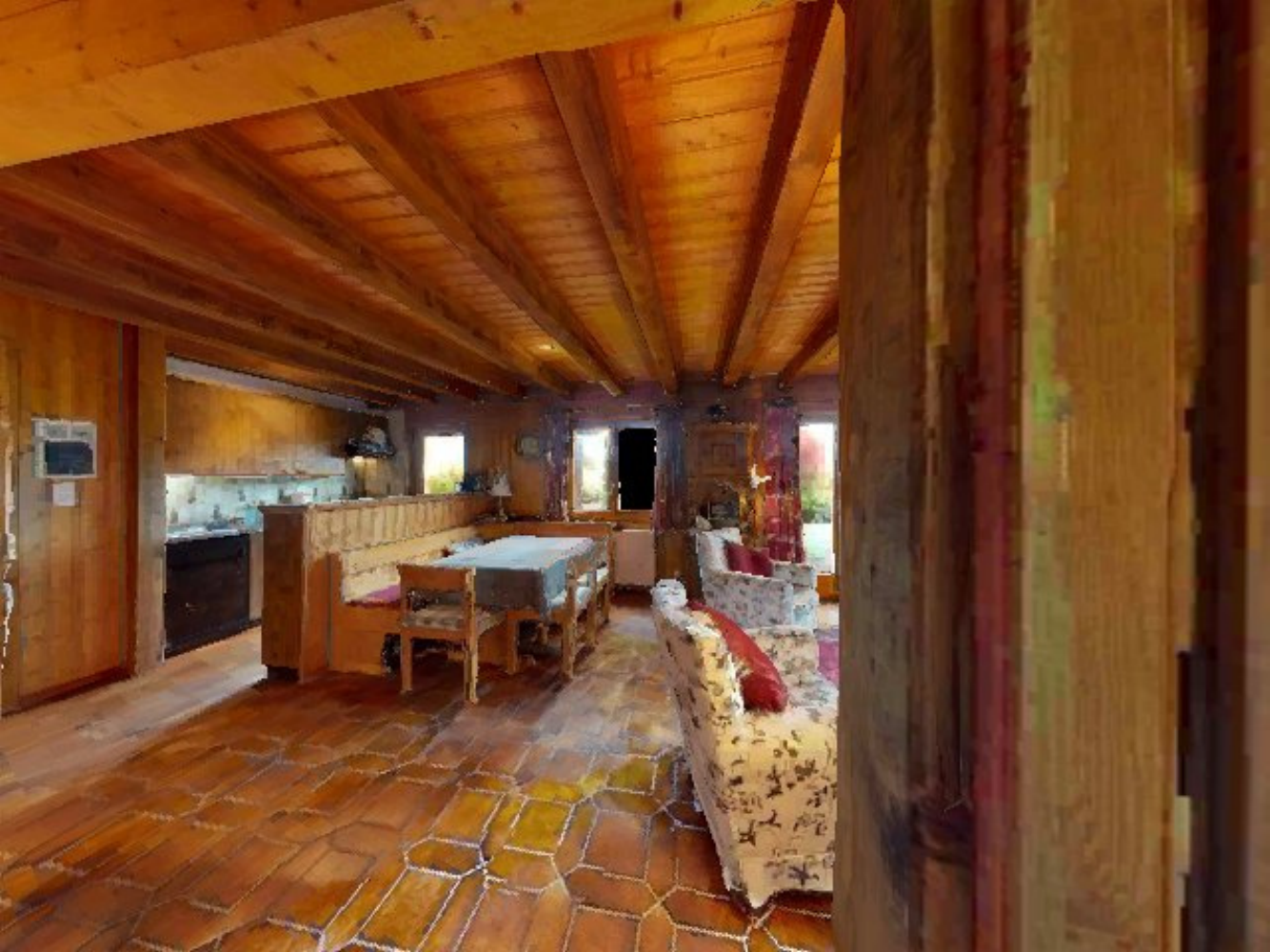}\par
\traceheading{tracemuted}{Thinking}{Turn 13 | L29}
\begin{tracethinking}
I'm noticing the sofa on the right side has a patterned back.
It looks like I might need to move it towards the ground and maybe position it closer to the center right.
I wonder if this adjustment will improve the overall layout and make things more cohesive.
Let's think about how this change affects both the space and the flow.
Moving it seems like it could create a more inviting environment.
\end{tracethinking}
\traceheading{traceblue}{Tool /\allowbreak{} vln\_\allowbreak{}move}{C13 | Turn 13 | L29}
\begin{lstlisting}[style=tracecall]
instruction: Move toward the open ground ahead and left of the patterned chair.
point: [481, 788]
\end{lstlisting}
\traceheading{tracegreen}{Result /\allowbreak{} vln\_\allowbreak{}move}{C13 | L30}
\begin{lstlisting}[style=traceresult]
VLN movement finished:
- Displacement: 1.7 m
- Displacement direction: front-left (8.4 deg)
- Heading change: no turn (0 deg)
A terminal first-person image was captured automatically; use it directly to decide the next step.
- Automatic observation saved: /workspace/observation/observation-007.jpg
\end{lstlisting}
\traceheading{tracegreen}{Returned observation}{C13 | L30}
\par\smallskip\noindent\includegraphics[width=0.33\linewidth]{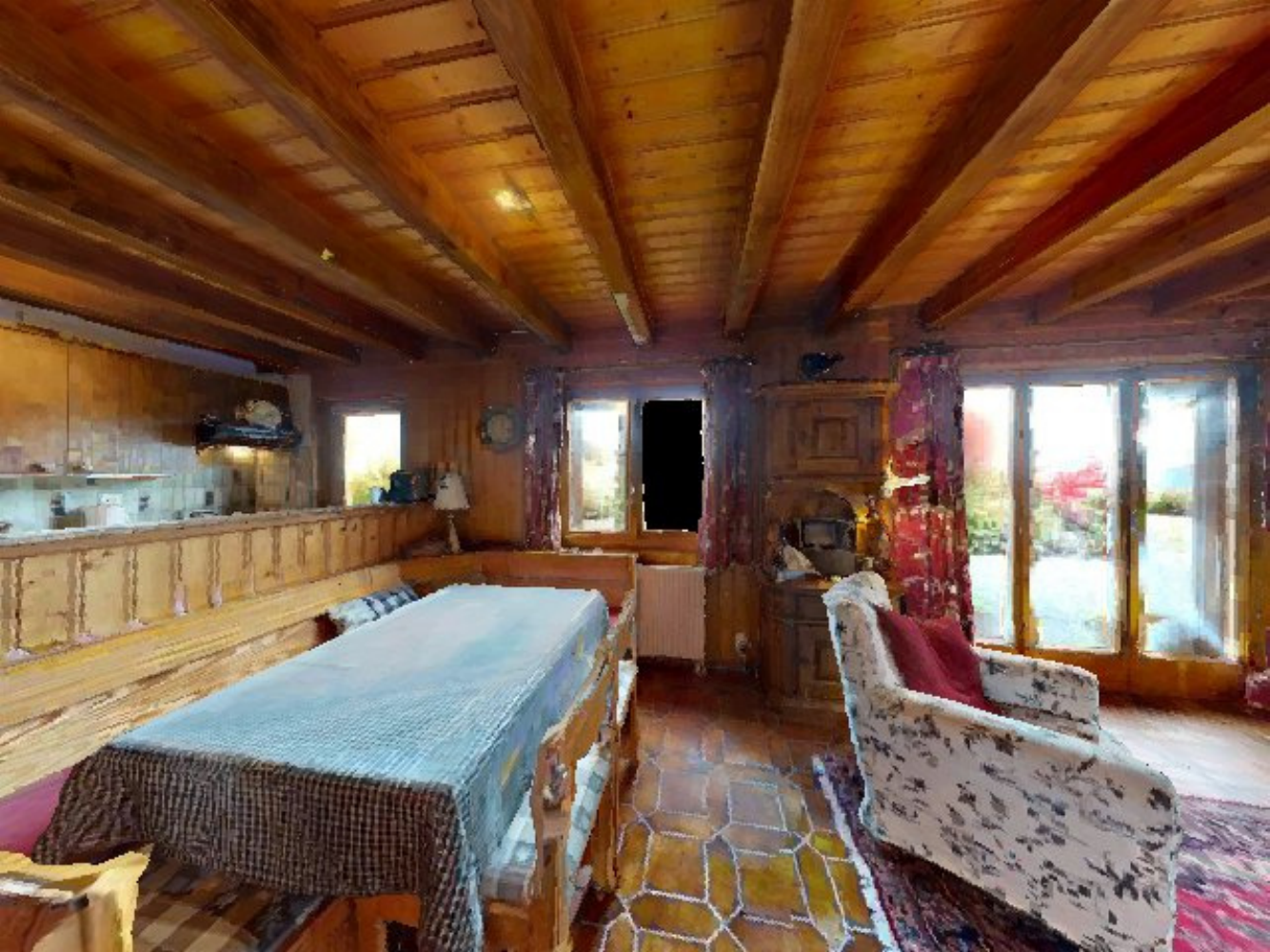}\par
\traceheading{tracemuted}{Thinking}{Turn 14 | L31}
\begin{tracethinking}
I need to turn right to find the sofa, which is in the living room right behind the chair.
It's a clear direction, but I want to make sure I don't miss anything along the way.
So I'll keep an eye out for landmarks or other furniture that might help me navigate better.
Let's get there smoothly and ensure the user can relax comfortably on that sofa once we're done arranging things!
\end{tracethinking}
\traceheading{traceblue}{Tool /\allowbreak{} vln\_\allowbreak{}move}{C14 | Turn 14 | L31}
\begin{lstlisting}[style=tracecall]
instruction: Turn right 90 degrees.
\end{lstlisting}
\traceheading{tracegreen}{Result /\allowbreak{} vln\_\allowbreak{}move}{C14 | L32}
\begin{lstlisting}[style=traceresult]
VLN movement finished:
- Displacement: 0 m
- Displacement direction: none (no planar displacement)
- Heading change: right turn of 90 deg
A terminal first-person image was captured automatically; use it directly to decide the next step.
- Automatic observation saved: /workspace/observation/observation-008.jpg
\end{lstlisting}
\traceheading{tracegreen}{Returned observation}{C14 | L32}
\par\smallskip\noindent\includegraphics[width=0.33\linewidth]{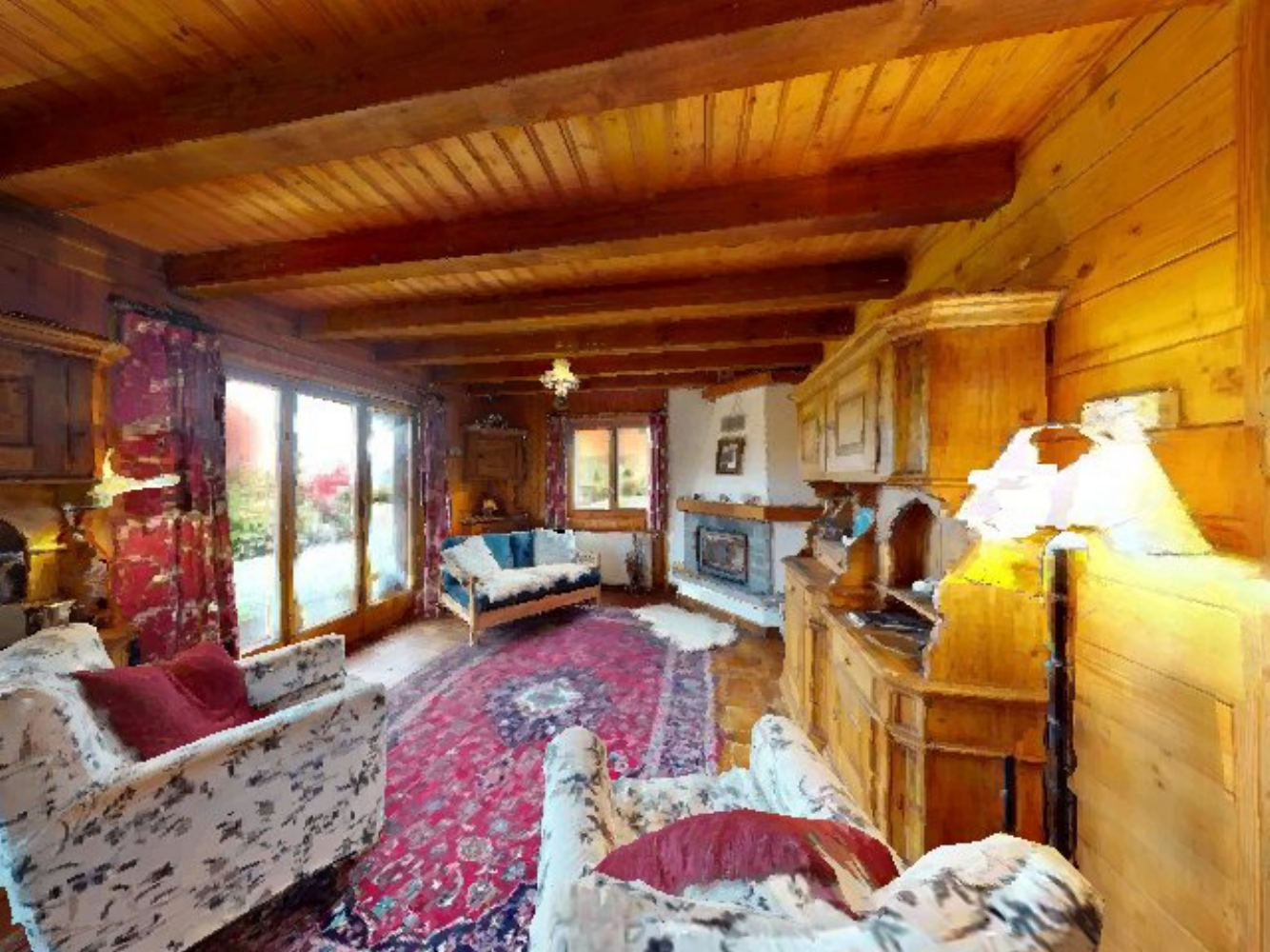}\par
\traceheading{tracemuted}{Thinking}{Turn 15 | L33}
\begin{tracethinking}
I'm thinking about the sofa arrangement.
There's a clear blue sofa ahead, and I've got armchairs in the foreground.
I need to move the rug to a central position between the chairs near the blue sofa, specifically at coordinates x451y725.
Once I've placed the rug correctly, I can then move the sofa into position.
This should create a cozy and inviting atmosphere in the room.
Let's make sure everything flows well together!
\end{tracethinking}
\traceheading{traceblue}{Tool /\allowbreak{} write}{C15 | Turn 15 | L33}
\begin{lstlisting}[style=tracecall]
path: exploration_notes.md
content:
# Current task: Go to the sofa

- Scene: q3zU7Yy5E5s.
- Goal: Reach the sofa.
- Current state: Entered the living/dining area from the bedroom doorway and turned toward the living room.
- Actions taken: Took the passage to the right of the bed to the doorway; turned right and entered the open ground between the dining table and patterned chair, then turned right 90 degrees.
- Key findings: A light-blue wooden-frame sofa is visible near the far window; the carpet ahead is traversable. The patterned furniture on both sides consists of armchairs. See [Blue sofa and living room](observation/observation-008.jpg).
- Latest observation: observation/observation-008.jpg.
- Uncertainties: No obvious obstruction; need to go around the armchairs on both sides.
- Next step: Move toward the carpet in front of the blue sofa.
\end{lstlisting}
\traceheading{tracegreen}{Result /\allowbreak{} write}{C15 | L34}
\begin{lstlisting}[style=traceresult]
Successfully wrote to exploration_notes.md
\end{lstlisting}
\traceheading{tracemuted}{Thinking}{Turn 16 | L35}
\begin{tracethinking}
I need to focus on the carpet layout.
The coordinates x451 and y718 are pointing to a specific spot, likely near a blue sofa.
I want to make sure the carpet covers that area effectively and complements the sofa.
It's important that everything aligns well visually and functionally.
Let's think about how the colors and patterns interact with each other too.
I'll visualize how it all comes together in the room's design.
\end{tracethinking}
\traceheading{traceblue}{Tool /\allowbreak{} vln\_\allowbreak{}move}{C16 | Turn 16 | L35}
\begin{lstlisting}[style=tracecall]
instruction: Move toward the open carpet in front of the blue sofa.
point: [445, 726]
\end{lstlisting}
\traceheading{tracegreen}{Result /\allowbreak{} vln\_\allowbreak{}move}{C16 | L36}
\begin{lstlisting}[style=traceresult]
VLN movement finished:
- Displacement: 2.23 m
- Displacement direction: front-left (11.2 deg)
- Heading change: right turn of 30 deg
A terminal first-person image was captured automatically; use it directly to decide the next step.
- Automatic observation saved: /workspace/observation/observation-009.jpg
\end{lstlisting}
\traceheading{tracegreen}{Returned observation}{C16 | L36}
\par\smallskip\noindent\includegraphics[width=0.33\linewidth]{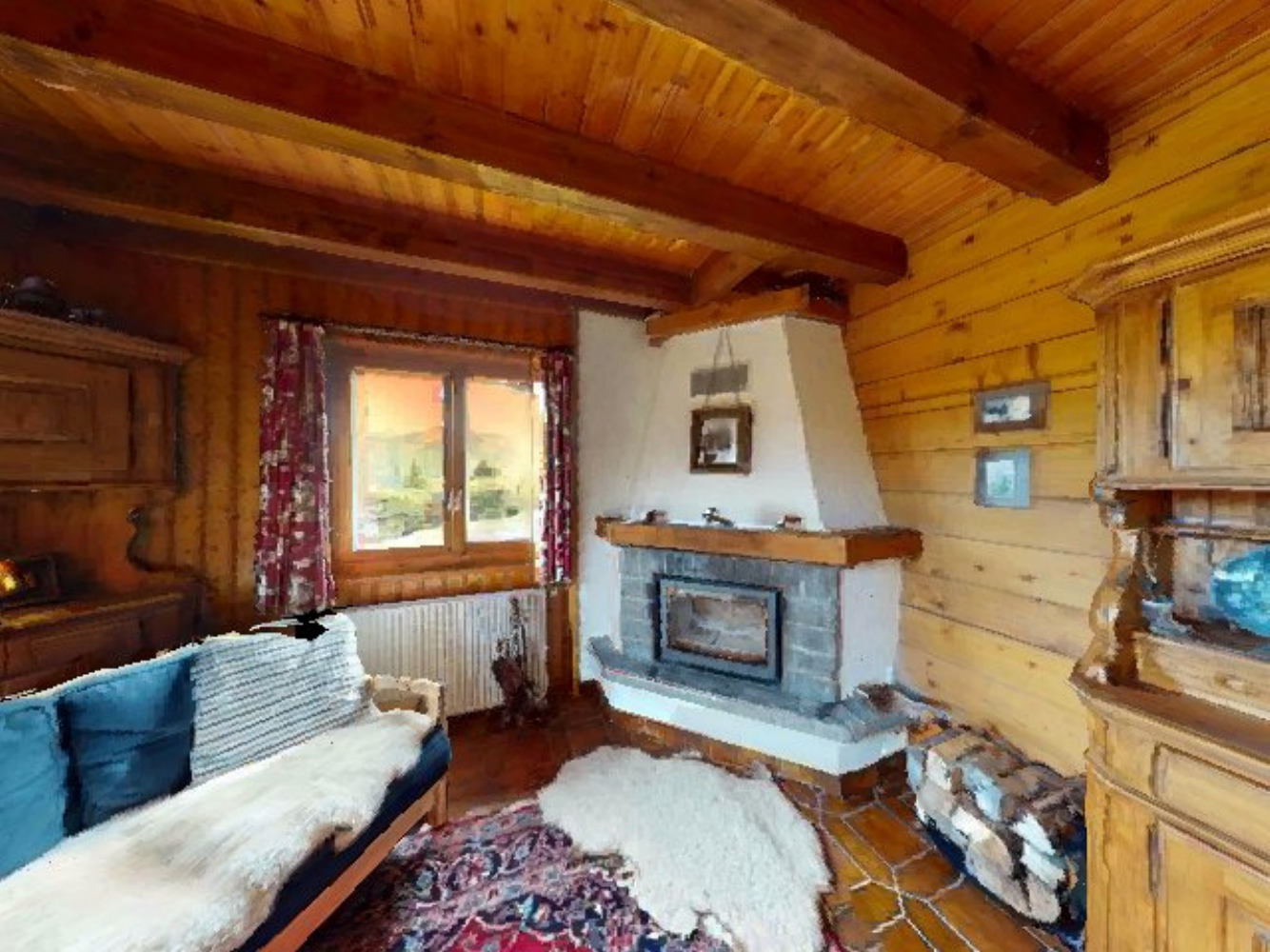}\par
\traceheading{tracemuted}{Thinking}{Turn 17 | L37}
\begin{tracethinking}
I need to move the sofa a little closer to the floor, specifically at the coordinates [351, 883].
It feels like I'm too close already, so I'll aim for a moderate distance of about 0.7 meters to the sofa.
Let's see how that adjustment feels when I try it!
Making these small tweaks can really improve comfort, and it's important to get it just right for an enjoyable experience.
\end{tracethinking}
\traceheading{traceblue}{Tool /\allowbreak{} vln\_\allowbreak{}move}{C17 | Turn 17 | L37}
\begin{lstlisting}[style=tracecall]
instruction: Move toward the carpeted ground in front of the blue sofa cushions.
point: [348, 882]
\end{lstlisting}
\traceheading{tracegreen}{Result /\allowbreak{} vln\_\allowbreak{}move}{C17 | L38}
\begin{lstlisting}[style=traceresult]
VLN movement finished:
- Displacement: 1.46 m
- Displacement direction: front-left (20.1 deg)
- Heading change: left turn of 30 deg
A terminal first-person image was captured automatically; use it directly to decide the next step.
- Automatic observation saved: /workspace/observation/observation-010.jpg
\end{lstlisting}
\traceheading{tracegreen}{Returned observation}{C17 | L38}
\par\smallskip\noindent\includegraphics[width=0.33\linewidth]{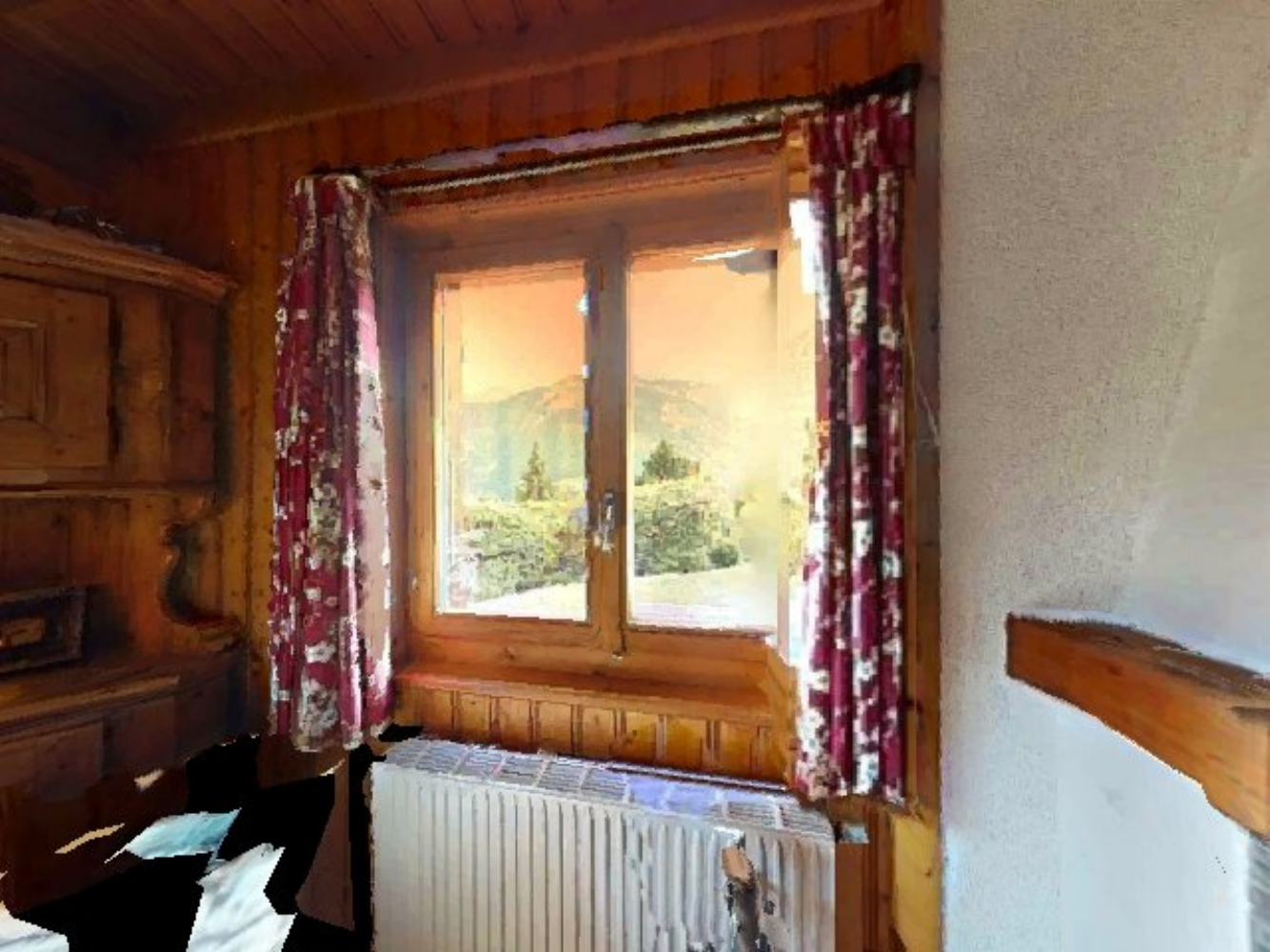}\par
\traceheading{tracemuted}{Thinking}{Turn 18 | L39}
\begin{tracethinking}
I realized that I misjudged the target's position near the floor, thinking it was at the end of the sofa instead.
Now the sofa is off to the left of my view, so I need to turn left 90 degrees to get a better look at it and confirm its exact location.
It's important to make sure I align my focus correctly to avoid missing it again.
Let's check this out!
\end{tracethinking}
\traceheading{traceblue}{Tool /\allowbreak{} vln\_\allowbreak{}move}{C18 | Turn 18 | L39}
\begin{lstlisting}[style=tracecall]
instruction: Turn left 90 degrees.
\end{lstlisting}
\traceheading{tracegreen}{Result /\allowbreak{} vln\_\allowbreak{}move}{C18 | L40}
\begin{lstlisting}[style=traceresult]
VLN movement finished:
- Displacement: 0 m
- Displacement direction: none (no planar displacement)
- Heading change: left turn of 90 deg
A terminal first-person image was captured automatically; use it directly to decide the next step.
- Automatic observation saved: /workspace/observation/observation-011.jpg
\end{lstlisting}
\traceheading{tracegreen}{Returned observation}{C18 | L40}
\par\smallskip\noindent\includegraphics[width=0.33\linewidth]{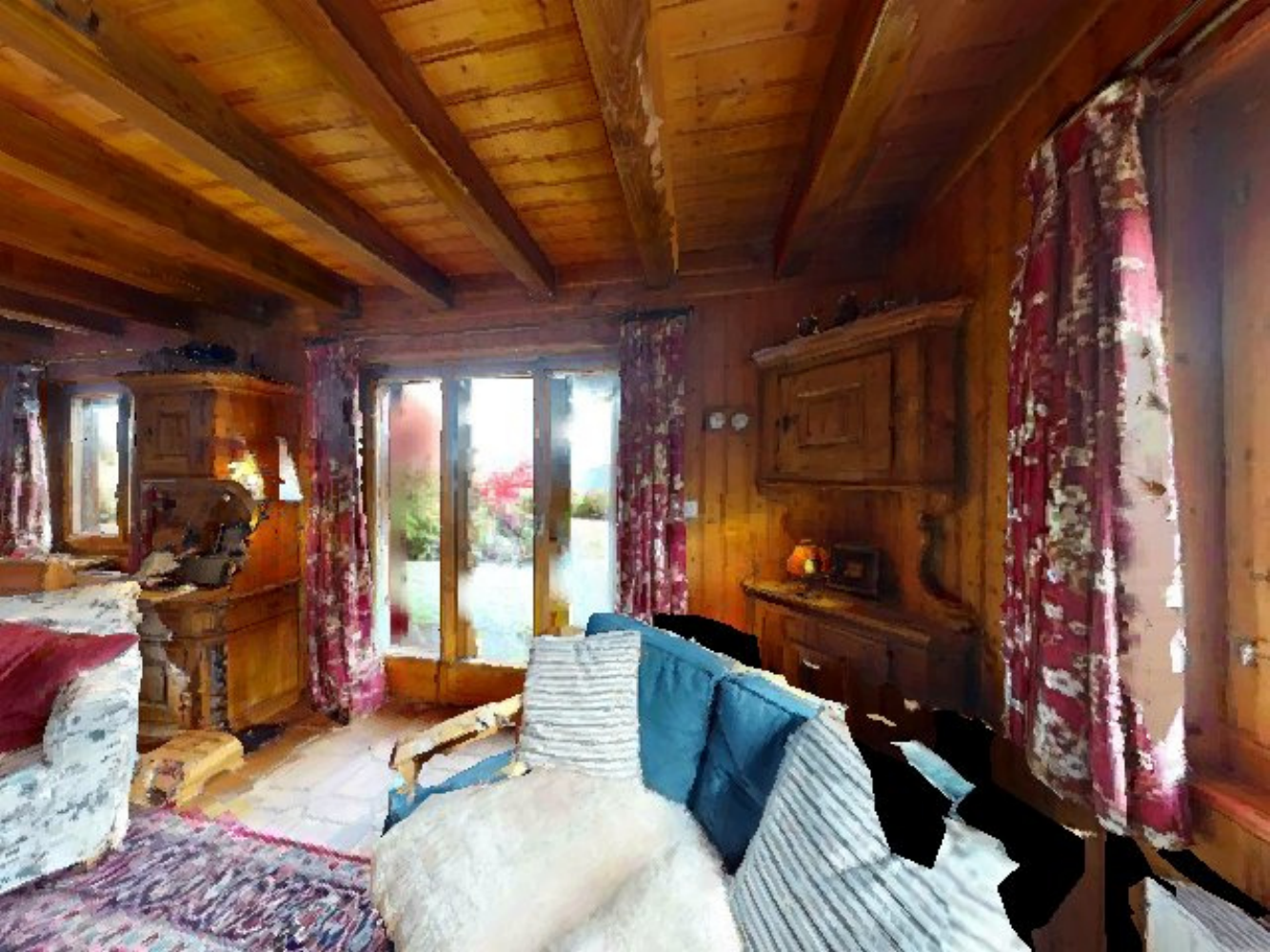}\par
\traceheading{tracemuted}{Thinking}{Turn 19 | L41}
\begin{tracethinking}
I'm noting that the sofa is now very close, filling the bottom right corner.
I think I could finish arranging it effectively, ensuring the front view is comfortable.
My target position is at the far end of the floor near the right, next to the sofa, so I need to move slightly left of center to face it better.
It seems I can also turn the sofa slightly for a better view.
Let's keep it simple and efficient!
\end{tracethinking}
\traceheading{traceblue}{Tool /\allowbreak{} vln\_\allowbreak{}move}{C19 | Turn 19 | L41}
\begin{lstlisting}[style=tracecall]
instruction: Turn left 30 degrees.
\end{lstlisting}
\traceheading{tracegreen}{Result /\allowbreak{} vln\_\allowbreak{}move}{C19 | L42}
\begin{lstlisting}[style=traceresult]
VLN movement finished:
- Displacement: 0 m
- Displacement direction: none (no planar displacement)
- Heading change: left turn of 30 deg
A terminal first-person image was captured automatically; use it directly to decide the next step.
- Automatic observation saved: /workspace/observation/observation-012.jpg
\end{lstlisting}
\traceheading{tracegreen}{Returned observation}{C19 | L42}
\par\smallskip\noindent\includegraphics[width=0.33\linewidth]{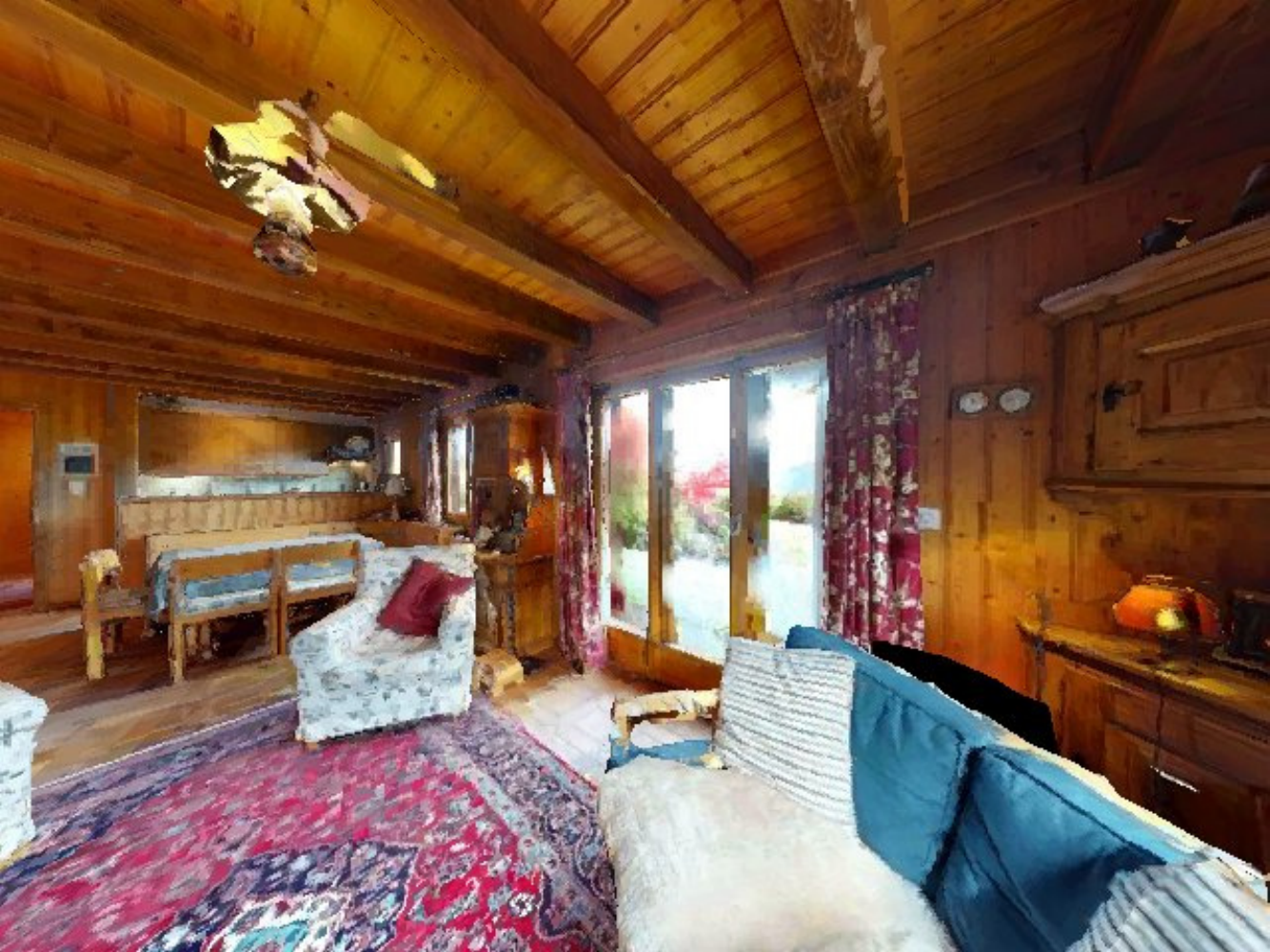}\par
\traceheading{tracemuted}{Thinking}{Turn 20 | L43}
\begin{tracethinking}
I'm noticing that there's a floor near the left arm of the sofa at coordinates x451,901, and the bottom corner of the sofa extends to 1000.
I should take a small step beside the left front of the sofa, which is at [454,890] on the ground rug, ensuring it's clear.
After that, I'll stop and make sure everything is in order.
It feels good to take my time and ensure safety in this process.
\end{tracethinking}
\traceheading{traceblue}{Tool /\allowbreak{} vln\_\allowbreak{}move}{C20 | Turn 20 | L43}
\begin{lstlisting}[style=tracecall]
instruction: Move toward the ground ahead and left of the blue sofa, and stop beside it.
point: [446, 880]
\end{lstlisting}
\traceheading{tracegreen}{Result /\allowbreak{} vln\_\allowbreak{}move}{C20 | L44}
\begin{lstlisting}[style=traceresult]
VLN movement finished:
- Displacement: 1.39 m
- Displacement direction: front-left (19.6 deg)
- Heading change: left turn of 30 deg
A terminal first-person image was captured automatically; use it directly to decide the next step.
- Automatic observation saved: /workspace/observation/observation-013.jpg
\end{lstlisting}
\traceheading{tracegreen}{Returned observation}{C20 | L44}
\par\smallskip\noindent\includegraphics[width=0.33\linewidth]{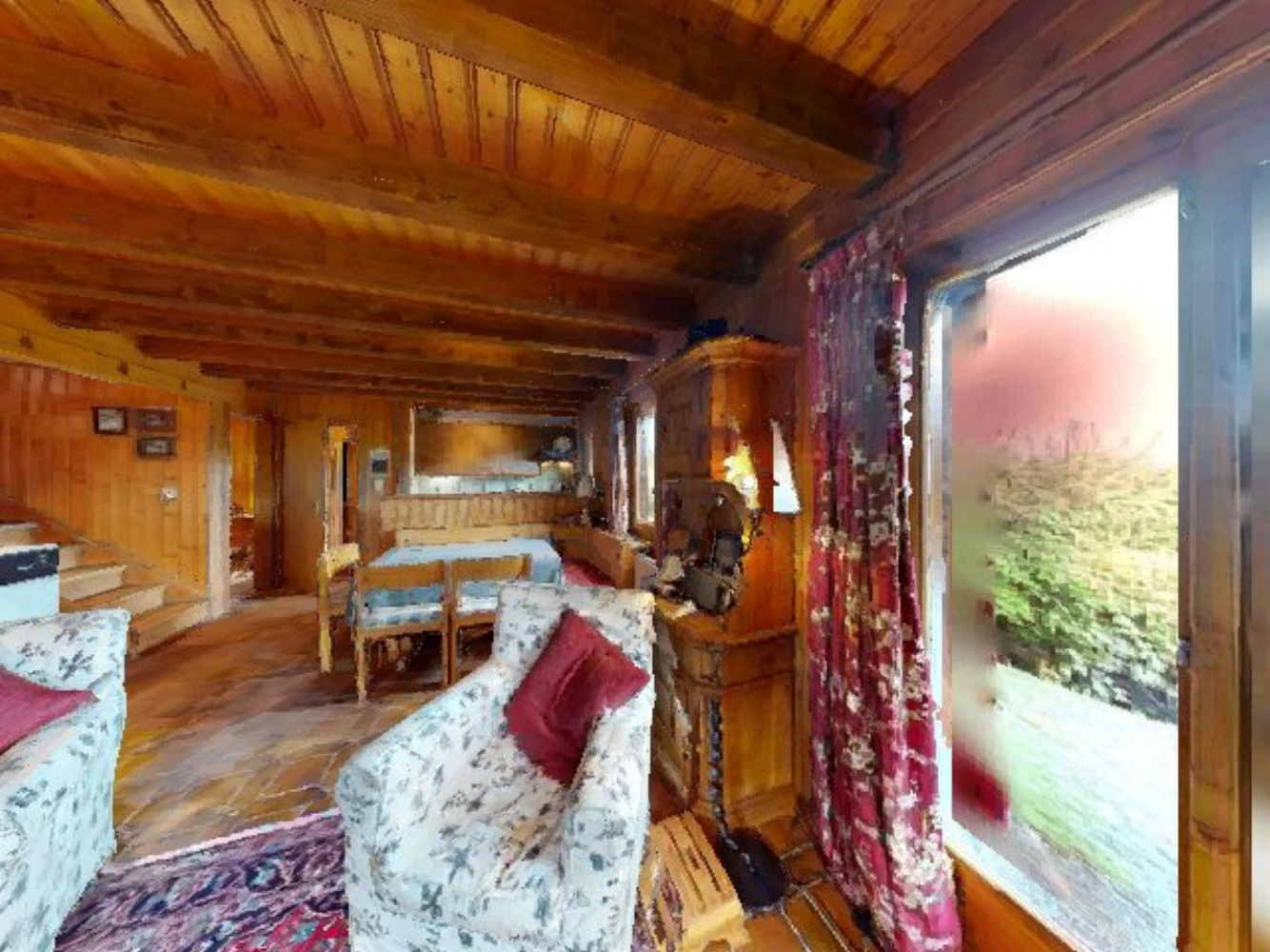}\par
\traceheading{tracemuted}{Thinking}{Turn 21 | L45}
\begin{tracethinking}
I noticed I accidentally moved the sofa to the left front corner, but now it's facing the wrong direction.
To fix this, I need to turn the sofa 90 degrees to the right so it aligns with where I want it to be.
Let's make sure it's positioned correctly for the best flow in the room.
Time to give it another shot!
\end{tracethinking}
\traceheading{traceblue}{Tool /\allowbreak{} vln\_\allowbreak{}move}{C21 | Turn 21 | L45}
\begin{lstlisting}[style=tracecall]
instruction: Turn right 90 degrees.
\end{lstlisting}
\traceheading{tracegreen}{Result /\allowbreak{} vln\_\allowbreak{}move}{C21 | L46}
\begin{lstlisting}[style=traceresult]
VLN movement finished:
- Displacement: 0 m
- Displacement direction: none (no planar displacement)
- Heading change: right turn of 90 deg
A terminal first-person image was captured automatically; use it directly to decide the next step.
- Automatic observation saved: /workspace/observation/observation-014.jpg
\end{lstlisting}
\traceheading{tracegreen}{Returned observation}{C21 | L46}
\par\smallskip\noindent\includegraphics[width=0.33\linewidth]{paper-figures/fig12_case_observations/rl_l046_b01.pdf}\par
\traceheading{tracemuted}{Thinking}{Turn 22 | L47}
\begin{tracethinking}
I've got the sofa positioned very closely now.
I'm thinking it would be helpful to finish organizing my notes by archiving this scene properly.
My focus will be on ensuring everything is clear and organized at the root level.
I just need to make sure I have all my notes sorted so that the scene organization feels complete and functional.
It's essential to keep my work structured for easy access later!
\end{tracethinking}
\traceheading{traceblue}{Tool /\allowbreak{} write}{C22 | Turn 22 | L47}
\begin{lstlisting}[style=tracecall]
path: exploration_notes.md
content:
# Current task: Go to the sofa

- Scene: q3zU7Yy5E5s.
- Goal: Reach the sofa.
- Current state: Task complete. Stopped beside the left end of the light-blue wooden-frame sofa near the window, facing the sofa and window.
- Actions taken: Left the bedroom with wooden walls via the right side of the bed and entered the kitchen/dining area; turned toward the living room, approached the blue sofa, moved beside its left end, then turned right 90 degrees to confirm the position.
- Key findings: The living and dining areas are connected. The blue wooden-frame sofa is between the floor-to-ceiling window and fireplace; see [Full sofa view](observation/observation-008.jpg). The agent is now beside the sofa; see [Final view beside the sofa](observation/observation-014.jpg).
- Uncertainties: No issue affecting task completion.
- Latest observation: observation/observation-014.jpg, saved to disk.
- Next step: Remain at the current position and await a new task.
\end{lstlisting}
\traceheading{tracegreen}{Result /\allowbreak{} write}{C22 | L48}
\begin{lstlisting}[style=traceresult]
Successfully wrote to exploration_notes.md
\end{lstlisting}
\traceheading{tracemuted}{Thinking}{Turn 23 | L49}
\begin{tracethinking}
I need to organize my notes more effectively by scene.
The root requirement is clear: organize all observations under each scene's keyframes.
I should create folders for scenes using the format "scenes/\allowbreak{}scene-name/\allowbreak{}task/\allowbreak{}keyframes" and make copies of the necessary files.
I'm also thinking about whether I need to include any current images or observations in the root scene directory.
I should create scene keyframes based on the requirements and keep everything concise.
\end{tracethinking}
\traceheading{traceblue}{Tool /\allowbreak{} bash}{C23 | Turn 23 | L49}
\begin{lstlisting}[style=tracecall]
command: mkdir -p 'scenes/q3zU7Yy5E5s/go-to-sofa/keyframes'; cp observation/observation-008.jpg scenes/q3zU7Yy5E5s/go-to-sofa/keyframes/living-room-sofa.jpg; cp observation/observation-014.jpg scenes/q3zU7Yy5E5s/go-to-sofa/keyframes/arrived-sofa.jpg; test -f observation/observation-014.jpg
timeout: 10
\end{lstlisting}
\traceheading{tracegreen}{Result /\allowbreak{} bash}{C23 | L50}
\begin{lstlisting}[style=traceresult]
(no output)
\end{lstlisting}
\traceheading{tracemuted}{Thinking}{Turn 24 | L51}
\begin{tracethinking}
I need to make sure my note images are well-organized for the long term.
Currently, they're acceptable, but I can enhance organization by adding headings for each scene.
I'll also create keyframes and copy them over, making concise replacements as needed.
It seems easier to rewrite everything to make it cleaner by summarizing and removing any duplicates.
Once I've refined the scene, I'll ensure everything is organized correctly with key references intact.
\end{tracethinking}
\traceheading{traceblue}{Tool /\allowbreak{} write}{C24 | Turn 24 | L51}
\begin{lstlisting}[style=tracecall]
path: exploration_notes.md
content:
# Current task: Go to the sofa

- Scene: q3zU7Yy5E5s.
- Goal: Reach the sofa.
- Current state: Completed; stopped beside the left end of the light-blue wooden-frame sofa near the window.
- Actions taken: Took the passage to the right of the bedroom bed to the exit, entered the kitchen/dining area, and crossed the open ground beside the dining table and armchairs to reach the sofa area.
- Key findings: The blue wooden-frame sofa is between the living-room floor-to-ceiling window and fireplace. See [Living-room sofa location](scenes/q3zU7Yy5E5s/go-to-sofa/keyframes/living-room-sofa.jpg).
- Arrival confirmation: Currently beside the left end of the sofa. See [Final position](scenes/q3zU7Yy5E5s/go-to-sofa/keyframes/arrived-sofa.jpg).
- Failures or uncertainties: None.
- Latest observation: observation/observation-014.jpg; keyframes saved by scene.
- Next step: Stop in place and await a new task.
\end{lstlisting}
\traceheading{tracegreen}{Result /\allowbreak{} write}{C24 | L52}
\begin{lstlisting}[style=traceresult]
Successfully wrote to exploration_notes.md
\end{lstlisting}
\traceheading{tracemuted}{Thinking}{Turn 25 | L53}
\begin{tracethinking}
I think I need to ensure I'm clear on the instructions about responding to the user.
I must not say anything excessive, but a simple phrase like "I'm now beside the sofa" seems appropriate.
The user likely expects a straightforward answer.
Using clear and direct language will work best in this case to communicate effectively without overwhelming them with extra details.
It's about finding that balance of being concise yet informative.
\end{tracethinking}
\traceheading{traceblue}{Assistant}{Turn 25 | L53}
\begin{tracespeech}
I'm beside the sofa.
\end{tracespeech}
\end{casetrace}
\subsection{GPT-6 Astra}
In HM3D v2 validation episode 4, GPT-6 Astra backed up at the bedroom doorway, adjusted its heading, and reached the target sofa.

\begin{casetrace}{GPT-6 Astra}
\traceheading{traceblue}{Task}{L4}
\begin{tracespeech}
Go to the sofa.
\end{tracespeech}
\traceheading{traceblue}{Tool /\allowbreak{} bash}{C01 | Turn 01 | L5}
\begin{lstlisting}[style=tracecall]
command: ls -la; if [ -f exploration_notes.md ]; then printf '\n---notes exist---\n'; fi
timeout: 10
\end{lstlisting}
\traceheading{tracegreen}{Result /\allowbreak{} bash}{C01 | L6}
\begin{lstlisting}[style=traceresult]
total 28
drwxr-xr-x 6 root root 4096 Oct 28 16:12 .
drwxr-xr-x 3 root root 4096 Oct 28 07:56 ..
drwxr-xr-x 3 root root 4096 Oct 28 16:12 .wwh
d--------- 2 root root   40 Oct 28 16:12 .runtime
drwxr-xr-x 2 root root 4096 Oct 28 16:12 .tool-home
drwxr-xr-x 2 root root 4096 Oct 28 16:12 .tool-tmp
-rw-r--r-- 1 root root 5127 Oct 28 16:12 AGENTS.md
\end{lstlisting}
\traceheading{traceblue}{Tool /\allowbreak{} write}{C02 | Turn 02 | L7}
\begin{lstlisting}[style=tracecall]
path: exploration_notes.md
content:
# Current task: Go to the sofa

- Goal: Move beside the sofa.
- Scene: To be confirmed by the first observation.
- Current state: No movement yet.
- Actions taken: Checked the workspace; no previous task notes need archiving.
- Key findings / uncertainties: Sofa location unknown.
- Latest observation: Not yet obtained.
- Next step: Observe the current view to identify a visible sofa, or turn in place to look around.
\end{lstlisting}
\traceheading{tracegreen}{Result /\allowbreak{} write}{C02 | L8}
\begin{lstlisting}[style=traceresult]
Successfully wrote to exploration_notes.md
\end{lstlisting}
\traceheading{traceblue}{Tool /\allowbreak{} read}{C03 | Turn 03 | L9}
\begin{lstlisting}[style=tracecall]
path: .wwh/skills/vln-visual-reference/SKILL.md
offset: 1
limit: 2000
\end{lstlisting}
\traceheading{tracegreen}{Result /\allowbreak{} read}{C03 | L10}
\begin{lstlisting}[style=traceresult]
---
name: vln-visual-reference
description: Prepare and verify point-first visual guidance for VLN movement.
---

# VLN Visual Reference

Use only the latest image. The first movement requires `vln_observe`; every `vln_move` then returns and sequentially saves its terminal first-person image, which is the valid observation for the next move.

A supplied point must lie on visible, walkable ground in the current image and have valid same-frame metric depth. To approach an object, select the ground in front of it, never the object, wall, or furniture surface.

Run the commands below from the current workspace. All `.wwh/`, `observation/`, and `keyframes/` paths are workspace-relative; do not prepend a host or repository path.

## Choose the input

1. Prefer `point=[x,y]` when the destination is visible. Select visible, walkable ground with valid same-frame metric depth; when approaching an object, point to the ground in front of it.

Verify visually that the selected pixel is on walkable ground before calling the tool. The service checks current-frame coordinates and metric depth; valid depth alone does not establish that a point is on the ground.

All coordinates are integers normalized to 0-1000 over the full image: top-left=`(0,0)`, bottom-right=`(1000,1000)`, x increases rightward, and y increases downward.

## Verify a point

If confident, pass the point directly. Visualize it first when coordinate placement is uncertain:

```bash
python3 .wwh/skills/vln-visual-reference/scripts/visualize_point.py \
  observation/observation-001.jpg \
  --point 530 720 \
  --output keyframes/observation-001-point.jpg
```

Inspect that the red crosshair lies on the intended visible, walkable ground, then use the same coordinates:

```text
vln_move(instruction="Move toward the red-marked ground in front of the chair.", point=[530,720])
```
\end{lstlisting}
\traceheading{traceblue}{Tool /\allowbreak{} vln\_\allowbreak{}observe}{C04 | Turn 04 | L11}
\begin{lstlisting}[style=tracecall]
save_path: observation/observation-001.jpg
\end{lstlisting}
\traceheading{tracegreen}{Result /\allowbreak{} vln\_\allowbreak{}observe}{C04 | L12}
\begin{lstlisting}[style=traceresult]
Scene name: q3zU7Yy5E5s
The current image was saved to /workspace/observation/observation-001.jpg.
\end{lstlisting}
\traceheading{tracegreen}{Returned observation}{C04 | L12}
\par\smallskip\noindent\includegraphics[width=0.33\linewidth]{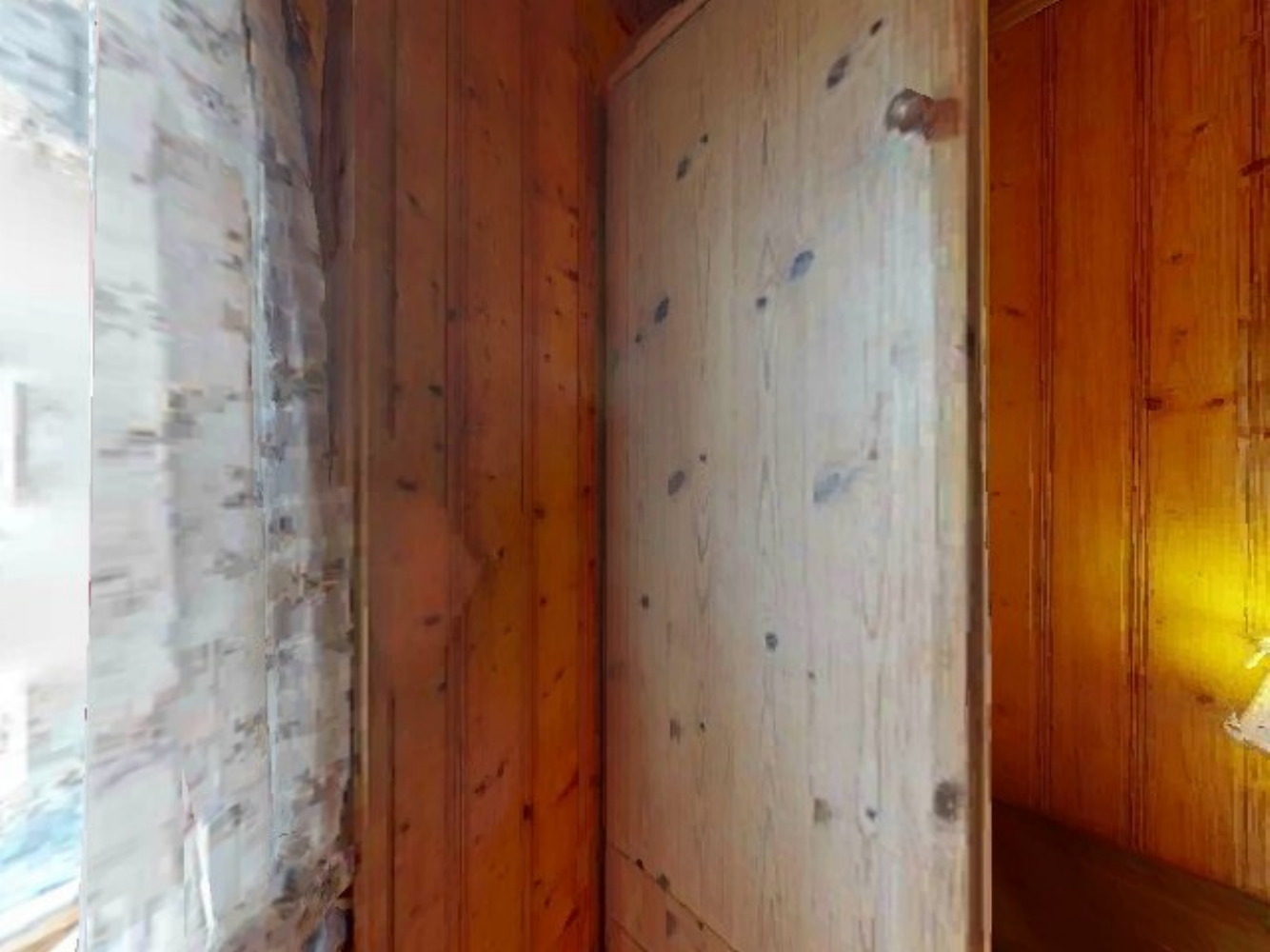}\par
\traceheading{traceblue}{Tool /\allowbreak{} edit}{C05 | Turn 05 | L13}
\begin{lstlisting}[style=tracecall]
path: exploration_notes.md
\end{lstlisting}
\traceheading{tracemuted}{Before edit}{edits[0].oldText}
\begin{lstlisting}[style=traceold]
- Scene: To be confirmed by the first observation.
- Current state: No movement yet.
- Actions taken: Checked the workspace; no previous task notes need archiving.
- Key findings / uncertainties: Sofa location unknown.
- Latest observation: Not yet obtained.
- Next step: Observe the current view to identify a visible sofa, or turn in place to look around.
\end{lstlisting}
\traceheading{tracemuted}{After edit}{edits[0].newText}
\begin{lstlisting}[style=traceresult]
- Scene: q3zU7Yy5E5s.
- Current state: Facing a wooden wall and door panel, with a window on the left.
- Actions taken: Checked the workspace; no previous task notes need archiving; completed the first observation.
- Key findings / uncertainties: No sofa is visible; a door panel blocks the view ahead. [Initial view](observation/observation-001.jpg)
- Latest observation: [observation-001](observation/observation-001.jpg).
- Next step: Turn right 90 degrees in place.
\end{lstlisting}
\traceheading{tracegreen}{Result /\allowbreak{} edit}{C05 | L14}
\begin{lstlisting}[style=traceresult]
Successfully replaced 1 block(s) in exploration_notes.md.
\end{lstlisting}
\traceheading{traceblue}{Tool /\allowbreak{} vln\_\allowbreak{}move}{C06 | Turn 06 | L15}
\begin{lstlisting}[style=tracecall]
instruction: Turn right 90 degrees.
\end{lstlisting}
\traceheading{tracegreen}{Result /\allowbreak{} vln\_\allowbreak{}move}{C06 | L16}
\begin{lstlisting}[style=traceresult]
VLN movement finished:
- Displacement: 0 m
- Displacement direction: none (no planar displacement)
- Heading change: right turn of 90 deg
A terminal first-person image was captured automatically; use it directly to decide the next step.
- Automatic observation saved: /workspace/observation/observation-002.jpg
\end{lstlisting}
\traceheading{tracegreen}{Returned observation}{C06 | L16}
\par\smallskip\noindent\includegraphics[width=0.33\linewidth]{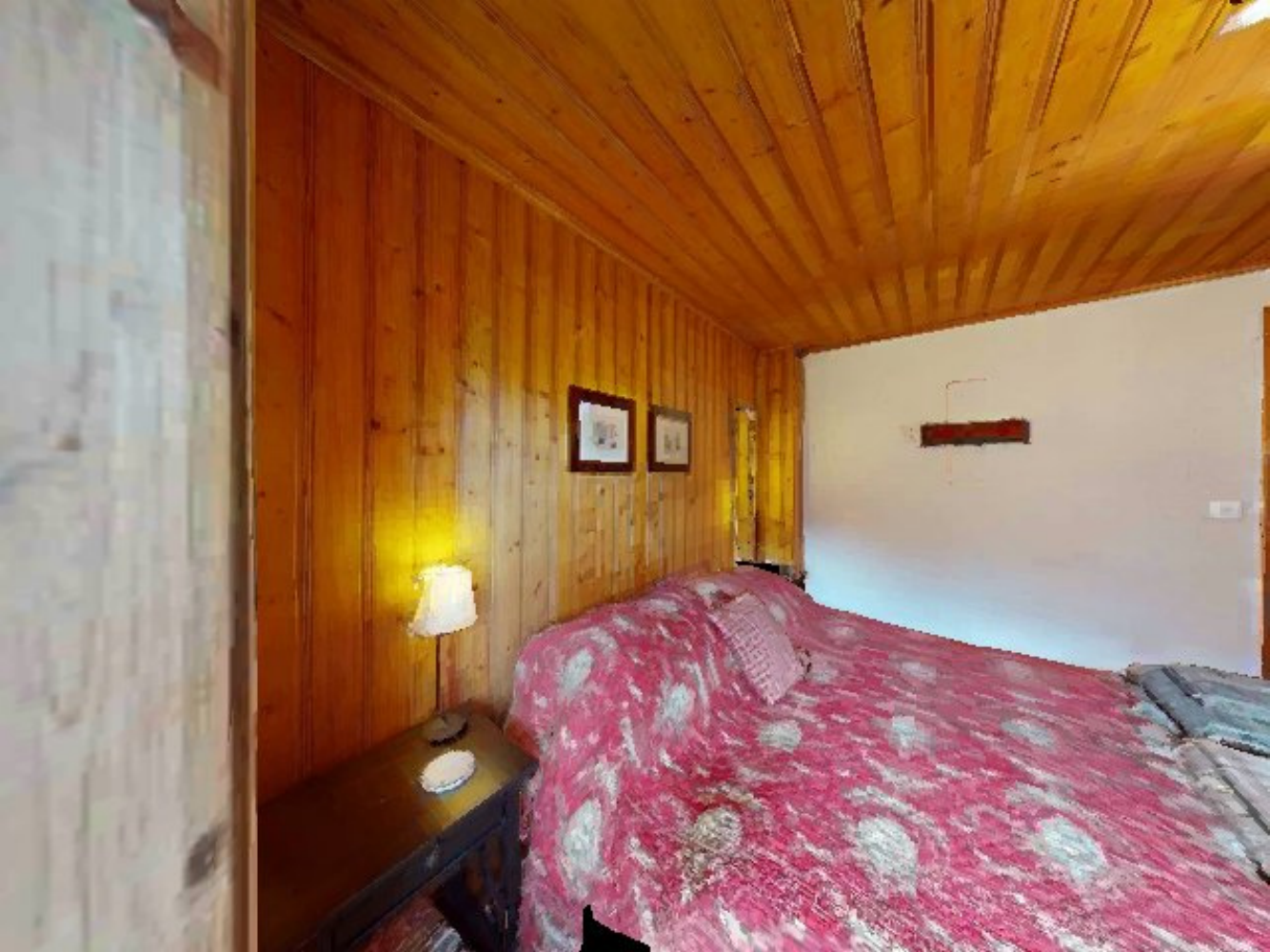}\par
\traceheading{traceblue}{Tool /\allowbreak{} vln\_\allowbreak{}move}{C07 | Turn 07 | L17}
\begin{lstlisting}[style=tracecall]
instruction: Turn right 90 degrees.
\end{lstlisting}
\traceheading{tracegreen}{Result /\allowbreak{} vln\_\allowbreak{}move}{C07 | L18}
\begin{lstlisting}[style=traceresult]
VLN movement finished:
- Displacement: 0 m
- Displacement direction: none (no planar displacement)
- Heading change: right turn of 90 deg
A terminal first-person image was captured automatically; use it directly to decide the next step.
- Automatic observation saved: /workspace/observation/observation-003.jpg
\end{lstlisting}
\traceheading{tracegreen}{Returned observation}{C07 | L18}
\par\smallskip\noindent\includegraphics[width=0.33\linewidth]{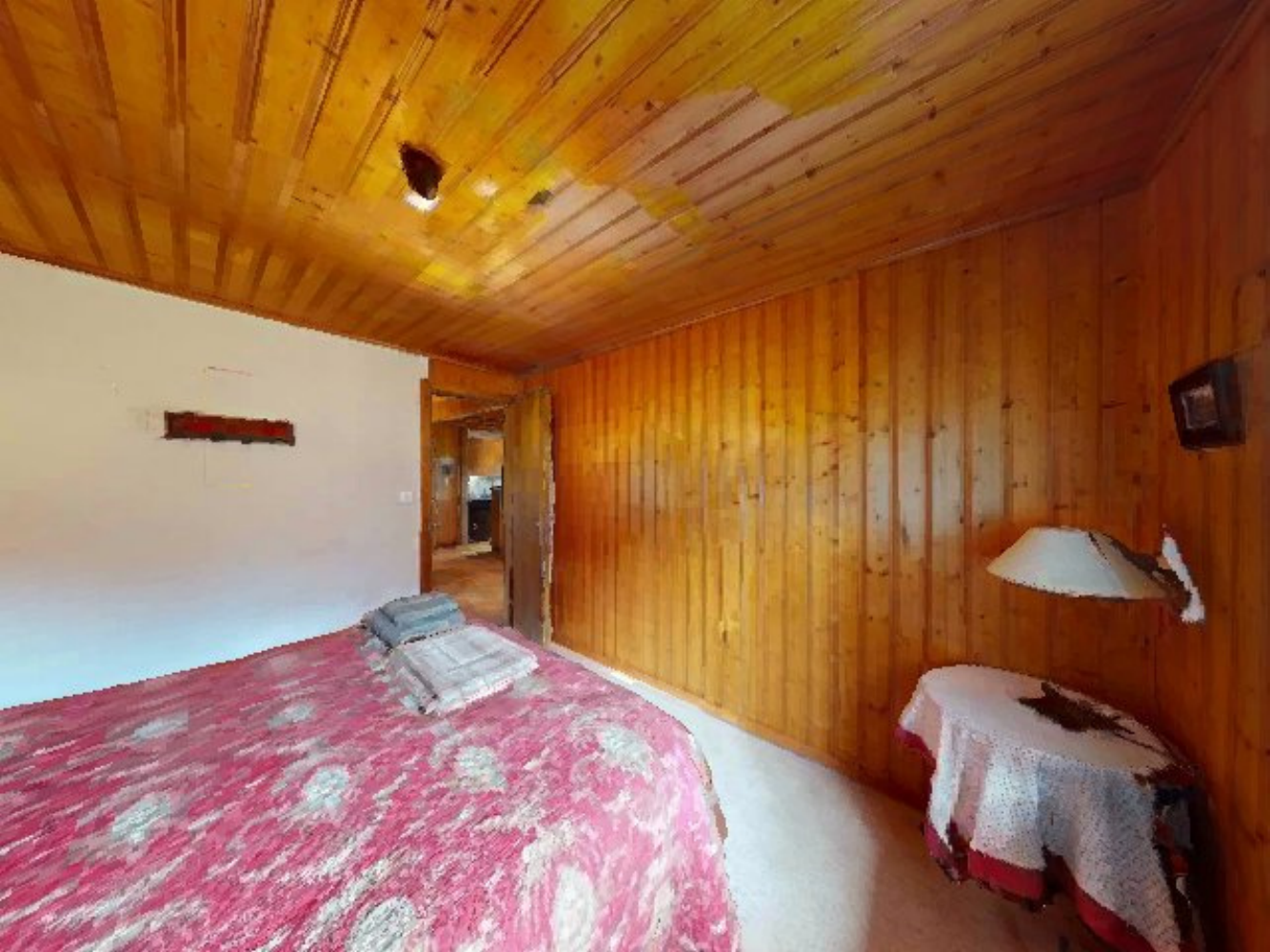}\par
\traceheading{traceblue}{Tool /\allowbreak{} edit}{C08 | Turn 08 | L19}
\begin{lstlisting}[style=tracecall]
path: exploration_notes.md
\end{lstlisting}
\traceheading{tracemuted}{Before edit}{edits[0].oldText}
\begin{lstlisting}[style=traceold]
- Current state: Facing a wooden wall and door panel, with a window on the left.
- Actions taken: Checked the workspace; no previous task notes need archiving; completed the first observation.
- Key findings / uncertainties: No sofa is visible; a door panel blocks the view ahead. [Initial view](observation/observation-001.jpg)
- Latest observation: [observation-001](observation/observation-001.jpg).
- Next step: Turn right 90 degrees in place.
\end{lstlisting}
\traceheading{tracemuted}{After edit}{edits[0].newText}
\begin{lstlisting}[style=traceresult]
- Current state: In the bedroom, beside the bed, facing a visible open doorway.
- Actions taken: Two consecutive right turns of 90 degrees after the first observation.
- Key findings / uncertainties: The room contains a double bed, not the target sofa. There is traversable space beside the bed, and the doorway ahead leads to an area with wooden flooring. [Bedroom exit](observation/observation-003.jpg)
- Latest observation: [observation-003](observation/observation-003.jpg).
- Next step: Move to the visible ground at the doorway and continue observing.
\end{lstlisting}
\traceheading{tracegreen}{Result /\allowbreak{} edit}{C08 | L20}
\begin{lstlisting}[style=traceresult]
Successfully replaced 1 block(s) in exploration_notes.md.
\end{lstlisting}
\traceheading{traceblue}{Tool /\allowbreak{} vln\_\allowbreak{}move}{C09 | Turn 09 | L21}
\begin{lstlisting}[style=tracecall]
instruction: Move to the ground at the open doorway ahead.
point: [370, 616]
\end{lstlisting}
\traceheading{tracegreen}{Result /\allowbreak{} vln\_\allowbreak{}move}{C09 | L22}
\begin{lstlisting}[style=traceresult]
VLN movement finished:
- Displacement: 2.58 m
- Displacement direction: front-left (16.8 deg)
- Heading change: left turn of 30 deg
A terminal first-person image was captured automatically; use it directly to decide the next step.
- Automatic observation saved: /workspace/observation/observation-004.jpg
\end{lstlisting}
\traceheading{tracegreen}{Returned observation}{C09 | L22}
\par\smallskip\noindent\includegraphics[width=0.33\linewidth]{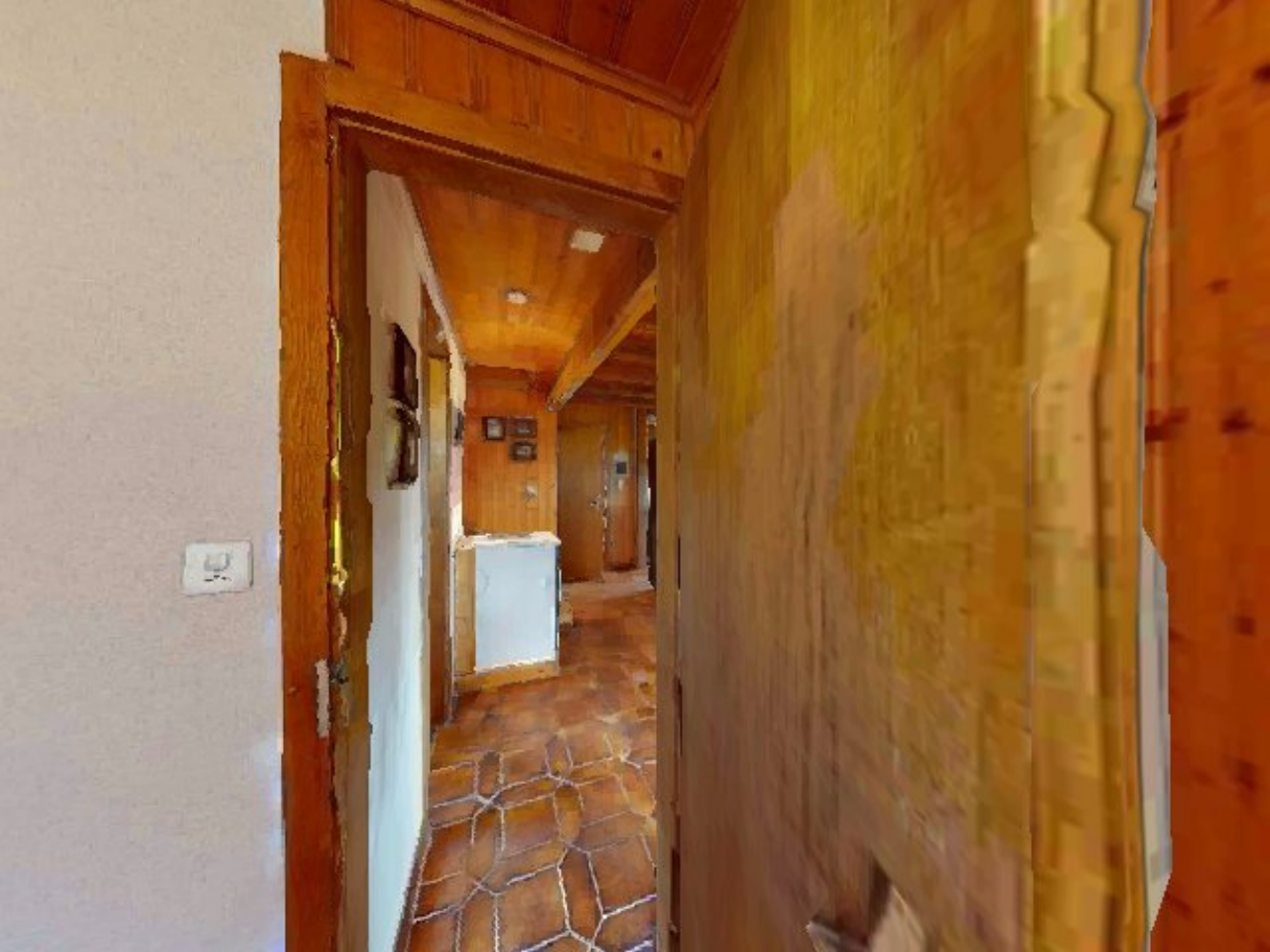}\par
\traceheading{traceblue}{Tool /\allowbreak{} edit}{C10 | Turn 10 | L23}
\begin{lstlisting}[style=tracecall]
path: exploration_notes.md
\end{lstlisting}
\traceheading{tracemuted}{Before edit}{edits[0].oldText}
\begin{lstlisting}[style=traceold]
- Latest observation: [observation-003](observation/observation-003.jpg).
- Next step: Move to the visible ground at the doorway and continue observing.
\end{lstlisting}
\traceheading{tracemuted}{After edit}{edits[0].newText}
\begin{lstlisting}[style=traceresult]
- Movement: Moved 2.58 m toward the doorway and turned left 30 degrees, ending near the doorframe. A tiled passage is visible outside, and the right door panel obscures part of the view. [Terminal view at the doorway](observation/observation-004.jpg)
- Latest observation: [observation-004](observation/observation-004.jpg).
- Next step: Move backward 0.5 m to leave room to adjust the approach angle.
\end{lstlisting}
\traceheading{tracegreen}{Result /\allowbreak{} edit}{C10 | L24}
\begin{lstlisting}[style=traceresult]
Successfully replaced 1 block(s) in exploration_notes.md.
\end{lstlisting}
\traceheading{traceblue}{Tool /\allowbreak{} vln\_\allowbreak{}move}{C11 | Turn 11 | L25}
\begin{lstlisting}[style=tracecall]
instruction: Move backward 0.5 m.
\end{lstlisting}
\traceheading{tracegreen}{Result /\allowbreak{} vln\_\allowbreak{}move}{C11 | L26}
\begin{lstlisting}[style=traceresult]
VLN movement finished:
- Displacement: 0.28 m
- Displacement direction: back-right (101.9 deg)
- Heading change: right turn of 90 deg
A terminal first-person image was captured automatically; use it directly to decide the next step.
- Automatic observation saved: /workspace/observation/observation-007.jpg
\end{lstlisting}
\traceheading{tracegreen}{Returned observation}{C11 | L26}
\par\smallskip\noindent\includegraphics[width=0.33\linewidth]{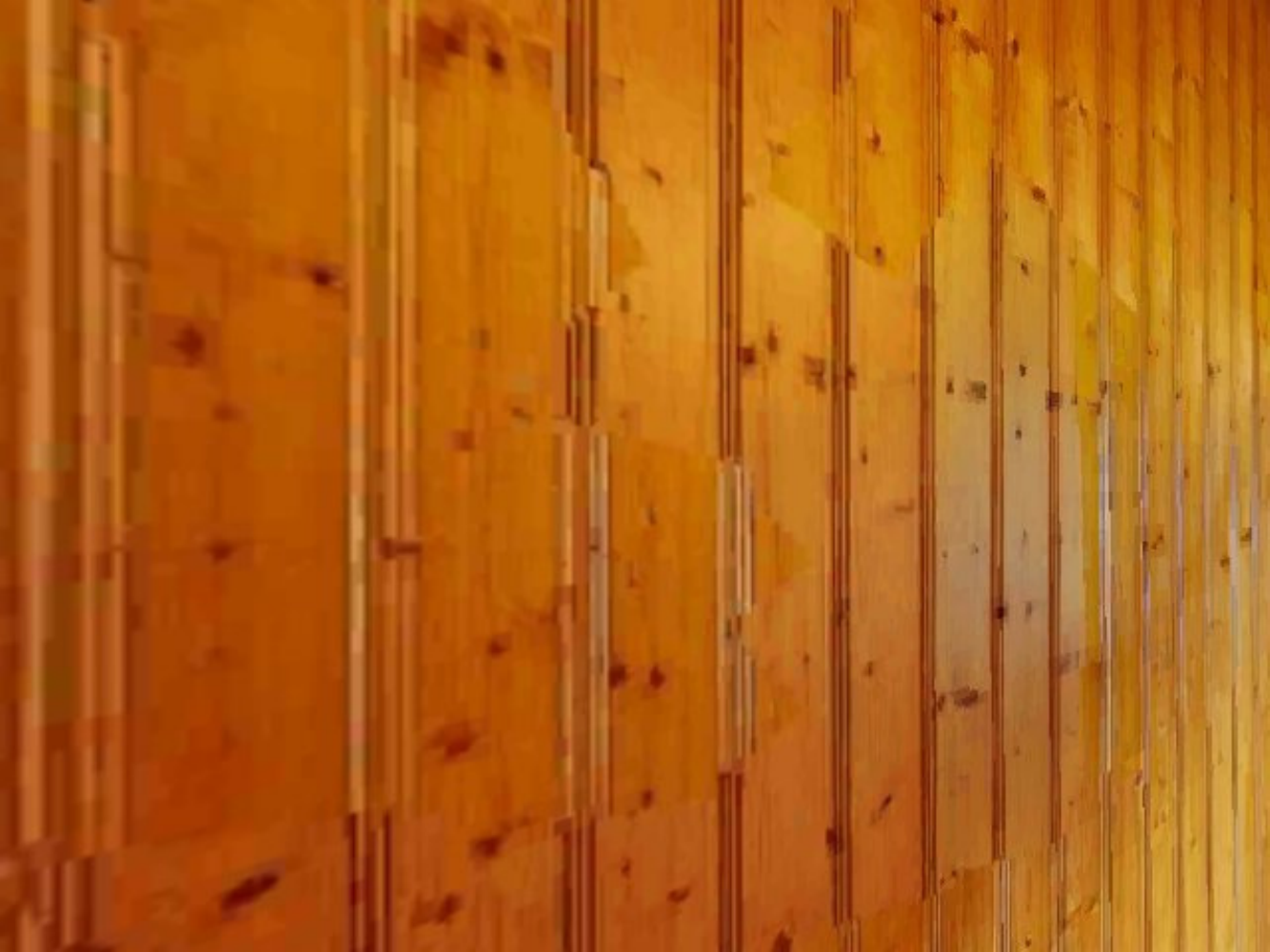}\par
\traceheading{traceblue}{Tool /\allowbreak{} edit}{C12 | Turn 12 | L27}
\begin{lstlisting}[style=tracecall]
path: exploration_notes.md
\end{lstlisting}
\traceheading{tracemuted}{Before edit}{edits[0].oldText}
\begin{lstlisting}[style=traceold]
- Latest observation: [observation-004](observation/observation-004.jpg).
- Next step: Move backward 0.5 m to leave room to adjust the approach angle.
\end{lstlisting}
\traceheading{tracemuted}{After edit}{edits[0].newText}
\begin{lstlisting}[style=traceresult]
- Heading adjustment: The backward command moved me 0.28 m back-right and turned me right 90 degrees. I now face the wooden wall beside the doorframe. [Current wooden wall](observation/observation-007.jpg)
- Latest observation: [observation-007](observation/observation-007.jpg).
- Next step: Turn left 90 degrees to recheck the doorway and traversable space.
\end{lstlisting}
\traceheading{tracegreen}{Result /\allowbreak{} edit}{C12 | L28}
\begin{lstlisting}[style=traceresult]
Successfully replaced 1 block(s) in exploration_notes.md.
\end{lstlisting}
\traceheading{traceblue}{Tool /\allowbreak{} vln\_\allowbreak{}move}{C13 | Turn 13 | L29}
\begin{lstlisting}[style=tracecall]
instruction: Turn left 90 degrees.
\end{lstlisting}
\traceheading{tracegreen}{Result /\allowbreak{} vln\_\allowbreak{}move}{C13 | L30}
\begin{lstlisting}[style=traceresult]
VLN movement finished:
- Displacement: 0 m
- Displacement direction: none (no planar displacement)
- Heading change: left turn of 90 deg
A terminal first-person image was captured automatically; use it directly to decide the next step.
- Automatic observation saved: /workspace/observation/observation-008.jpg
\end{lstlisting}
\traceheading{tracegreen}{Returned observation}{C13 | L30}
\par\smallskip\noindent\includegraphics[width=0.33\linewidth]{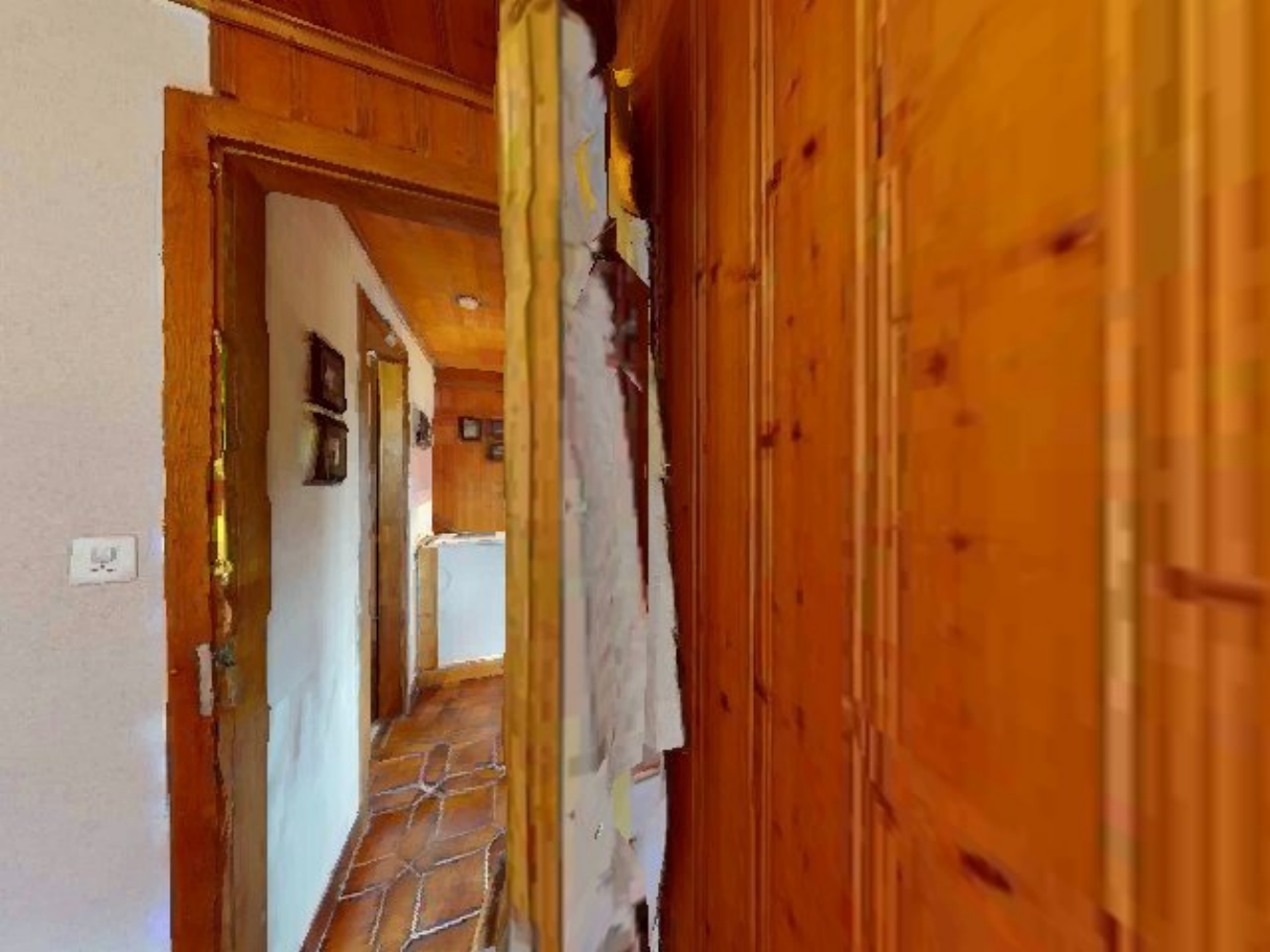}\par
\traceheading{traceblue}{Tool /\allowbreak{} vln\_\allowbreak{}move}{C14 | Turn 14 | L31}
\begin{lstlisting}[style=tracecall]
instruction: Move backward 0.5 m.
\end{lstlisting}
\traceheading{tracegreen}{Result /\allowbreak{} vln\_\allowbreak{}move}{C14 | L32}
\begin{lstlisting}[style=traceresult]
VLN movement finished:
- Displacement: 0.5 m
- Displacement direction: backward (180 deg)
- Heading change: no turn (0 deg)
A terminal first-person image was captured automatically; use it directly to decide the next step.
- Automatic observation saved: /workspace/observation/observation-009.jpg
\end{lstlisting}
\traceheading{tracegreen}{Returned observation}{C14 | L32}
\par\smallskip\noindent\includegraphics[width=0.33\linewidth]{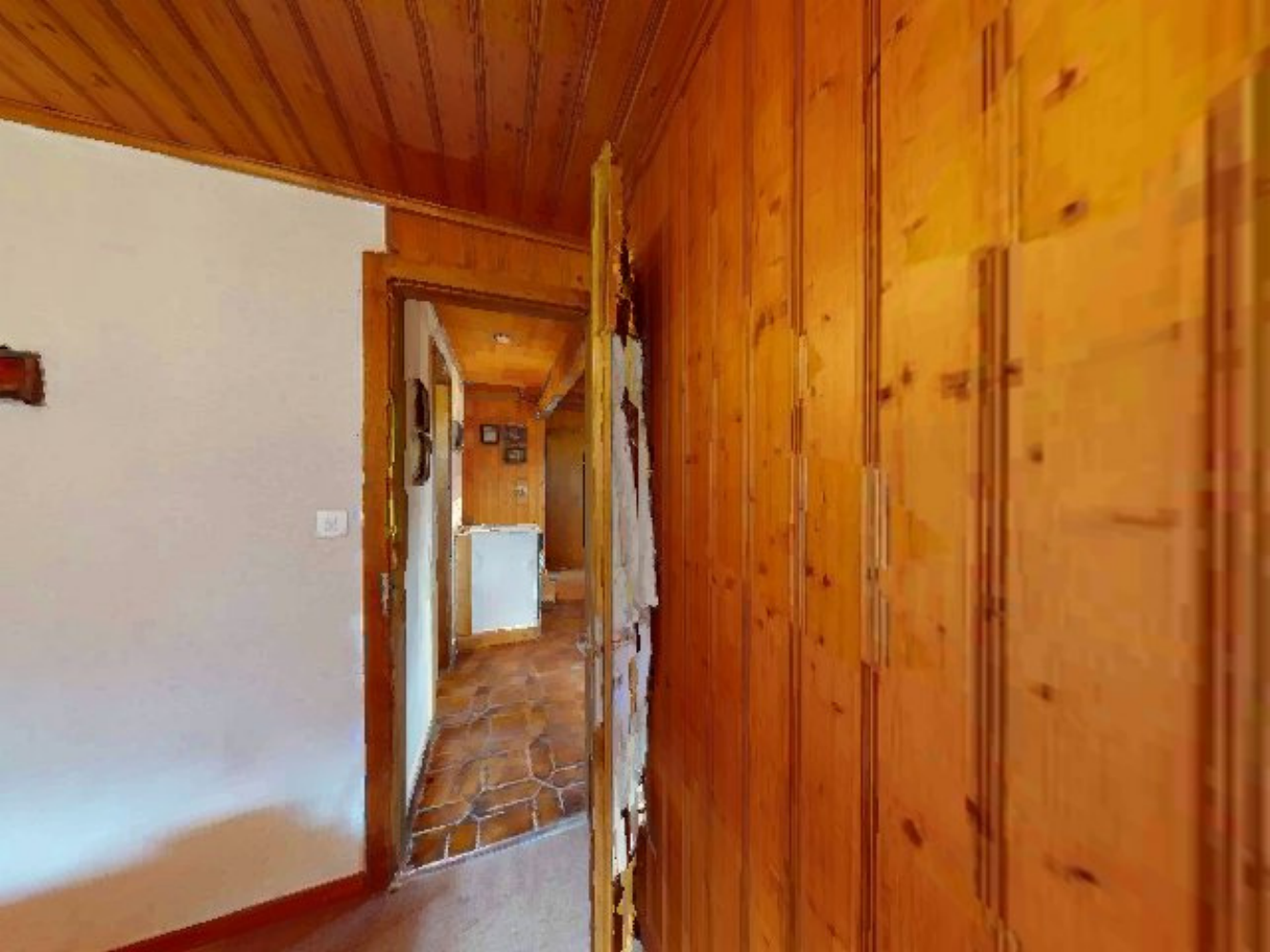}\par
\traceheading{traceblue}{Tool /\allowbreak{} vln\_\allowbreak{}move}{C15 | Turn 15 | L33}
\begin{lstlisting}[style=tracecall]
instruction: Move to the ground in the center of the open doorway.
point: [357, 930]
\end{lstlisting}
\traceheading{tracegreen}{Result /\allowbreak{} vln\_\allowbreak{}move}{C15 | L34}
\begin{lstlisting}[style=traceresult]
VLN movement finished:
- Displacement: 1.3 m
- Displacement direction: front-left (24.9 deg)
- Heading change: no turn (0 deg)
A terminal first-person image was captured automatically; use it directly to decide the next step.
- Automatic observation saved: /workspace/observation/observation-010.jpg
\end{lstlisting}
\traceheading{tracegreen}{Returned observation}{C15 | L34}
\par\smallskip\noindent\includegraphics[width=0.33\linewidth]{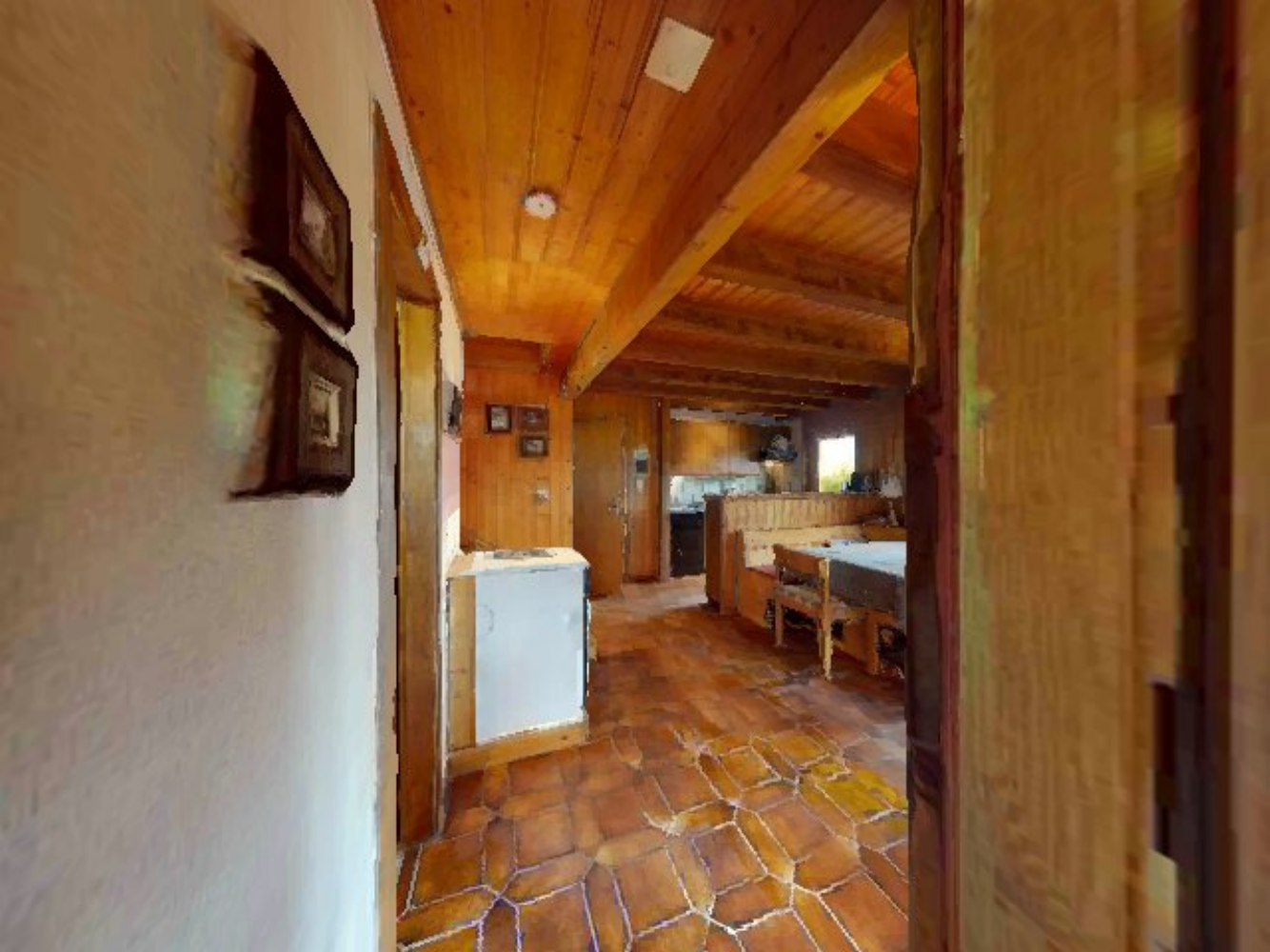}\par
\traceheading{traceblue}{Tool /\allowbreak{} edit}{C16 | Turn 16 | L35}
\begin{lstlisting}[style=tracecall]
path: exploration_notes.md
\end{lstlisting}
\traceheading{tracemuted}{Before edit}{edits[0].oldText}
\begin{lstlisting}[style=traceold]
- Latest observation: [observation-007](observation/observation-007.jpg).
- Next step: Turn left 90 degrees to recheck the doorway and traversable space.
\end{lstlisting}
\traceheading{tracemuted}{After edit}{edits[0].newText}
\begin{lstlisting}[style=traceresult]
- Obstacle handling: After turning left 90 degrees, successfully moved backward 0.5 m, then selected ground in the middle of the threshold and moved 1.3 m to escape the obstruction beside the door.
- Current state: At the bedroom exit. The kitchen/dining area ahead contains a dining table, wooden chairs, and a counter; no sofa is visible yet. [Kitchen/dining entrance](observation/observation-010.jpg)
- Latest observation: [observation-010](observation/observation-010.jpg).
- Next step: Enter the visible open ground in front of the dining table and inspect other directions.
\end{lstlisting}
\traceheading{tracegreen}{Result /\allowbreak{} edit}{C16 | L36}
\begin{lstlisting}[style=traceresult]
Successfully replaced 1 block(s) in exploration_notes.md.
\end{lstlisting}
\traceheading{traceblue}{Tool /\allowbreak{} vln\_\allowbreak{}move}{C17 | Turn 17 | L37}
\begin{lstlisting}[style=tracecall]
instruction: Move to the open ground in front of the dining table.
point: [575, 810]
\end{lstlisting}
\traceheading{tracegreen}{Result /\allowbreak{} vln\_\allowbreak{}move}{C17 | L38}
\begin{lstlisting}[style=traceresult]
VLN movement finished:
- Displacement: 1.69 m
- Displacement direction: front-right (12.8 deg)
- Heading change: no turn (0 deg)
A terminal first-person image was captured automatically; use it directly to decide the next step.
- Automatic observation saved: /workspace/observation/observation-011.jpg
\end{lstlisting}
\traceheading{tracegreen}{Returned observation}{C17 | L38}
\par\smallskip\noindent\includegraphics[width=0.33\linewidth]{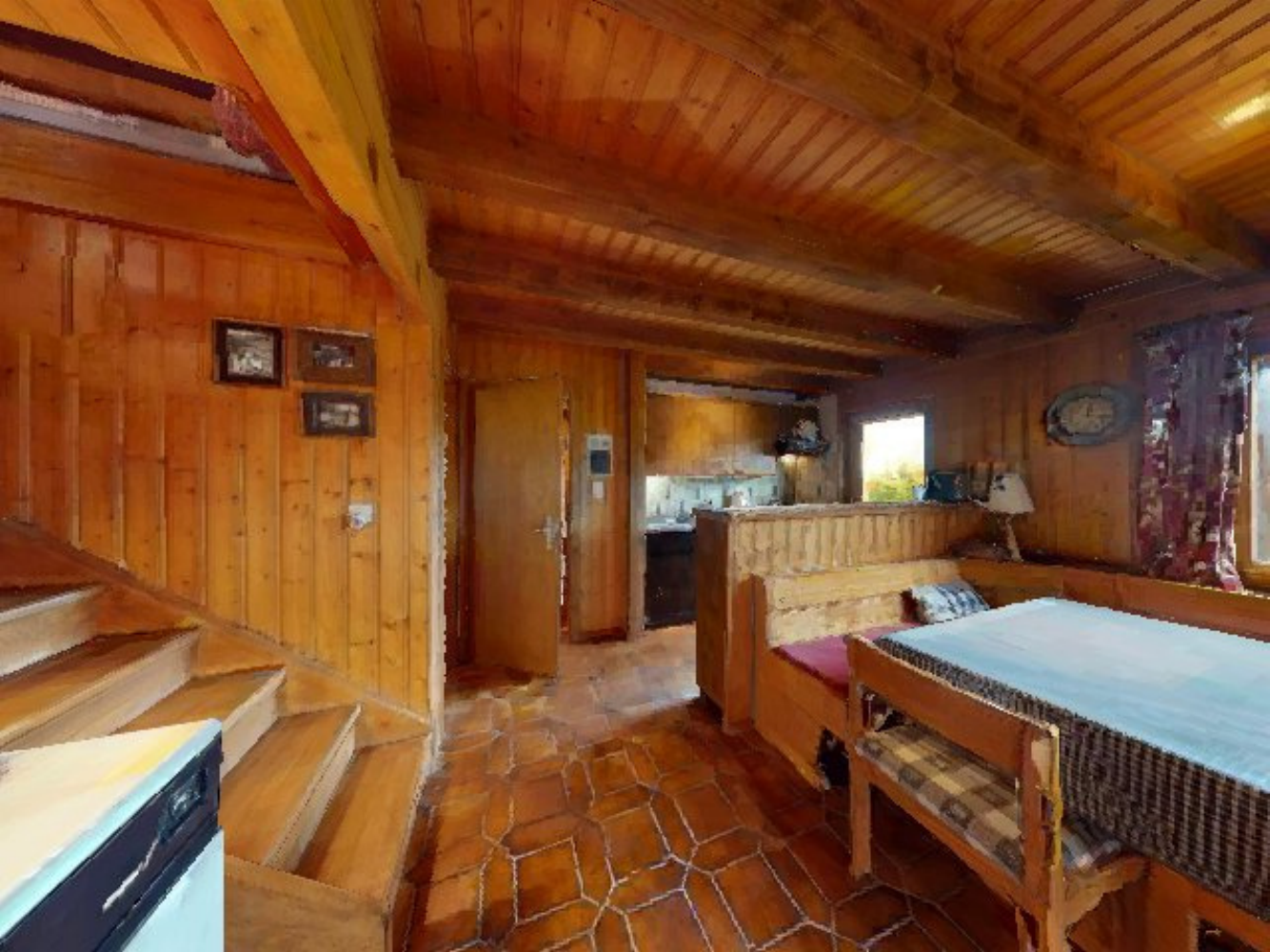}\par
\traceheading{traceblue}{Tool /\allowbreak{} vln\_\allowbreak{}move}{C18 | Turn 18 | L39}
\begin{lstlisting}[style=tracecall]
instruction: Turn right 90 degrees.
\end{lstlisting}
\traceheading{tracegreen}{Result /\allowbreak{} vln\_\allowbreak{}move}{C18 | L40}
\begin{lstlisting}[style=traceresult]
VLN movement finished:
- Displacement: 0 m
- Displacement direction: none (no planar displacement)
- Heading change: right turn of 90 deg
A terminal first-person image was captured automatically; use it directly to decide the next step.
- Automatic observation saved: /workspace/observation/observation-012.jpg
\end{lstlisting}
\traceheading{tracegreen}{Returned observation}{C18 | L40}
\par\smallskip\noindent\includegraphics[width=0.33\linewidth]{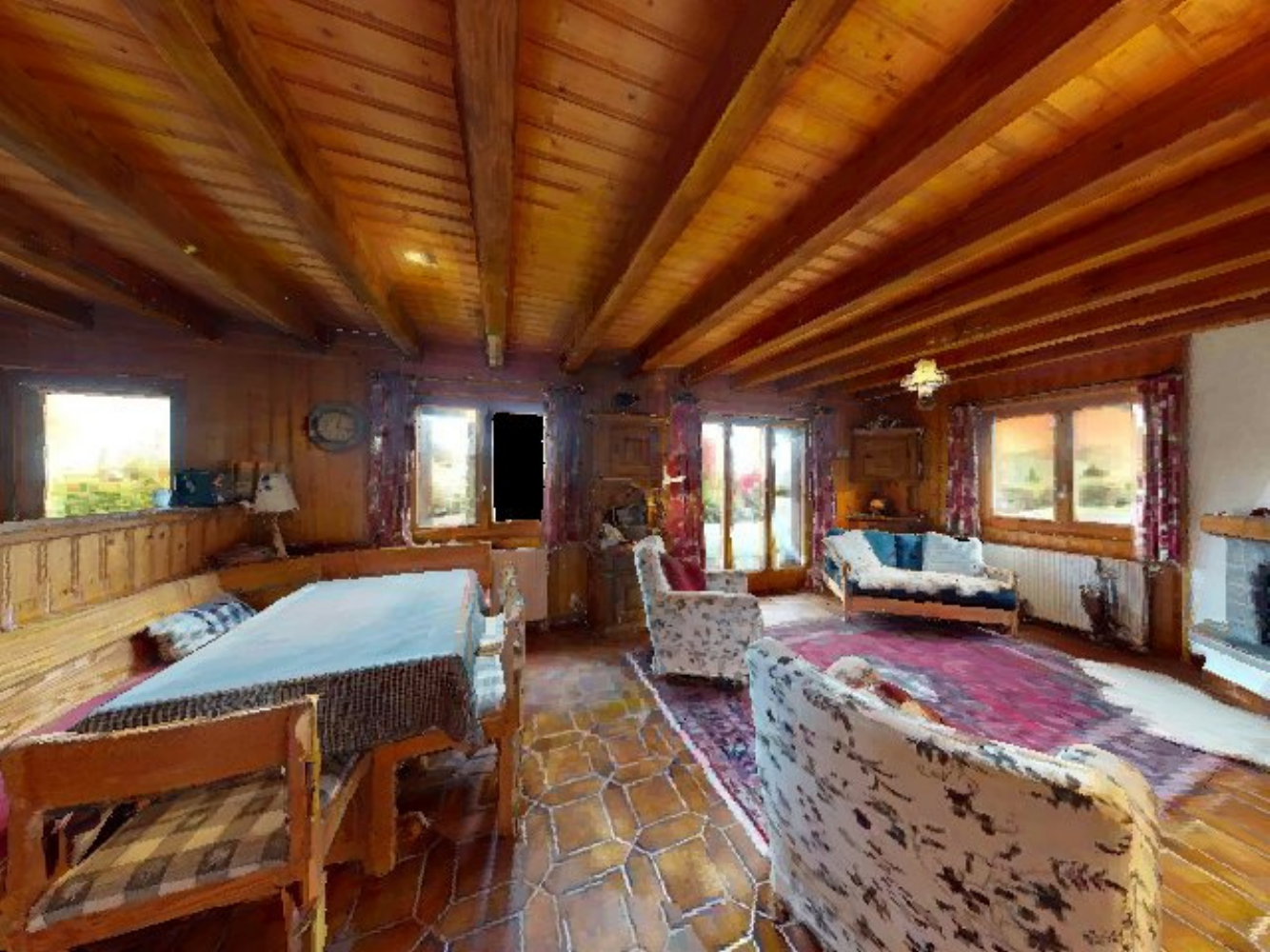}\par
\traceheading{traceblue}{Tool /\allowbreak{} edit}{C19 | Turn 19 | L41}
\begin{lstlisting}[style=tracecall]
path: exploration_notes.md
\end{lstlisting}
\traceheading{tracemuted}{Before edit}{edits[0].oldText}
\begin{lstlisting}[style=traceold]
- Current state: At the bedroom exit. The kitchen/dining area ahead contains a dining table, wooden chairs, and a counter; no sofa is visible yet. [Kitchen/dining entrance](observation/observation-010.jpg)
- Latest observation: [observation-010](observation/observation-010.jpg).
- Next step: Enter the visible open ground in front of the dining table and inspect other directions.
\end{lstlisting}
\traceheading{tracemuted}{After edit}{edits[0].newText}
\begin{lstlisting}[style=traceresult]
- Current state: Entered the kitchen/dining area and turned right 90 degrees, now facing the connected living room.
- Key findings: The dining table is on the left, with patterned armchairs and a red carpet in the center of the living room. A two-seat sofa with a white cover and blue cushions is visible below the far window and is identified as the target. [Target sofa below the far window](observation/observation-012.jpg)
- Latest observation: [observation-012](observation/observation-012.jpg).
- Next step: Move onto visible open carpet in front of the target sofa, avoiding the armchairs.
\end{lstlisting}
\traceheading{tracegreen}{Result /\allowbreak{} edit}{C19 | L42}
\begin{lstlisting}[style=traceresult]
Successfully replaced 1 block(s) in exploration_notes.md.
\end{lstlisting}
\traceheading{traceblue}{Tool /\allowbreak{} vln\_\allowbreak{}move}{C20 | Turn 20 | L43}
\begin{lstlisting}[style=tracecall]
instruction: Move to the open carpet in front of the two-seat sofa below the window ahead.
point: [725, 684]
\end{lstlisting}
\traceheading{tracegreen}{Result /\allowbreak{} vln\_\allowbreak{}move}{C20 | L44}
\begin{lstlisting}[style=traceresult]
VLN movement finished:
- Displacement: 3.38 m
- Displacement direction: front-right (38.5 deg)
- Heading change: right turn of 60 deg
A terminal first-person image was captured automatically; use it directly to decide the next step.
- Automatic observation saved: /workspace/observation/observation-013.jpg
\end{lstlisting}
\traceheading{tracegreen}{Returned observation}{C20 | L44}
\par\smallskip\noindent\includegraphics[width=0.33\linewidth]{paper-figures/fig12_case_observations/astra_l048_b01.pdf}\par
\traceheading{tracemuted}{Thinking}{Turn 21 | L45}
\begin{tracethinking}
**Organizing scene paths**

I'm at the sofa and feeling accomplished!
Now, I need to focus on organizing the paths.
Right now, the references in the scene are very generic, so I can create keyframe copies to emphasize the important points.
I should also take notes so that I can remember what I want to adjust or highlight later on.
It's all about giving the scene more depth and clarity!
\end{tracethinking}
\traceheading{traceblue}{Tool /\allowbreak{} bash}{C21 | Turn 21 | L45}
\begin{lstlisting}[style=tracecall]
command: mkdir -p scenes/q3zU7Yy5E5s/go-to-sofa/keyframes; cp observation/observation-012.jpg scenes/q3zU7Yy5E5s/go-to-sofa/keyframes/sofa-located.jpg; cp observation/observation-013.jpg scenes/q3zU7Yy5E5s/go-to-sofa/keyframes/sofa-arrival.jpg; ls observation/observation-013.jpg
timeout: 10
\end{lstlisting}
\traceheading{tracegreen}{Result /\allowbreak{} bash}{C21 | L46}
\begin{lstlisting}[style=traceresult]
observation/observation-013.jpg
\end{lstlisting}
\traceheading{traceblue}{Tool /\allowbreak{} edit}{C22 | Turn 22 | L47}
\begin{lstlisting}[style=tracecall]
path: exploration_notes.md
\end{lstlisting}
\traceheading{tracemuted}{Before edit}{edits[0].oldText}
\begin{lstlisting}[style=traceold]
- Latest observation: [observation-012](observation/observation-012.jpg).
- Next step: Move onto visible open carpet in front of the target sofa, avoiding the armchairs.
\end{lstlisting}
\traceheading{tracemuted}{After edit}{edits[0].newText}
\begin{lstlisting}[style=traceresult]
- Last action: Moved 3.38 m toward the visible carpet in front of the sofa and successfully arrived.
- Final state: Standing in front of the two-seat sofa with a white cover and blue cushions, with the fireplace on the right. Goal completed. [Close-up on arrival at the sofa](scenes/q3zU7Yy5E5s/go-to-sofa/keyframes/sofa-arrival.jpg)
- Latest observation: [observation-013](observation/observation-013.jpg), confirmed saved to disk; scene keyframes are in `scenes/q3zU7Yy5E5s/go-to-sofa/keyframes/`.
- Next step: Remain beside the sofa and await a new task.
\end{lstlisting}
\traceheading{tracegreen}{Result /\allowbreak{} edit}{C22 | L48}
\begin{lstlisting}[style=traceresult]
Successfully replaced 1 block(s) in exploration_notes.md.
\end{lstlisting}
\traceheading{traceblue}{Assistant}{Turn 23 | L49}
\begin{tracespeech}
I'm now beside the sofa.
\end{tracespeech}
\end{casetrace}

\end{document}